\documentclass[11pt]{article}

\usepackage[final]{acl}

\usepackage{times}
\usepackage{latexsym}
\usepackage[T1]{fontenc}
\usepackage[utf8]{inputenc}
\IfFileExists{microtype.sty}{\usepackage{microtype}}{}
\IfFileExists{inconsolata.sty}{\usepackage{inconsolata}}{}
\usepackage{graphicx}

\usepackage{amsmath}
\usepackage{amssymb}
\usepackage{amsthm}
\usepackage{booktabs}
\usepackage{multirow}
\usepackage{xcolor}
\usepackage{colortbl}
\usepackage{algorithm}
\usepackage{algorithmic}
\usepackage{placeins}

\theoremstyle{definition}

\definecolor{oursrow}{RGB}{239, 245, 252}
\definecolor{refrow}{RGB}{244, 244, 246}

\renewcommand{\topfraction}{0.92}
\renewcommand{\dbltopfraction}{0.92}
\renewcommand{\textfraction}{0.06}
\renewcommand{\floatpagefraction}{0.85}
\renewcommand{\dblfloatpagefraction}{0.85}

\newcommand{\R}{\mathbb{R}}
\newcommand{\Diag}{\operatorname{Diag}}

\newcommand{\cC}{\mathcal{C}}
\newcommand{\cQ}{\mathcal{Q}}
\newcommand{\cA}{\mathcal{A}}
\newcommand{\cR}{\mathcal{R}}
\newcommand{\cT}{\mathcal{T}}
\newcommand{\cL}{\mathcal{L}}
\newcommand{\cwkdn}{CW-KDN}
\newcommand{\fk}{FK2R}
\newcommand{\fitmath}[1]{\text{\small $\displaystyle #1$}}
\newcommand{\fitmathxs}[1]{\text{\footnotesize $\displaystyle \medmuskip=1.5mu \thickmuskip=2mu #1$}}

\title{Do Linear Layers Really Remember? Disentangling\\Recurrent Memory from Softmax Free-Riding in Hybrid LLMs}

\author{%
  Qi Lu$^{1,3}$, Shiyan Tong$^{2,3}$, Shujie Li$^{3}$, Sen Li$^{3}$, Likun Shi$^{3}$, Xiaolong Jiang$^{3}$\\[4pt]
  \normalfont\normalsize $^{1}$University of Science and Technology of China\\[1pt]
  \normalfont\normalsize $^{2}$Southeast University \quad $^{3}$Xiaohongshu
}

\begin{document}
\maketitle

\begin{abstract}
Hybrid language models interleave recurrent linear layers with few softmax layers, cutting key--value (KV) cache memory by three quarters to preserve long-context accuracy.
Yet existing standard evaluations leave one question untested: whether linear layers support standalone prefix retrieval or rely on retained softmax caches.
Evaluating causal prefix isolation across eight distilled 75\%-hybrid Qwen3-4B models and pretrained Qwen3.5-4B and Granite-4.0-H-Micro shows every model drops to zero standalone exact recall when softmax prefix caches are masked despite strong intact-cache accuracy.
We attribute this to softmax free-riding in 75\%-linear hybrids, alongside coupled path dependence in 90\%-linear Granite and correlated-key cross-talk.
To address this, we introduce the Covariance-Whitened Key Delta Network (CW-KDN), which allocates an online precision state across U-shaped intake and hub layers via a chunk-parallel Cholesky--Woodbury solver with cross-chunk adjoints and bounded step sizes, and Full-KV-to-Recurrent Disentangled Distillation (FK2R), which masks softmax prefixes under selective-plasticity dual-horizon anchoring.
Under matched distillation, CW-KDN beats baselines at one quarter KV cache while cutting 64K memory and prefill latency below native attention.
After FK2R, CW-KDN unlocks 85.2\% 16-fact recall and 87.5\% prefix with 75.0\% 7-digit 8K RULER transfer while lifting perplexity, MMLU, and GSM8K.
Our code is available at \href{https://anonymous.4open.science/r/CW-KDN-BFFC}{\textcolor{blue}{\nolinkurl{https://anonymous.4open.science/r/CW-KDN-BFFC}}}.
\end{abstract}

\section{Introduction}
\label{sec:intro}

The Transformer \citep{vaswani2017attention} remains the default backbone for sequence modeling, yet its softmax attention stores a KV cache that grows linearly with context length and bottlenecks long-context serving.
Linear attention and state-space models \citep{katharopoulos2020transformers,yang2024gated,yang2025gated,gu2024mamba,dao2024transformers} compress history into fixed-size matrix states, though pure recurrences still lag behind softmax on dense copying and in-context retrieval \citep{arora2024zoology,jelassi2024repeat}.
Hybrid architectures \citep{lieber2024jamba,ren2025samba,dong2025hymba,kimi2025linear} and post-training linearization \citep{wang2024mamba,zhang2025lolcats,lan2025liger} bridge this gap by combining softmax attention with linear or state-space components across or within layers.

\begin{figure*}[t]
  \centering
  \includegraphics[width=\textwidth]{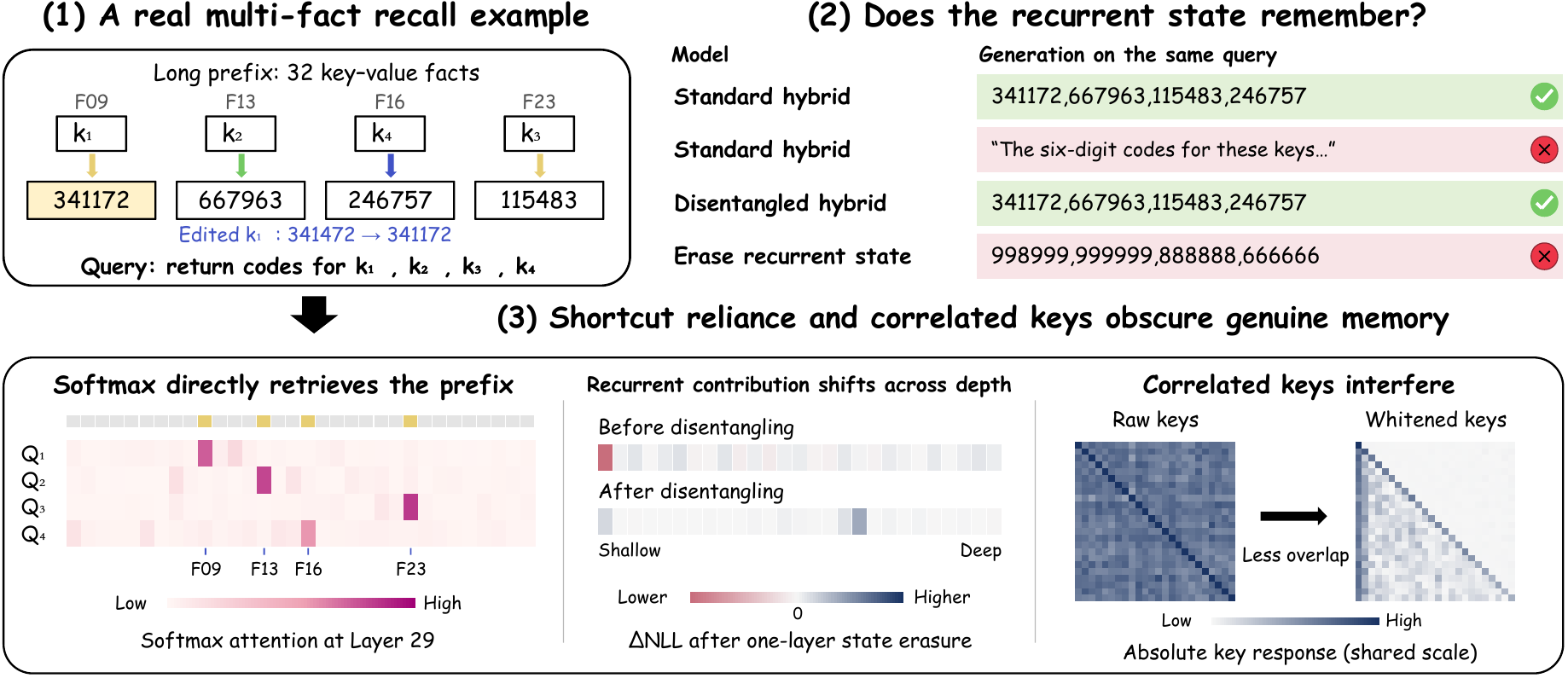}
  \caption{Causal diagnosis of softmax free-riding and key interference in 75\%-hybrid Qwen3-4B. Panels 1 and 2 show a 32-fact counterfactual prefix where a standard hybrid collapses under Query-Local masking while FK2R recovers recall through recurrent states alone. Panel 3 shows Layer~29 prefix attention on the left, distributed single-layer erasure in the middle, and reduced key cross-talk under whitening on the right.}
  \label{fig:motivation}
\end{figure*}

Strong benchmark scores nevertheless leave a basic mechanistic question open: when a hybrid model recalls a long prefix, does it read from its recurrent states or rely on its retained softmax layers?
We test this via causal prefix isolation on eight distilled 75\%-hybrid Qwen3-4B models and two pretrained open-weight hybrids, Qwen3.5-4B with 75\% linear layers and Granite-4.0-H-Micro with 90\% Mamba2 layers.
Clearing prefix entries from softmax KV caches before query decoding forces retrieval strictly through recurrent states.
As Figure~\ref{fig:motivation} shows, standard hybrids recall queried codes under intact caches yet fall to zero exact recall under prefix isolation across both distilled and pretrained models, while deep softmax layers concentrate attention on prefix tokens and single-layer linear erasure barely alters predictions.

We trace this behavior to two coupled effects.
During optimization, intact softmax caches offer a direct retrieval path that discourages independent linear recall, inducing softmax free-riding.
At the representation level, correlated keys cause first-order delta updates \citep{schlag2021linear,yang2025gated} to overwrite earlier associations, as shown on the right of Figure~\ref{fig:motivation}.

We address both effects jointly.
CW-KDN tracks a write-gated online precision matrix shared per grouped-query attention (GQA) key group across U-shaped intake and hub layers while routing trunk layers to zero-precision recurrence, preconditioning keys with a chunk-parallel solver, cross-chunk adjoints, and a bounded Adaptive Kalman Leverage (AKL) step size.
FK2R strips softmax prefix caches on most steps while retaining them on a minority, pairing mixed-length supervision with selective plasticity under a dual-horizon anchor so retrieval gradients enter recurrent memory without capability loss.

The contributions of this paper are as follows:
\begin{itemize}\setlength{\itemsep}{0pt}\setlength{\parskip}{0pt}
  \item A causal prefix-isolation and erasure experiment across eight distilled and two pretrained hybrids showing no standalone recurrent recall via softmax free-riding or coupled path dependence.
  \item CW-KDN, a depth-selective GQA-shared delta architecture pairing chunkwise Cholesky--Woodbury preconditioning, cross-chunk adjoints, and AKL contraction on U-shaped hubs with fused zero-precision trunk routing.
  \item Selective-plasticity dual-horizon FK2R on 75\%-hybrid Qwen3-4B, beating baselines at one quarter KV cache and unlocking 87.5\% prefix and 75.0\% 7-digit 8K RULER transfer while lifting perplexity, MMLU, and GSM8K.
\end{itemize}

\section{Preliminaries}
\label{sec:prelim}

\subsection{Hybrid Softmax--Linear Architectures}
\label{sec:prelim-hybrid}

Consider a decoder-only model with $L$ layers, hidden dimension $D$, $H$ query and value heads, and $H_{\text{kv}}$ grouped key--value heads of dimension $d$.
A hybrid partitions its layers into a softmax subset $\cA$ storing KV caches that grow linearly with sequence length $t$, and a linear subset $\cR$ updating a fixed-size matrix state $S_t$ per head alongside a short causal convolution in constant memory.

\subsection{Delta-Rule Memory and Key Interference}
\label{sec:prelim-delta}

Gated Linear Attention (GLA) \citep{yang2024gated} accumulates each new key--value outer product onto a decayed state $S_t$ governed by a diagonal decay matrix $D_t$, allowing non-orthogonal keys to interfere at read time \citep{schlag2021linear}; related analyses identify attention dilution in linear Transformers \citep{qin2022devil}.
Gated DeltaNet (GDN) \citep{yang2025gated} and Kimi Delta Attention (KDA) \citep{kimi2025linear} replace additive writes with an online gradient step on the value reconstruction error,
\begin{equation}
  \fitmath{S_t = S_{t-1} D_t + \beta_t (v_t - S_{t-1} D_t k_t) k_t^\top,}
  \label{eq:gdn}
\end{equation}
and read out each query via
\begin{equation}
  y_t = S_t q_t / \sqrt{d}.
  \label{eq:gdn-read}
\end{equation}
Here $k_t$, $v_t$, and $q_t$ denote the key, value, and query vectors, $D_t$ is the per-channel decay matrix, $\beta_t$ is a bounded scalar write gate, and $y_t$ is the readout.

Although the delta rule mitigates additive mixing, it still updates along raw keys.
Writing a new pair at the next step adds a write perturbation $\Delta_{\text{write}}(S k_i) = (S_{t+1} - S_t D_{t+1}) k_i$ to an earlier key $k_i$:
\begin{equation}
  \fitmath{\Delta_{\text{write}}(S k_i) = \beta_{t+1} (v_{t+1} - S_t D_{t+1} k_{t+1}) (k_{t+1}^\top k_i).}
  \label{eq:interference}
\end{equation}
Whenever the incoming key $k_{t+1}$ aligns with a previously stored key $k_i$, this write term corrupts the stored value in proportion to their inner product.
Because pretrained keys exhibit strong collinearity, raw delta updates repeatedly overwrite prior memories, whereas precision whitening curbs cross-talk and cuts retrieval MSE up to 52.7-fold in Appendix~\ref{app:proofs}.

\subsection{Causal Isolation Experiment}
\label{sec:prelim-audit}

To test whether $\cR$ supports standalone prefix retrieval independently of $\cA$, we encode a prefix $\cC$ of $M$ key--value facts and decode a query $\cQ$ requesting $N_q$ target codes under three interventions.
Retained keeps all caches intact, Query-Local strips prefix entries from softmax KV caches while preserving recurrent states and exact rotary position offsets, and Recurrent-Erased also zeroes all recurrent and convolutional states.
Each prefix pairs with a counterfactual twin so identical erased outputs verify zero leakage outside recurrent states.

\section{Method}
\label{sec:method}

\begin{figure*}[t]
  \centering
  \includegraphics[width=\textwidth]{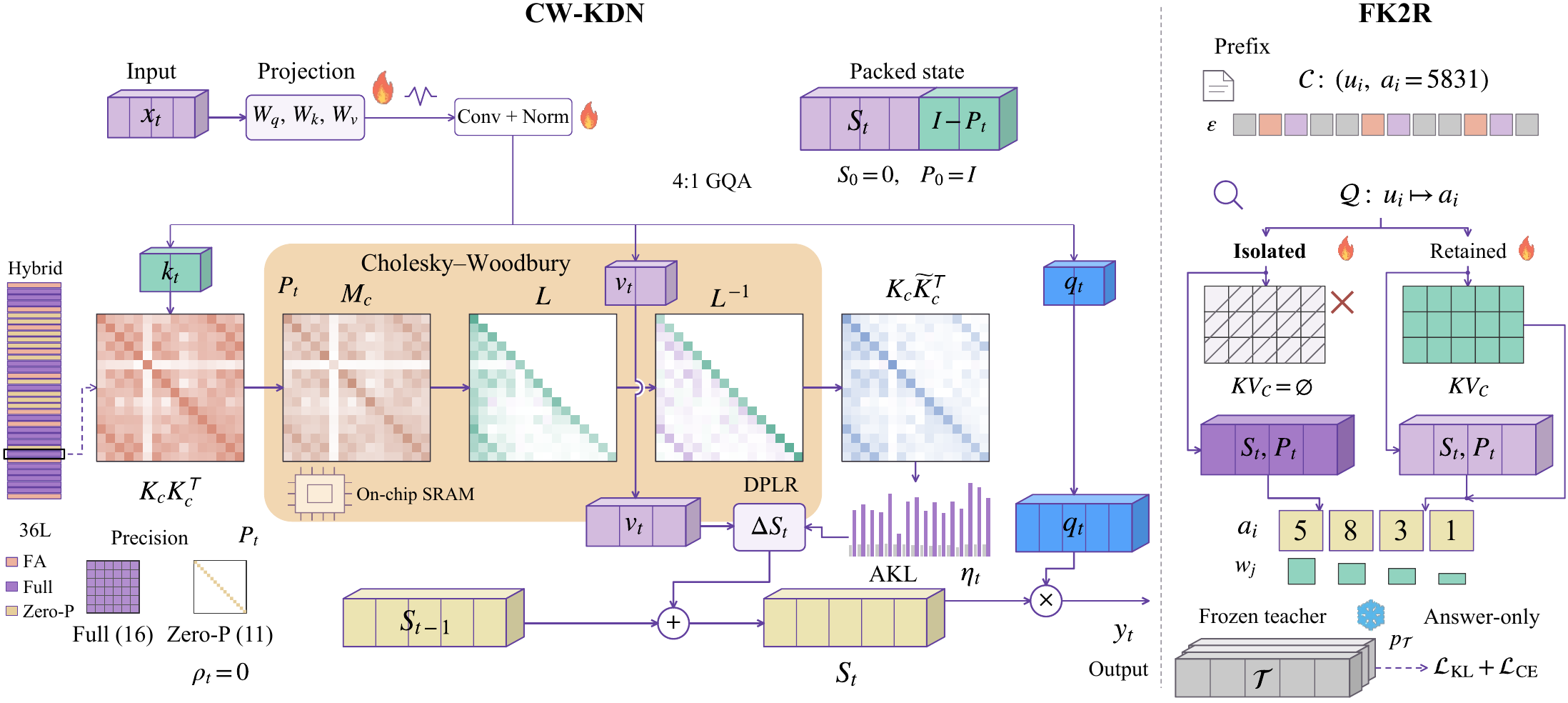}
  \caption{Overview of CW-KDN and FK2R. Left: GQA-shared keys update $P_t$ on 16 U-shaped hubs via on-chip Cholesky--Woodbury solves alongside 11 zero-precision trunk layers, driving DPLR updates with step size $\eta_t$. Right: FK2R strips softmax prefix caches on the primary branch so supervision enters recurrent memory.}
  \label{fig:method}
\end{figure*}

Figure~\ref{fig:method} summarizes the CW-KDN operator and the FK2R training framework.

\subsection{Covariance-Whitened Key Delta Network}
\label{sec:method-cwkdn}

\paragraph{GQA-Shared Pretrained Geometry.}
Converting a grouped-query Transformer such as Qwen3-4B with standard GDN expands keys across all query heads and adds hundreds of millions of parameters.
CW-KDN preserves the native four-to-one key projection and shares keys and precision matrices per four-head group, cutting precision-state memory fourfold, while retaining pretrained query--key normalization, signed identity activations with unit-norm queries and keys, and an identity-initialized short causal depthwise convolution preserving pretrained token geometry.

\paragraph{Write-Gated Online Precision State.}
To curb the cross-talk in Equation~\ref{eq:interference}, CW-KDN updates along a precision-preconditioned direction $u_t$ from an online precision matrix $P_t$ initialized to $I_d$, termed a whitened key since it attenuates correlated directions without an inverse square root.
Each group forms a write-gated weight $\omega_t$ from its mean gate $\bar{\beta}_t$ and strength $\rho_t$ so uninformative tokens spare curvature capacity.
At each step, the curvature weight $\omega_t$, whitened key $u_t$, and scalar leverage $\ell_t$ satisfy
\begin{equation}
  \fitmath{\omega_t = \bar{\beta}_t \rho_t, \quad u_t = P_{t-1} k_t, \quad \ell_t = k_t^\top u_t,}
  \label{eq:woodbury-aux}
\end{equation}
and update the precision matrix recursively via
\begin{equation}
  P_t = P_{t-1} - \frac{\omega_t}{1 + \omega_t \ell_t}\, u_t u_t^\top.
  \label{eq:woodbury}
\end{equation}
At each chunk boundary of length $C$, convex shrinkage with a learnable per-group factor $\gamma$ restores an isotropic prior and prevents rank collapse:
\begin{equation}
  P_t \leftarrow \gamma P_t + (1 - \gamma) I_d.
  \label{eq:shrink}
\end{equation}

\paragraph{Chunk-Parallel Cholesky--Woodbury Solver.}
Executing Equations~\ref{eq:woodbury-aux} and~\ref{eq:woodbury} sequentially would bottleneck both training and prefill.
Over each chunk of length $C$, we stack chunk keys into $K_c$, place the square roots of the group weights along a diagonal matrix $W_c$, and form entry-projected keys $U_0 = K_c P_{\text{start}}$ to assemble the positive-definite chunk Gram matrix
\begin{equation}
  M_c = I_C + (W_c K_c)(W_c U_0)^\top.
  \label{eq:gram}
\end{equation}
Factoring $M_c$ yields the lower-triangular Cholesky factor $L$ and intermediate matrix $\tilde{W}$ via
\begin{equation}
  M_c = L L^\top, \qquad L \tilde{W} = W_c U_0.
  \label{eq:chol-solve}
\end{equation}
With rows $\tilde{w}_{c,i}^\top$ of $\tilde{W}$, the online whitened keys and leverages follow in parallel as
\begin{equation}
  \fitmath{u_{c,i} = \frac{L_{ii}}{\sqrt{\omega_{c,i}}}\,\tilde{w}_{c,i}, \qquad \ell_{c,i} = k_{c,i}^\top u_{c,i},}
  \label{eq:cholesky-keys}
\end{equation}
while the end-of-chunk precision state updates as
\begin{equation}
  P_{\text{end}} = P_{\text{start}} - \tilde{W}^\top \tilde{W}.
  \label{eq:cholesky}
\end{equation}
Whenever $\omega_{c,i}$ vanishes, $u_{c,i}$ uses the chunk-updated precision state via a $10^{-7}$ weight floor, matching sequential updates within $2.4{\times}10^{-7}$.
For moderate chunks, Equations~\ref{eq:gram} to~\ref{eq:cholesky} run wholly inside on-chip memory in a fused Triton kernel \citep{tillet2019triton}, paired with a fused Triton state-preparation kernel.
Training differentiates through precision states via an exact cross-chunk adjoint in Appendix~\ref{app:proofs} matching autograd and BPTT to machine precision, as detaching $P_t$ degrades retrieval.

\paragraph{Adaptive Kalman Leverage and State Update.}
Along correlated directions, whitening contracts the leverage $\ell_t$ below one.
Applying the raw write gate $\beta_t$ therefore under-writes correlated facts, whereas dividing directly by $\ell_t$ risks unbounded updates.
We introduce a self-calibrated AKL step size
\begin{equation}
  \eta_t = \beta_t \,\frac{1 + \omega_t}{1 + \omega_t \ell_t},
  \label{eq:akl}
\end{equation}
which drives a diagonal-plus-low-rank (DPLR) state update \citep{yang2024fla}
\begin{equation}
  \fitmath{S_t = S_{t-1} D_t + \eta_t (v_t - S_{t-1} D_t k_t) u_t^\top,}
  \label{eq:dplr}
\end{equation}
followed by the gated readout
\begin{equation}
  \fitmath{y_t = \operatorname{RMSNormGated}(S_t q_t / \sqrt{d}).}
  \label{eq:readout}
\end{equation}
Here $D_t$ applies input-dependent per-channel decay for selective retention, with full gate parameterizations documented in Appendix~\ref{app:hyperparams}.

\paragraph{Equivalence and Stability Properties.}
With unit-norm keys, identity $P_0$, bounded gates $\beta_t$, and non-negative $\omega_t$, the chunkwise solver preserves the sequential geometry.
Three guarantees follow, proved in Appendix~\ref{app:proofs}.
First, Equations~\ref{eq:gram} to~\ref{eq:cholesky} match the sequential recursion of Equations~\ref{eq:woodbury-aux} and~\ref{eq:woodbury} identically for $u_t$, $\ell_t$, and $P_{\text{end}}$.
Second, Equations~\ref{eq:woodbury} and~\ref{eq:shrink} keep $P_t$ symmetric positive-definite up to $I_d$ with $0 < \ell_t \le 1$.
Third, Equation~\ref{eq:akl} obeys
\begin{equation}
  0 < \eta_t \ell_t \le \beta_t < 1,
  \label{eq:contraction}
\end{equation}
contracting the current key's reconstruction residual and reducing to $\beta_t$ for orthogonal keys or disabled whitening.

\paragraph{Depth-Selective Precision Routing.}
Packing $S_t$ with $I_d - P_t$ unifies full-rank Cholesky--Woodbury updates with zero-precision diagonal-decay KDA \citep{kimi2025linear} when $\rho_{\max} = 0$ fixes $P_t = I_d$.
Because curvature concentrates in early intake and deep hubs, CW-KDN activates full-rank $P_t$ on $K = 16$ U-shaped layers and routes 11 quiet trunk layers to fused zero-precision kernels.

\subsection{Disentangled Recurrent Distillation}
\label{sec:method-fk2r}

\begin{table*}[t]
  \centering
  \renewcommand{\arraystretch}{0.83}
  \resizebox{\textwidth}{!}{%
  \begin{tabular}{lccccccccc}
    \toprule
    \textbf{Model} & \textbf{Params} & \textbf{PPL} $\downarrow$ & \textbf{RULER-8K} $\uparrow$ & \textbf{RULER-32K} $\uparrow$ & \textbf{LongBench} $\uparrow$ & \textbf{ARC-C} $\uparrow$ & \textbf{HellaSwag} $\uparrow$ & \textbf{MMLU} $\uparrow$ & \textbf{GSM8K} $\uparrow$ \\
    \midrule
    \rowcolor{refrow}
    Native Qwen3-4B & 4.02B & 14.58 & 93.56 & 90.78 & 48.50 & 53.84 & 68.55 & 70.03 & 86.73 \\
    \midrule
    GLA & 4.31B & 14.95 & 59.96 & 37.91 & 28.98 & 50.17 & 64.74 & 45.34 & 39.88 \\
    Official FLA GDN & 4.74B & 14.88 & 64.85 & 44.14 & 29.62 & \textbf{51.28} & 65.70 & 50.09 & 43.52 \\
    DeltaProduct & 5.31B & 15.47 & 58.88 & 40.12 & 25.95 & 47.44 & 62.80 & 41.64 & 21.83 \\
    Preconditioned GDN & 4.74B & 14.91 & 63.61 & 41.76 & 30.79 & 50.68 & 65.61 & 50.83 & 42.61 \\
    \rowcolor{oursrow}
    \textbf{CW-KDN (ours)} & \textbf{4.28B} & \textbf{14.32} & \textbf{73.37} & \textbf{53.76} & \textbf{31.51} & 50.94 & \textbf{66.91} & \textbf{57.40} & \textbf{54.36} \\
    \bottomrule
  \end{tabular}}
  \caption{End-to-end 75\%-hybrid Qwen3-4B results under matched 20K Stage~2 distillation alongside the 36-layer full-attention native backbone across FineWeb-1M perplexity, 13-task RULER, 21-task LongBench v1, normalized ARC-C and HellaSwag, 5-shot MMLU, and strict 5-shot GSM8K. Bold marks the best hybrid.}
  \label{tab:main}
\end{table*}

To break softmax free-riding without triggering generative collapse, FK2R trains on synthetic multi-fact examples pairing a prefix $\cC$, a query $\cQ$, and mixed-length codes $a$ spanning four to eight digits so the decoder cannot overfit to a fixed output length.
A checkpointed pass over prefix $\cC$ populates both recurrent states and softmax caches.
Query supervision then alternates between an isolated branch on most steps, which strips prefix entries from softmax caches so gradients pass strictly through recurrent memory, and a retained branch on the remaining steps, which keeps caches intact to preserve full-KV retrieval.

On answer tokens, we supervise against a frozen full-attention teacher $\cT$ over prefix $\cC$:
\begin{equation}
  \cL_{\text{ans}} = \cL_{\text{CE}}^{(w)} + \lambda_{\text{KL}}\,\cL_{\text{KL}}^{(w)} + \lambda_{\text{feat}}\,\cL_{\text{feat}}.
  \label{eq:fk2r-loss}
\end{equation}
Here $\cL_{\text{CE}}^{(w)}$ and $\cL_{\text{KL}}^{(w)}$ weight leading digits via descending weights $w_j$ in Appendix~\ref{app:hyperparams}, $\cL_{\text{feat}}$ aligns last hidden states to $\cT$, and $\lambda_{\text{KL}}$ and $\lambda_{\text{feat}}$ scale the Kullback--Leibler (KL) and feature terms.
Every second step computes a length-scaled KL anchor up to 10K tokens against $\cT$ on natural, retrieval, and chat text with decoupled norm clipping while tethering trunk and $D_t$ updates to Stage~2.
During isolated teacher forcing, random answer-digit corruption discourages teacher-forced copying across a five-stage curriculum in Appendix~\ref{app:hyperparams}.

\section{Experiments}
\label{sec:experiments}

\subsection{Experimental Setup}
\label{sec:exp-setup}

\paragraph{Backbone and Baselines.}
All models convert Qwen3-4B \citep{yang2025qwen3} into a 75\%-linear hybrid keeping 9 evenly spaced softmax layers and linearizing 27 layers, with CW-KDN routing $K = 16$ U-shaped layers to full-rank $P_t$ in Appendix~\ref{app:hyperparams}.
We compare GLA \citep{yang2024gated} with matched GQA heads, the official Flash Linear Attention (FLA) implementation of GDN \citep{yang2025gated,yang2024fla}, DeltaProduct \citep{siems2025deltaproduct} with two Householder transitions, and Preconditioned GDN \citep{tumma2026preconditioned} against CW-KDN.

\paragraph{Training.}
Every hybrid undergoes matched three-stage distillation on a decontaminated 100M-token FineWeb corpus \citep{penedo2024fineweb} using AdamW \citep{loshchilov2019decoupled} with higher gate learning rates and zero weight decay on gate, decay, and precision parameters.
Training runs 1,200 Stage~0 alignment steps at 2K to 4K, 800 Stage~1 frozen-backbone KL steps up to 8K, and 1,200 Stage~2 rank-64 low-rank adaptation (LoRA) \citep{hu2022lora} steps up to 20K tokens, followed in Section~\ref{sec:exp-fk2r} by a 1,800-step rank-32 FK2R schedule with selective plasticity and dual-horizon anchoring in Appendix~\ref{app:hyperparams}.

\paragraph{Evaluation.}
We evaluate held-out FineWeb-1M perplexity, 13-task RULER at 8K and 32K with 100 examples per task \citep{hsieh2024ruler}, 21-task LongBench v1 \citep{bai2024longbench}, normalized ARC-C \citep{clark2018think} and HellaSwag \citep{zellers2019hellaswag}, 5-shot MMLU \citep{hendrycks2021measuring}, strict 5-shot GSM8K \citep{cobbe2021training} via lm-eval \citep{gao2024lmeval}, and scratch Zoology multi-query associative recall (MQAR) \citep{arora2024zoology}.
Causal isolation uses greedy decoding on counterfactual pairs and official RULER prompts, while 4K to 128K latency and peak memory are measured under exact 4K-segmented prefill on one 80GB NVIDIA H800 GPU in bfloat16.

\begin{table*}[t]
  \centering
  \renewcommand{\arraystretch}{0.83}
  \setlength{\tabcolsep}{7.0pt}
  \resizebox{\textwidth}{!}{%
  \begin{tabular}{lcccccccc}
    \toprule
    \textbf{Model} & \textbf{Single-Doc} & \textbf{Multi-Doc} & \textbf{Summ.} & \textbf{Few-Shot} & \textbf{Synthetic} & \textbf{Code} & \textbf{Core-6} & \textbf{Full-21} $\uparrow$ \\
    \midrule
    \rowcolor{refrow}
    Native Qwen3-4B & 47.53 & 40.45 & 24.39 & 62.61 & 65.50 & 61.08 & 58.36 & 48.50 \\
    \midrule
    GLA & 30.19 & 18.91 & 19.53 & 42.98 & 29.39 & 36.96 & 27.15 & 28.98 \\
    Official FLA GDN & 27.31 & 16.62 & 18.14 & 48.64 & \textbf{31.97} & 41.66 & 28.79 & 29.62 \\
    DeltaProduct & 25.79 & 15.20 & 16.25 & 46.48 & 18.09 & 37.88 & 24.67 & 25.95 \\
    Preconditioned GDN & 30.36 & 19.91 & 19.70 & \textbf{50.08} & 29.11 & 39.55 & \textbf{29.75} & 30.79 \\
    \rowcolor{oursrow}
    \textbf{CW-KDN (ours)} & \textbf{32.95} & \textbf{20.07} & \textbf{21.16} & 48.86 & 27.17 & \textbf{44.04} & 29.17 & \textbf{31.51} \\
    \bottomrule
  \end{tabular}}
  \caption{LongBench v1 six-category breakdown alongside Core-6 and Full-21 averages across all 21 tasks under matched 20K Stage~2 distillation. Bold marks the best hybrid.}
  \label{tab:longbench}
\end{table*}

\subsection{Long-Context and Downstream Results}
\label{sec:exp-main}

Table~\ref{tab:main} compares all hybrids under matched 20K Stage~2 distillation.
At the smallest 4.28B parameter footprint, CW-KDN lowers FineWeb-1M perplexity to 14.32 below native Qwen3-4B and leads seven of eight benchmarks while tracking FLA GDN closely on ARC-C.
Over FLA GDN and Preconditioned GDN, CW-KDN lifts RULER-8K by 8.52 and 9.76 points to 73.37, RULER-32K by 9.62 and 12.00 points to 53.76, MMLU by 7.31 and 6.57 points to 57.40, and GSM8K by 10.84 and 11.75 points to 54.36.
Combining GQA-shared per-channel decay $D_t$ and query--key normalization with U-shaped preconditioning on $K = 16$ layers preserves repeated-word frequency tracking across the 11 zero-precision trunk layers while sharpening multi-key retrieval, with precision and 28K ablations in Section~\ref{sec:exp-ablation} and Appendix~\ref{app:ablations}.

Table~\ref{tab:longbench} breaks LongBench v1 down by category.
CW-KDN leads Full-21 at 31.51 and wins four of six categories across Single-Doc QA at 32.95, Multi-Doc QA at 20.07, Summarization at 21.16, and Code at 44.04, while Preconditioned GDN leads Few-Shot and Core-6 and FLA GDN leads Synthetic tasks.

\begin{table*}[t]
  \centering
  \renewcommand{\arraystretch}{0.81}
  \setlength{\tabcolsep}{4.0pt}
  \resizebox{\textwidth}{!}{%
  \begin{tabular}{lccccccccccc}
    \toprule
    \multirow{2}{*}{\textbf{Model}} & \textbf{Ret.} & \multicolumn{6}{c}{\textbf{In-Dist.\ 2K Query-Local} $\uparrow$} & \textbf{32:4} & \multicolumn{3}{c}{\textbf{OOD RULER QL} $\uparrow$} \\
    \cmidrule(lr){2-2} \cmidrule(lr){3-8} \cmidrule(lr){9-9} \cmidrule(lr){10-12}
    & 32:4 & 4:1 & 8:4 & 16:4 & 32:1 & 32:4 & 32:16 & Dig.\ & 2K Dig.\ & 2K P6/F7 & 8K P6/F7 \\
    \midrule
    \multicolumn{12}{l}{Pre-FK2R Distilled Hybrids and From-Scratch Pretrained Open-Weight Hybrids} \\
    All 8 Distilled Hybrids & 35.9--79.3 & 0.0 & 0.0 & 0.0 & 0.0 & 0.0 & 0.0 & 0.0--9.3 & 3.3--22.9 & 0.0 / 0.0 & 0.0 / 0.0 \\
    Qwen3.5-4B & 100.0 & 0.0 & 0.0 & 0.0 & 0.0 & 0.0 & 0.0 & 7.3 & 4.6 & 0.0 / 0.0 & 0.0 / 0.0 \\
    Granite-4.0-H-Micro & 80.5 & 0.0 & 0.0 & 0.0 & 0.0 & 0.0 & 0.0 & 6.0 & 2.9 & 0.0 / 0.0 & 0.0 / 0.0 \\
    \midrule
    \multicolumn{12}{l}{After Gradient-Anchored FK2R from Matched 20K Initialization} \\
    GLA & 64.1 & 0.0 & 0.0 & 0.0 & 0.0 & 0.0 & 0.0 & 9.8 & 7.1 & 0.0 / 0.0 & 0.0 / 0.0 \\
    DeltaProduct & 28.1 & 0.0 & 0.0 & 0.0 & 0.0 & 0.0 & 0.0 & 9.6 & 10.4 & 0.0 / 0.0 & 0.0 / 0.0 \\
    Official FLA GDN & \textbf{100.0} & 89.1 & 68.4 & 39.1 & 13.3 & 8.4 & 5.9 & 58.2 & 42.9 & 0.0 / 0.0 & 0.0 / 0.0 \\
    Preconditioned GDN & \textbf{100.0} & \textbf{100.0} & 88.7 & 61.7 & 14.8 & 19.1 & 14.1 & 69.6 & 20.8 & 0.0 / 0.0 & 0.0 / 0.0 \\
    \rowcolor{oursrow}
    \textbf{CW-KDN (ours)} & \textbf{100.0} & \textbf{100.0} & \textbf{97.3} & \textbf{85.2} & \textbf{25.8} & \textbf{28.3} & \textbf{19.2} & \textbf{74.6} & \textbf{100.0} & \textbf{100.0} / \textbf{90.0} & \textbf{87.5} / \textbf{75.0} \\
    \bottomrule
  \end{tabular}}
  \caption{Causal isolation experiment comparing intact-KV Ret.\ at 32:4 and Query-Local masking, with 0.0\% Recurrent-Erased recall and no counterfactual disagreements across 4:1 to 32:4. Middle: 2K capacity over 4 to 32 facts on 64 pairs at 32:1 and 32:4, 32 elsewhere, and 16 to 32 on pretrained hybrids. Right: 2K per-digit recall, unconstrained 6-digit P6, and digit-constrained 7-digit F7 on $n{=}40$ RULER prompts, all at 0.0\% unconstrained 7-digit match.}
  \label{tab:fk2r}
\end{table*}

\subsection{Architecture and Operator Ablations}
\label{sec:exp-ablation}

\paragraph{4B Component, Precision, and Depth Ablation.}
Table~\ref{tab:abl-cwkdn} isolates CW-KDN's depth-selective precision allocation and backbone components under frozen-backbone distillation across Stages~0 and~1.
Routing full-rank $P_t$ to $K = 16$ U-shaped layers achieves the lowest 0.1304 KL alongside an a priori $K = 13$ split and beats uniform $K = 27$ on RULER-8K and 32K, whereas detaching $P_t$ or removing AKL drops RULER-8K by 6.8 and 7.5 points.
On the $K = 0$ trunk, dropping short convolution lifts 32K by 4.8 points, ruling out local mixing as the margin over GDN, whereas scalar decay costs 12.0 RULER-8K points and query--key normalization and identity activations provide the remaining geometric gains.
After Stage~2 LoRA adaptation in Appendix~\ref{app:ablations}, U-shaped $K = 16$ gains 1.85 RULER-8K and 1.86 RULER-32K points over uniform $K = 27$ while leading MMLU at 57.40 and preserving full-rank 8K isolated transfer where $K = 0$ and $b = 8$ stay at 0.0\%.

\begin{table}[t]
  \centering
  \scriptsize
  \renewcommand{\arraystretch}{0.76}
  \setlength{\tabcolsep}{3.8pt}
  \setlength{\aboverulesep}{0.7pt}
  \setlength{\belowrulesep}{0.7pt}
  \begin{tabular*}{\columnwidth}{@{\extracolsep{\fill}}lcccc@{}}
    \toprule
    \textbf{75\%-Hybrid Variant} & \textbf{KL}$\downarrow$ & \textbf{PPL}$\downarrow$ & \textbf{R8K}$\uparrow$ & \textbf{R32K}$\uparrow$ \\
    \midrule
    Official FLA GDN & 0.1861 & 15.25 & 48.20 & 31.56 \\
    \midrule
    \rowcolor{oursrow}
    \textbf{CW-KDN (ours, $K{=}16$ U-Shaped)} & \textbf{0.1304} & 14.59 & 62.32 & 41.97 \\
    \quad A Priori U-13 ($K{=}13$) & \textbf{0.1304} & 14.59 & 61.60 & 40.54 \\
    \quad Block-Diagonal ($b{=}8$) & 0.1309 & \textbf{14.55} & 66.17 & 46.33 \\
    \quad Uniform Full-Rank ($K{=}27$) & 0.1323 & 14.56 & 61.30 & 40.18 \\
    \quad w/ Detached $P_t$ Backward & 0.1475 & 14.72 & 54.52 & 38.88 \\
    \quad w/o AKL & 0.1484 & 14.72 & 53.81 & 34.15 \\
    \midrule
    Zero-Precision ($K{=}0$, w0) & 0.1324 & 14.56 & 67.18 & 43.88 \\
    \quad w/o ShortConv & 0.1340 & 14.58 & \textbf{67.48} & \textbf{48.71} \\
    \quad w/o Pretrained QK-Norm & 0.1347 & 14.58 & 64.63 & 45.94 \\
    \quad w/ SiLU Activation & 0.1473 & 14.74 & 65.36 & 43.79 \\
    \quad w/ Scalar Decay & 0.1447 & 14.68 & 55.17 & 38.09 \\
    \bottomrule
  \end{tabular*}
  \caption{Precision-allocation and backbone component ablation on 4B hybrids across Stages~0 and~1 against 4.74B FLA GDN, reporting PPL and 32-example-per-task RULER.}
  \label{tab:abl-cwkdn}
\end{table}

\paragraph{Scratch-Trained MQAR Micro-Ablations.}
On two-layer Zoology MQAR under near-matched state budgets in Appendix~\ref{app:ablations}, exact-gradient BD-8 leads Standard at 94.74\% and beats w0 by 6.8 Hard points behind Preconditioned GDN and DeltaProduct, whereas detaching $P_t$ backward costs 5.8 points.
Across three seeds, removing AKL drops accuracy by 15.6 points, removing $\omega_t$ write-gating or using trust-region normalization costs 7.0 points each, removing chunk shrinkage triggers rank-collapse divergence, and block size 8 beats finer and coarser partitions.

\begin{figure*}[t]
  \centering
  \includegraphics[width=\textwidth]{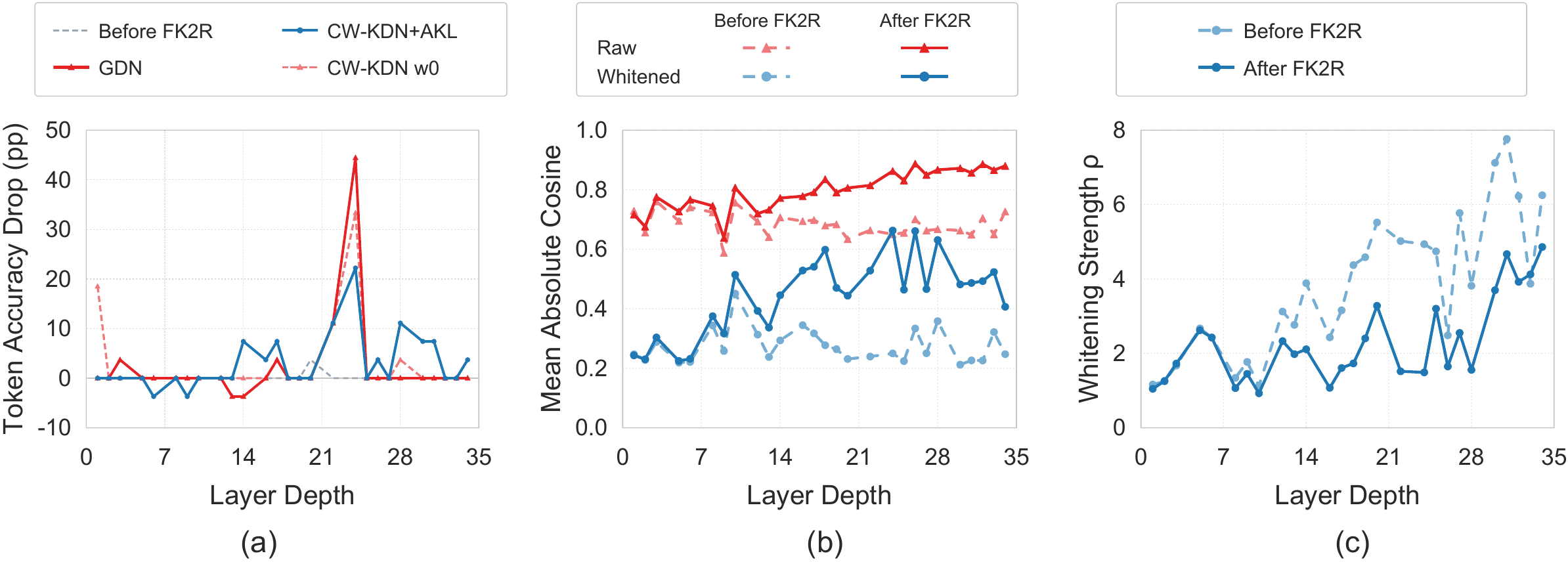}
  \caption{Layerwise analysis across the 27 linear layers: Panel a shows single-layer erasure where full-rank preconditioning spreads memory across mid-to-deep hubs rather than bottlenecking at Layer~24, Panel b compares off-diagonal key cosine before and after whitening, and Panel c tracks the U-shaped whitening strength $\rho$ across depth.}
  \label{fig:analysis1}
\end{figure*}

\subsection{Disentangling Recurrent Memory}
\label{sec:exp-fk2r}

Table~\ref{tab:fk2r} reports the large-sample causal isolation experiment before and after FK2R training.

\paragraph{Absence of Standalone Recurrent Recall.}
Before FK2R, all eight Stage~2 hybrids fall to 0.0\% isolated recall despite 35.9\%--79.3\% synthetic and up to 100.0\% RULER intact-KV recall, mirrored by pretrained Qwen3.5-4B and Granite-4.0-H-Micro.
Appendix~\ref{app:case} separates softmax free-riding in 75\%-linear hybrids from coupled dependence in Granite, alongside 6.3- to 6.6-fold linear gradient boosts and frozen probes reaching 62.5\%--100.0\% post-FK2R.

\paragraph{Capacity Curve and Out-of-Distribution Whitening.}
After FK2R, GLA and DeltaProduct remain at 0.0\% even at four facts, whereas CW-KDN reaches 100.0\% at four facts, 97.3\% at eight, and 85.2\% at sixteen facts with uniform recall across all four prefix quartiles from 84.6\% to 85.5\%, outperforming Preconditioned GDN by 23.5 points and FLA GDN by 46.1 points.
At 32-fact saturation, CW-KDN sustains 25.8\%, 28.3\%, and 19.2\% exact 6-digit recall across 1, 4, and 16 queries with 74.6\% per-digit accuracy at 32:4 and 100.0\% intact-KV retention, where the slight 32:1 to 32:4 margin reflects 51 extra single-query filler tokens and Stage~S4 multi-query sampling.

\begin{table}[t]
  \centering
  \renewcommand{\arraystretch}{0.82}
  \setlength{\tabcolsep}{2.8pt}
  \resizebox{\columnwidth}{!}{%
  \begin{tabular}{lcccc}
    \toprule
    \textbf{FK2R Variant} & \textbf{QL 32:1} & \textbf{QL 32:4} & \textbf{QL 32:16} & \textbf{Ret 32:16} \\
    \midrule
    \rowcolor{oursrow}
    \textbf{Unanchored FK2R} & 25.8 & \textbf{35.0} & \textbf{34.0} & \textbf{99.2} \\
    w/o 20\% Retained Branch & 21.1 & 23.2 & 15.8 & 22.7 \\
    w/o Digit Corruption & 25.0 & 26.6 & 16.7 & 91.0 \\
    w/o Teacher KL \& Feat & \textbf{36.7} & 32.2 & 22.3 & 95.3 \\
    w/o 5-Stage Curriculum & 20.3 & 21.1 & 17.3 & 96.5 \\
    \bottomrule
  \end{tabular}}
  \caption{Leave-one-out ablation on Stage~1 unanchored 6-digit FK2R for CW-KDN w0 over 64 pairs at 32:1 and 32:4 and 32 at 32:16 in field accuracy, with 0.0\% erased recall across all settings.}
  \label{tab:abl-fk2r}
\end{table}

Zero-shot Query-Local transfer on official RULER separates U-shaped full-rank preconditioning on repetitive-distractor single-needle prompts in Table~\ref{tab:fk2r}.
Unconstrained greedy decoding under CW-KDN recalls the exact 6-digit prefix on 100.0\% of 2K-S1 and 87.5\% of 8K-S1 prompts with 96.3\% six-digit accuracy at four times the 2K FK2R training length, while emitting a period at step seven due to six-digit training prevalence.
Constraining the first seven tokens to digits without retraining yields 90.0\% strict 7-digit match at 2K and 75.0\% at 8K with average seventh-digit ranks of 1.25 and 1.43 among ten digits, surpassing uniform 27-layer whitening by 12.5 points on both 8K prefix and 7-digit recall while all zero-precision, block-diagonal, and external baselines remain at 0.0\%.
On unseen natural essays in 8K-S2, CW-KDN reaches 5.0\% unconstrained prefix and 5.0\% strict 7-digit match compared with 0.0\% across all baselines, while 8K-MK1 and open-domain QA on RULER 8K-QA1 and LongBench define current scope boundaries for synthetic single-needle disentanglement in Appendix~\ref{app:transfer}.

\begin{table}[t]
  \centering
  \renewcommand{\arraystretch}{0.76}
  \setlength{\tabcolsep}{3.2pt}
  \setlength{\aboverulesep}{0.8pt}
  \setlength{\belowrulesep}{0.8pt}
  \resizebox{\columnwidth}{!}{%
  \begin{tabular}{llccccc}
    \toprule
    \textbf{Model} & \textbf{Stage} & \textbf{PPL} & \textbf{MMLU} & \textbf{GSM8K} & \textbf{R8K} & \textbf{R32K} \\
    \midrule
    \multirow{2}{*}{Official FLA GDN} & Pre & 14.88 & 50.1 & 43.5 & 64.9 & 44.1 \\
      & Post & 14.91 & 49.2 & 37.1 & 55.7 & 30.3 \\
    \arrayrulecolor{black!35}\midrule[0.35pt]\arrayrulecolor{black}
    \multirow{2}{*}{Precond.\ GDN} & Pre & 14.91 & 50.8 & 42.6 & 63.6 & 41.8 \\
      & Post & 14.91 & 53.5 & 32.2 & 62.6 & 27.8 \\
    \midrule[0.5pt]
    \rowcolor{oursrow}
    & Pre & \textbf{14.32} & \textbf{57.4} & \textbf{54.4} & \textbf{73.4} & \textbf{53.8} \\
    \rowcolor{oursrow}
    \multirow{-2}{*}{\textbf{CW-KDN (ours)}} & Post & \textbf{14.29} & \textbf{59.2} & \textbf{55.7} & \textbf{72.9} & \textbf{44.8} \\
    \midrule[0.5pt]
    \multirow{2}{*}{Unanch.\ FK2R} & Pre & 14.56 & 55.0 & 49.0 & 65.0 & 43.8 \\
      & Post & 16.04 & 43.1 & 1.3 & 8.3 & 3.5 \\
    \bottomrule
  \end{tabular}}
  \caption{Intact-cache retention across Stage~2 Pre and post-FK2R Post stages alongside Stage~1 initialized unanchored FK2R. Lower PPL and higher MMLU, GSM8K, and RULER-8K/32K are better, with bold marking stage bests.}
  \label{tab:abl-retention}
\end{table}

\paragraph{FK2R Ablations, Retention, and Modular Dissociation.}
In the Stage~1 unanchored ablation in Table~\ref{tab:abl-fk2r}, dropping any component cuts 16-query recall by 11.7 to 18.2 points, omitting the retained branch collapses intact-KV recall to 22.7\%, and coupled clipping damps isolated recall to 4.3\%.
In Table~\ref{tab:abl-retention}, unanchored FK2R collapses GSM8K to 1.3 and RULER-8K to 8.3, whereas selective-plasticity dual-horizon anchoring on CW-KDN lowers perplexity to 14.29, lifts MMLU to 59.2 and GSM8K to 55.7, retains 99.3\% of RULER-8K at 72.9, and raises post-FK2R RULER-32K to 44.8.
Appendix~\ref{app:ablations} isolates the retention drift of unconstrained short-anchor FK2R on uniform $K = 27$: freezing $D_t$ keeps 72.9 RULER-8K, 43.3 RULER-32K, and 53.4 GSM8K yet blocks 8K-S1 distractor gating at 0.0\% F7, whereas tethering $D_t$ at 4\% learning rate unlocks 75.0\% 8K-S1 F7 alongside 44.8 RULER-32K and 55.7 GSM8K.
Modular transplantation on unconstrained FK2R confirms this locus over 1,300 RULER-32K and 1,319 GSM8K examples: restoring pre-FK2R backbones onto post-FK2R linear layers keeps GSM8K within 0.9 points while cutting 32:4 recall to 11.3\%, whereas pairing pre-FK2R linear layers with post-FK2R backbones preserves 52.58 to 53.79 RULER-32K and 55.19 to 55.72 GSM8K at 0.0\% isolated recall.

\subsection{Mechanistic Analysis and Efficiency}
\label{sec:exp-analysis}

\paragraph{Depth-Wise Dispersion and Key Whitening.}
Single-layer erasure in Figure~\ref{fig:analysis1}a confirms pre-FK2R erasure barely alters outputs, post-FK2R FLA GDN drops 44.4 points in token accuracy at Layer~24, and full-rank whitening halves that token peak while spreading field-level memory across six mid-to-deep hubs in Table~\ref{tab:app-layer-erase}.
Figures~\ref{fig:analysis1}b and~\ref{fig:analysis1}c show whitening halving mean off-diagonal key cosine as $\rho$ forms a 26-fold U-shaped depth profile peaking in layers 1 to 3 and 25 to 34 while staying quiescent across intermediate trunk layers.

\begin{figure}[t]
  \centering
  \includegraphics[width=\columnwidth]{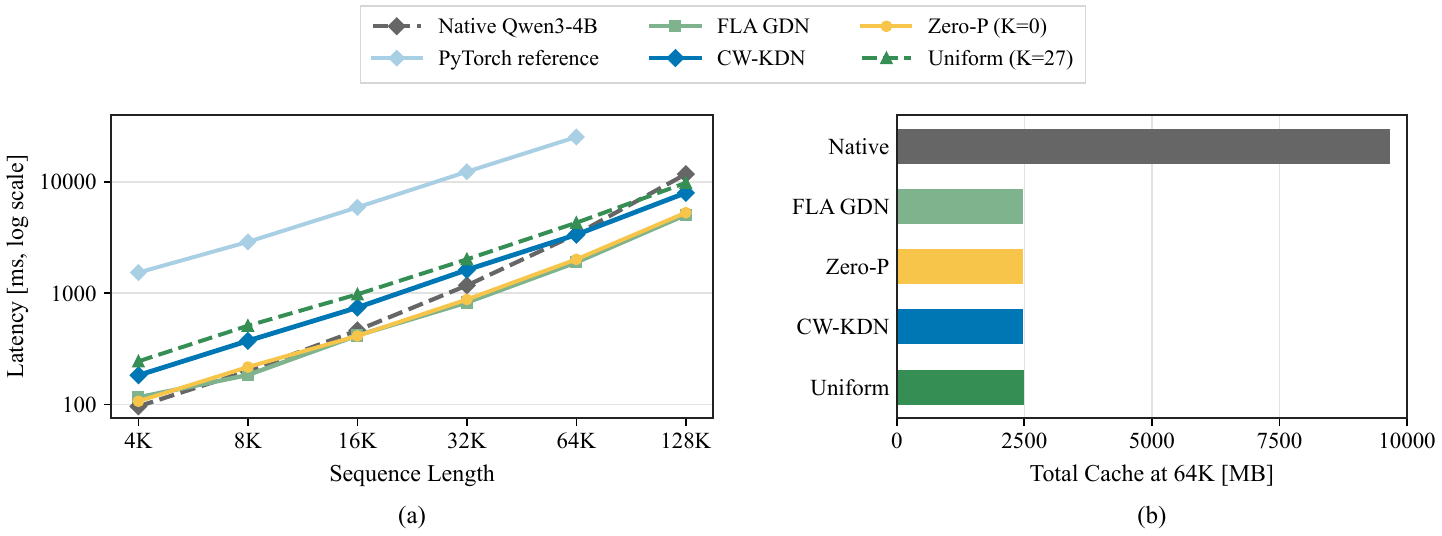}
  \caption{Long-context prefill latency and cache footprint: Panel a shows 4K to 128K segmented prefill where CW-KDN beats native latency at 64K and reaches 1.47 times native speed at 128K between its $K{=}0$ and $K{=}27$ ablations, while Panel b shows 74.3\% smaller 64K cache at 16.35~GB peak memory.}
  \label{fig:analysis2}
\end{figure}

\paragraph{Prefill Throughput, Selective Whitening, and Cache Memory.}
Figure~\ref{fig:analysis2} reports 4K to 128K prefill matching unsegmented outputs within one bfloat16 rounding unit, lowering 64K peak memory to 16.35~GB below native 23.00~GB, sustaining batch-12 32K serving where native Qwen3-4B runs out of memory at 26.8K prefill and 127.8 decode tokens per second under 54.93~GB peak memory, and cutting 64K cache by 74.3\% to 2,482.9~MB with $P_t$ adding 8.4~MB over $K = 0$.
The fused Triton solver accelerates full-rank prefill sixfold over pure PyTorch, and routing 11 quiet trunk layers to fused zero-precision kernels cuts 64K latency by 21.8\% over uniform $K = 27$ from 4,291.6~ms to 3,355.9~ms, or 3,143.8~ms at $K = 13$, beating native Qwen3-4B at 64K and reaching 1.47 times native speed at 128K while outperforming block-diagonal whitening across all lengths.
Post-hoc pruning in Appendix~\ref{app:full-benchmarks} confirms this U-shaped allocation: disabling $P_t$ across all layers drops 32-fact recall to 1.6\% and RULER-8K by 18.8 points, whereas activating $P_t$ only on early layers 1 to 3 nears $K = 0$ latency at 2,291.0~ms with 18.8\% recall while activating nine deep layers without layers 1 to 3 stays at 1.6\%, establishing early whitening as a primary decorrelation stage.

\section{Related Work}
\label{sec:related}

\paragraph{Gated Recurrences and Delta Memory.}
Linear attention and state-space models compress context into fixed memory \citep{katharopoulos2020transformers,choromanski2021rethinking,peng2021random,sun2023retentive,peng2023rwkv,yang2024gated,beck2024xlstm,gu2024mamba,dao2024transformers}, while delta rules \citep{schmidhuber1992learning,schlag2021linear,yang2024parallelizing,yang2025gated,kimi2025linear} and test-time, Householder, or expanded-state variants \citep{sun2025learning,behrouz2025titans,siems2025deltaproduct,liu2025scalernn} sharpen updates.
Unlike MesaNet's iterative conjugate gradients \citep{von2026mesanet} and per-head Preconditioned DeltaNet \citep{tumma2026preconditioned}, CW-KDN keeps a GQA-shared write-gated precision state via exact Cholesky--Woodbury solves, cross-chunk adjoints, and residual-contracting AKL steps, beating Preconditioned GDN in 4B distillation and FK2R.

\paragraph{Hybrid Models and Linearization.}
Because pure recurrences lag on dense copying \citep{arora2024zoology,arora2024simple,jelassi2024repeat}, hybrids mix softmax with linear or state-space layers \citep{lieber2024jamba,ren2025samba,glorioso2024zamba,dong2025hymba,kimi2025linear}, while linearization converts Transformers via feature maps \citep{kasai2021finetuning,zhang2024hedgehog}, distillation \citep{wang2024mamba}, adapters \citep{zhang2025lolcats}, or key pooling \citep{lan2025liger}.
Whereas prior work evaluates intact caches, our experiment isolates recurrent memory from softmax caching and FK2R trains linear layers under prefix masking.

\section{Conclusion}
\label{sec:conclusion}

We tested whether linear layers in hybrid LLMs store standalone memories or free-ride on softmax caches, finding via causal isolation that eight distilled and two pretrained hybrids drop to zero exact recall without softmax prefixes.
To resolve free-riding and key cross-talk jointly, we introduced CW-KDN with U-shaped Cholesky--Woodbury preconditioning and AKL contraction alongside selective-plasticity dual-horizon FK2R.
On 75\%-hybrid Qwen3-4B at one quarter KV cache and 16.35~GB memory, CW-KDN leads matched distillation, cuts 64K and 128K prefill below native latency, and unlocks 85.2\% 16-fact recall with 87.5\% prefix and 75.0\% 7-digit 8K RULER transfer while lifting perplexity, MMLU, and GSM8K.

\pagebreak
\section*{Limitations}

First, any fixed-size recurrent state faces an intrinsic capacity boundary relative to unbounded softmax key--value caching.
Under prefix masking, standalone linear layers saturate as fact density scales to 32 concurrent entries, and zero-shot isolated transfer from 2K synthetic key--value training concentrates on single-needle 2K and 8K prompts with initial 5.0\% transfer to unseen natural-language essays while multi-key RULER and open-domain QA remain bounded by single-needle synthetic supervision.
Moreover, while frozen-state linear probing in Appendix~\ref{app:case} confirms chance-level decodability before FK2R under high fact density, nonlinear decoders or finer internal probes could uncover weak residual traces in low-load prefixes.

Second, our training experiments focus on post-training linearization at the 4B scale, isolating KDA-style per-channel decay through zero-precision trunk ablations and scratch MQAR comparisons without separately distilling a non-shared 4B Official KDA model.
Extending prefix-masked disentanglement to large-scale hybrid pretraining from scratch across larger parameter counts and broader hybrid ratios requires compute beyond post-training regimes, so joint pretraining dynamics between standalone recurrent memory and open-domain reasoning remain an open direction.
Finally, while U-shaped depth-selective routing lowers 64K and 128K prefill latency below native attention, active full-rank precision updates still carry higher arithmetic intensity than zero-precision kernels at short sequence lengths, leaving room for deeper hardware-level kernel fusion.

\bibliography{custom}

\begin{thebibliography}{47}
\providecommand{\natexlab}[1]{#1}

\bibitem[{Arora et~al.(2024{\natexlab{a}})Arora, Eyuboglu, Timalsina, Johnson,
  Poli, Zou, Rudra, and R{\'e}}]{arora2024zoology}
Simran Arora, Sabri Eyuboglu, Aman Timalsina, Isys Johnson, Michael Poli, James
  Zou, Atri Rudra, and Christopher R{\'e}. 2024{\natexlab{a}}.
\newblock Zoology: Measuring and improving recall in efficient language models.
\newblock In \emph{International Conference on Learning Representations
  (ICLR)}.

\bibitem[{Arora et~al.(2024{\natexlab{b}})Arora, Eyuboglu, Zhang, Timalsina,
  Alberti, Zou, Rudra, and R{\'e}}]{arora2024simple}
Simran Arora, Sabri Eyuboglu, Michael Zhang, Aman Timalsina, Silas Alberti,
  James Zou, Atri Rudra, and Christopher R{\'e}. 2024{\natexlab{b}}.
\newblock Simple linear attention language models balance the recall-throughput
  tradeoff.
\newblock In \emph{Proceedings of the 41st International Conference on Machine
  Learning (ICML)}.

\bibitem[{Bai et~al.(2024)Bai, Lv, Zhang, Lyu, Tang, Huang, Du, Liu, Zeng, Hou,
  Dong, Tang, and Li}]{bai2024longbench}
Yushi Bai, Xin Lv, Jiajie Zhang, Hongchang Lyu, Jiankai Tang, Zhidian Huang,
  Zhengxiao Du, Xiao Liu, Aohan Zeng, Lei Hou, Yuxiao Dong, Jie Tang, and
  Juanzi Li. 2024.
\newblock {LongBench}: A bilingual, multitask benchmark for long context
  understanding.
\newblock In \emph{Proceedings of the 62nd Annual Meeting of the Association
  for Computational Linguistics (ACL)}.

\bibitem[{Beck et~al.(2024)Beck, P{\"o}ppel, Spanring, Auer, Prudnikova, Kopp,
  Klambauer, Brandstetter, and Hochreiter}]{beck2024xlstm}
Maximilian Beck, Korbinian P{\"o}ppel, Markus Spanring, Andreas Auer,
  Oleksandra Prudnikova, Michael Kopp, G{\"u}nter Klambauer, Johannes
  Brandstetter, and Sepp Hochreiter. 2024.
\newblock {xLSTM}: Extended long short-term memory.
\newblock In \emph{Advances in Neural Information Processing Systems
  (NeurIPS)}.

\bibitem[{Behrouz et~al.(2025)Behrouz, Zhong, and Mirrokni}]{behrouz2025titans}
Ali Behrouz, Peilin Zhong, and Vahab Mirrokni. 2025.
\newblock Titans: Learning to memorize at test time.
\newblock \emph{arXiv preprint arXiv:2501.00663}.

\bibitem[{Choromanski et~al.(2021)Choromanski, Likhosherstov, Dohan, Song,
  Gane, Sarl{\'o}s, Hawkins, Davis, Mohiuddin, Kaiser, Belanger, Colwell, and
  Weller}]{choromanski2021rethinking}
Krzysztof Choromanski, Valerii Likhosherstov, David Dohan, Xingyou Song,
  Andreea Gane, Tam{\'a}s Sarl{\'o}s, Peter Hawkins, Jared Davis, Afroz
  Mohiuddin, {\L}ukasz Kaiser, David Belanger, Lucy Colwell, and Adrian Weller.
  2021.
\newblock Rethinking attention with performers.
\newblock In \emph{International Conference on Learning Representations
  (ICLR)}.

\bibitem[{Clark et~al.(2018)Clark, Cowhey, Etzioni, Khot, Sabharwal, Schoenick,
  and Tafjord}]{clark2018think}
Peter Clark, Isaac Cowhey, Oren Etzioni, Tushar Khot, Ashish Sabharwal, Carissa
  Schoenick, and Oyvind Tafjord. 2018.
\newblock Think you have solved question answering? try {ARC}, the {AI2}
  reasoning challenge.
\newblock \emph{arXiv preprint arXiv:1803.05457}.

\bibitem[{Cobbe et~al.(2021)Cobbe, Kosaraju, Bavarian, Chen, Jun, Kaiser,
  Plappert, Tworek, Hilton, Nakano, Hesse, and Schulman}]{cobbe2021training}
Karl Cobbe, Vineet Kosaraju, Mohammad Bavarian, Mark Chen, Heewoo Jun,
  {\L}ukasz Kaiser, Matthias Plappert, Jerry Tworek, Jacob Hilton, Reiichiro
  Nakano, Christopher Hesse, and John Schulman. 2021.
\newblock Training verifiers to solve math word problems.
\newblock \emph{arXiv preprint arXiv:2110.14168}.

\bibitem[{Dao and Gu(2024)}]{dao2024transformers}
Tri Dao and Albert Gu. 2024.
\newblock Transformers are {SSM}s: Generalized models and efficient algorithms
  through structured state space duality.
\newblock In \emph{Proceedings of the 41st International Conference on Machine
  Learning (ICML)}.

\bibitem[{Dong et~al.(2025)Dong, Fu, Diao, Byeon, Chen, Mahabaleshwarkar, Liu,
  Van~Keirsbilck, Chen, Suhara, Lin, Kautz, and Molchanov}]{dong2025hymba}
Xin Dong, Yonggan Fu, Shizhe Diao, Wonmin Byeon, Zijia Chen, Ameya~Sunil
  Mahabaleshwarkar, Shih-Yang Liu, Matthijs Van~Keirsbilck, Min-Hung Chen,
  Yoshi Suhara, Yingyan Lin, Jan Kautz, and Pavlo Molchanov. 2025.
\newblock Hymba: A hybrid-head architecture for small language models.
\newblock In \emph{International Conference on Learning Representations
  (ICLR)}.

\bibitem[{Gao et~al.(2024)Gao, Tow, Abbasi, Biderman, Black, DiPofi, Foster,
  Golding, Hsu, Le~Noac'h, Li, McDonell, Muennighoff, Ociepa, Phang, Reynolds,
  Schoelkopf, Skowron, Sutawika, Tang, Thite, Wang, Wang, and
  Zou}]{gao2024lmeval}
Leo Gao, Jonathan Tow, Baber Abbasi, Stella Biderman, Sid Black, Anthony
  DiPofi, Charles Foster, Laurence Golding, Jeffrey Hsu, Alain Le~Noac'h,
  Haonan Li, Kyle McDonell, Niklas Muennighoff, Chris Ociepa, Jason Phang,
  Laria Reynolds, Hailey Schoelkopf, Aviya Skowron, Lintang Sutawika, and 5
  others. 2024.
\newblock A framework for few-shot language model evaluation.
\newblock Zenodo.

\bibitem[{Glorioso et~al.(2024)Glorioso, Anthony, Tokpanov, Whittington,
  Pilault, Ibrahim, and Millidge}]{glorioso2024zamba}
Paolo Glorioso, Quentin Anthony, Yury Tokpanov, James Whittington, Jonathan
  Pilault, Adam Ibrahim, and Beren Millidge. 2024.
\newblock Zamba: A compact 7{B} {SSM} hybrid model.
\newblock \emph{arXiv preprint arXiv:2405.16712}.

\bibitem[{Gu and Dao(2024)}]{gu2024mamba}
Albert Gu and Tri Dao. 2024.
\newblock Mamba: Linear-time sequence modeling with selective state spaces.
\newblock In \emph{Conference on Language Modeling (COLM)}.

\bibitem[{Hendrycks et~al.(2021)Hendrycks, Burns, Basart, Zou, Mazeika, Song,
  and Steinhardt}]{hendrycks2021measuring}
Dan Hendrycks, Collin Burns, Steven Basart, Andy Zou, Mantas Mazeika, Dawn
  Song, and Jacob Steinhardt. 2021.
\newblock Measuring massive multitask language understanding.
\newblock In \emph{International Conference on Learning Representations
  (ICLR)}.

\bibitem[{Hsieh et~al.(2024)Hsieh, Sun, Kriman, Acharya, Rekesh, Jia, Zhang,
  and Ginsburg}]{hsieh2024ruler}
Cheng-Ping Hsieh, Simeng Sun, Samuel Kriman, Shantanu Acharya, Dima Rekesh, Fei
  Jia, Yang Zhang, and Boris Ginsburg. 2024.
\newblock {RULER}: What's the real context size of your long-context language
  models?
\newblock In \emph{Conference on Language Modeling (COLM)}.

\bibitem[{Hu et~al.(2022)Hu, Shen, Wallis, Allen-Zhu, Li, Wang, Wang, and
  Chen}]{hu2022lora}
Edward~J. Hu, Yelong Shen, Phillip Wallis, Zeyuan Allen-Zhu, Yuanzhi Li, Shean
  Wang, Lu~Wang, and Weizhu Chen. 2022.
\newblock {LoRA}: Low-rank adaptation of large language models.
\newblock In \emph{International Conference on Learning Representations
  (ICLR)}.

\bibitem[{Jelassi et~al.(2024)Jelassi, Brandfonbrener, Kakade, and
  Malach}]{jelassi2024repeat}
Samy Jelassi, David Brandfonbrener, Sham~M. Kakade, and Eran Malach. 2024.
\newblock Repeat after me: Transformers are better than state space models at
  copying.
\newblock In \emph{Proceedings of the 41st International Conference on Machine
  Learning (ICML)}.

\bibitem[{Kasai et~al.(2021)Kasai, Peng, Zhang, Yogatama, Ilharco, Pappas, Mao,
  Chen, and Smith}]{kasai2021finetuning}
Jungo Kasai, Hao Peng, Yizhe Zhang, Dani Yogatama, Gabriel Ilharco, Nikolaos
  Pappas, Yi~Mao, Weizhu Chen, and Noah~A. Smith. 2021.
\newblock Finetuning pretrained transformers into {RNN}s.
\newblock In \emph{Proceedings of the 2021 Conference on Empirical Methods in
  Natural Language Processing (EMNLP)}.

\bibitem[{Katharopoulos et~al.(2020)Katharopoulos, Vyas, Pappas, and
  Fleuret}]{katharopoulos2020transformers}
Angelos Katharopoulos, Apoorv Vyas, Nikolaos Pappas, and Fran{\c{c}}ois
  Fleuret. 2020.
\newblock Transformers are {RNN}s: Fast autoregressive transformers with linear
  attention.
\newblock In \emph{Proceedings of the 37th International Conference on Machine
  Learning (ICML)}.

\bibitem[{{Kimi Team} et~al.(2025){Kimi Team}, Zhang, Lin, Yao, Hu, Meng, Liu,
  Men, Yang, Li et~al.}]{kimi2025linear}
{Kimi Team}, Yu~Zhang, Zongyu Lin, Xingcheng Yao, Jiaxi Hu, Fanqing Meng,
  Chengyin Liu, Xin Men, Songlin Yang, Zhiyuan Li, et~al. 2025.
\newblock Kimi linear: An expressive, efficient attention architecture.
\newblock \emph{arXiv preprint arXiv:2510.26692}.

\bibitem[{Lan et~al.(2025)Lan, Sun, Hu, Du, and Cheng}]{lan2025liger}
Disen Lan, Weigao Sun, Jiaxi Hu, Jusen Du, and Yu~Cheng. 2025.
\newblock Liger: Linearizing large language models to gated recurrent
  structures.
\newblock In \emph{Proceedings of the 42nd International Conference on Machine
  Learning (ICML)}.

\bibitem[{Lieber et~al.(2024)Lieber, Lenz, Bata, Cohen, Osin, Dalmedigos,
  Safahi, Meirom, Belinkov, Shalev-Shwartz, Abend, Alon
  et~al.}]{lieber2024jamba}
Opher Lieber, Barak Lenz, Hofit Bata, Gal Cohen, Jhonathan Osin, Itay
  Dalmedigos, Erez Safahi, Shaked Meirom, Yonatan Belinkov, Shai
  Shalev-Shwartz, Omri Abend, Raz Alon, et~al. 2024.
\newblock Jamba: A hybrid transformer-{M}amba language model.
\newblock \emph{arXiv preprint arXiv:2403.19887}.

\bibitem[{Liu et~al.(2025)Liu, Gao, and Chen}]{liu2025scalernn}
Kai Liu, Jianfei Gao, and Kai Chen. 2025.
\newblock Scaling up the state size of {RNN} {LLM}s for long-context scenarios.
\newblock In \emph{Proceedings of the 63rd Annual Meeting of the Association
  for Computational Linguistics (Volume 1: Long Papers)}, pages 11516--11529.

\bibitem[{Loshchilov and Hutter(2019)}]{loshchilov2019decoupled}
Ilya Loshchilov and Frank Hutter. 2019.
\newblock Decoupled weight decay regularization.
\newblock In \emph{International Conference on Learning Representations
  (ICLR)}.

\bibitem[{Penedo et~al.(2024)Penedo, Kydl{\'i}{\v{c}}ek, Ben~Allal, Lozhkov,
  Mitchell, Raffel, von Werra, and Wolf}]{penedo2024fineweb}
Guilherme Penedo, Hynek Kydl{\'i}{\v{c}}ek, Loubna Ben~Allal, Anton Lozhkov,
  Margaret Mitchell, Colin Raffel, Leandro von Werra, and Thomas Wolf. 2024.
\newblock The {FineWeb} datasets: Decanting the web for the finest text data at
  scale.
\newblock In \emph{Advances in Neural Information Processing Systems (NeurIPS)
  Datasets and Benchmarks Track}.

\bibitem[{Peng et~al.(2023)Peng, Alcaide, Anthony, Albalak, Arcadinho,
  Biderman, Cao, Cheng, Chung, Grella et~al.}]{peng2023rwkv}
Bo~Peng, Eric Alcaide, Quentin Anthony, Alon Albalak, Samuel Arcadinho, Stella
  Biderman, Huanqi Cao, Xin Cheng, Michael Chung, Matteo Grella, et~al. 2023.
\newblock {RWKV}: Reinventing {RNN}s for the transformer era.
\newblock In \emph{Findings of the Association for Computational Linguistics:
  EMNLP 2023}.

\bibitem[{Peng et~al.(2021)Peng, Pappas, Yogatama, Schwartz, Smith, and
  Kong}]{peng2021random}
Hao Peng, Nikolaos Pappas, Dani Yogatama, Roy Schwartz, Noah~A. Smith, and
  Lingpeng Kong. 2021.
\newblock Random feature attention.
\newblock In \emph{International Conference on Learning Representations
  (ICLR)}.

\bibitem[{Qin et~al.(2022)Qin, Han, Sun, Li, Kong, Barnes, and
  Zhong}]{qin2022devil}
Zhen Qin, Xiaodong Han, Weixuan Sun, Dongxu Li, Lingpeng Kong, Nick Barnes, and
  Yiran Zhong. 2022.
\newblock The devil in linear transformer.
\newblock In \emph{Proceedings of the 2022 Conference on Empirical Methods in
  Natural Language Processing (EMNLP)}, pages 7025--7041.

\bibitem[{Ren et~al.(2025)Ren, Liu, Lu, Shen, Liang, and Chen}]{ren2025samba}
Liliang Ren, Yang Liu, Yadong Lu, Yelong Shen, Chen Liang, and Weizhu Chen.
  2025.
\newblock Samba: Simple hybrid state space models for efficient unlimited
  context language modeling.
\newblock In \emph{International Conference on Learning Representations
  (ICLR)}.

\bibitem[{Schlag et~al.(2021)Schlag, Irie, and Schmidhuber}]{schlag2021linear}
Imanol Schlag, Kazuki Irie, and J{\"u}rgen Schmidhuber. 2021.
\newblock Linear transformers are secretly fast weight programmers.
\newblock In \emph{Proceedings of the 38th International Conference on Machine
  Learning (ICML)}.

\bibitem[{Schmidhuber(1992)}]{schmidhuber1992learning}
J{\"u}rgen Schmidhuber. 1992.
\newblock Learning to control fast-weight memories: An alternative to dynamic
  recurrent networks.
\newblock \emph{Neural Computation}, 4(1):131--139.

\bibitem[{Siems et~al.(2025)Siems, Carstensen, Zela, Hutter, Pontil, and
  Grazzi}]{siems2025deltaproduct}
Julien Siems, Timur Carstensen, Arber Zela, Frank Hutter, Massimiliano Pontil,
  and Riccardo Grazzi. 2025.
\newblock {DeltaProduct}: Improving state-tracking in linear {RNN}s via
  householder products.
\newblock In \emph{Advances in Neural Information Processing Systems
  (NeurIPS)}.

\bibitem[{Sun et~al.(2025)Sun, Li, Dalal, Xu, Vikram, Zhang, Dubois, Chen,
  Wang, Koyejo, Hashimoto, and Guestrin}]{sun2025learning}
Yu~Sun, Xinhao Li, Karan Dalal, Jiarui Xu, Arjun Vikram, Genghan Zhang, Yann
  Dubois, Xinlei Chen, Xiaolong Wang, Sanmi Koyejo, Tatsunori Hashimoto, and
  Carlos Guestrin. 2025.
\newblock Learning to (learn at test time): {RNN}s with expressive hidden
  states.
\newblock In \emph{Proceedings of the 42nd International Conference on Machine
  Learning (ICML)}.

\bibitem[{Sun et~al.(2023)Sun, Dong, Huang, Ma, Xia, Xue, Wang, and
  Wei}]{sun2023retentive}
Yutao Sun, Li~Dong, Shaohan Huang, Shuming Ma, Yuqing Xia, Jilong Xue, Jianyong
  Wang, and Furu Wei. 2023.
\newblock Retentive network: A successor to transformer for large language
  models.
\newblock \emph{arXiv preprint arXiv:2307.08621}.

\bibitem[{Tillet et~al.(2019)Tillet, Kung, and Cox}]{tillet2019triton}
Philippe Tillet, H.~T. Kung, and David Cox. 2019.
\newblock Triton: An intermediate language and compiler for tiled neural
  network computations.
\newblock In \emph{Proceedings of the 3rd ACM SIGPLAN International Workshop on
  Machine Learning and Programming Languages (MAPL)}.

\bibitem[{Tumma et~al.(2026)Tumma, Loo, and Rus}]{tumma2026preconditioned}
Neehal Tumma, Noel Loo, and Daniela Rus. 2026.
\newblock Preconditioned {DeltaNet}: Curvature-aware sequence modeling for
  linear recurrences.
\newblock \emph{arXiv preprint arXiv:2604.21100}.

\bibitem[{Vaswani et~al.(2017)Vaswani, Shazeer, Parmar, Uszkoreit, Jones,
  Gomez, Kaiser, and Polosukhin}]{vaswani2017attention}
Ashish Vaswani, Noam Shazeer, Niki Parmar, Jakob Uszkoreit, Llion Jones,
  Aidan~N. Gomez, {\L}ukasz Kaiser, and Illia Polosukhin. 2017.
\newblock Attention is all you need.
\newblock In \emph{Advances in Neural Information Processing Systems
  (NeurIPS)}.

\bibitem[{von Oswald et~al.(2026)von Oswald, Scherrer, Kobayashi, Versari,
  Yang, Schlegel, Maile, Schimpf, Sieberling, Meulemans
  et~al.}]{von2026mesanet}
Johannes von Oswald, Nino Scherrer, Seijin Kobayashi, Luca Versari, Songlin
  Yang, Maximilian Schlegel, Kaitlin Maile, Yanick Schimpf, Oliver Sieberling,
  Alexander Meulemans, et~al. 2026.
\newblock {MesaNet}: Sequence modeling by locally optimal test-time training.
\newblock In \emph{International Conference on Learning Representations
  (ICLR)}.

\bibitem[{Wang et~al.(2024)Wang, Paliotta, May, Rush, and Dao}]{wang2024mamba}
Junxiong Wang, Daniele Paliotta, Avner May, Alexander~M. Rush, and Tri Dao.
  2024.
\newblock The {M}amba in the {L}lama: Distilling and accelerating hybrid
  models.
\newblock In \emph{Advances in Neural Information Processing Systems
  (NeurIPS)}.

\bibitem[{Yang et~al.(2025{\natexlab{a}})Yang, Li, Yang, Zhang, Hui, Zheng, Yu,
  Gao, Huang, Lv et~al.}]{yang2025qwen3}
An~Yang, Anfeng Li, Baosong Yang, Beichen Zhang, Binyuan Hui, Bo~Zheng, Bowen
  Yu, Chang Gao, Chengen Huang, Chenxu Lv, et~al. 2025{\natexlab{a}}.
\newblock Qwen3 technical report.
\newblock \emph{arXiv preprint arXiv:2505.09388}.

\bibitem[{Yang et~al.(2025{\natexlab{b}})Yang, Kautz, and
  Hatamizadeh}]{yang2025gated}
Songlin Yang, Jan Kautz, and Ali Hatamizadeh. 2025{\natexlab{b}}.
\newblock Gated delta networks: Improving {M}amba2 with delta rule.
\newblock In \emph{International Conference on Learning Representations
  (ICLR)}.

\bibitem[{Yang et~al.(2024{\natexlab{a}})Yang, Wang, Shen, Panda, and
  Kim}]{yang2024gated}
Songlin Yang, Bailin Wang, Yikang Shen, Rameswar Panda, and Yoon Kim.
  2024{\natexlab{a}}.
\newblock Gated linear attention transformers with hardware-efficient training.
\newblock In \emph{Proceedings of the 41st International Conference on Machine
  Learning (ICML)}.

\bibitem[{Yang et~al.(2024{\natexlab{b}})Yang, Wang, Zhang, Shen, and
  Kim}]{yang2024parallelizing}
Songlin Yang, Bailin Wang, Yu~Zhang, Yikang Shen, and Yoon Kim.
  2024{\natexlab{b}}.
\newblock Parallelizing linear transformers with the delta rule over sequence
  length.
\newblock In \emph{Advances in Neural Information Processing Systems
  (NeurIPS)}.

\bibitem[{Yang and Zhang(2024)}]{yang2024fla}
Songlin Yang and Yu~Zhang. 2024.
\newblock {FLA}: A triton-based library for hardware-efficient implementations
  of linear attention mechanism.
\newblock GitHub repository.

\bibitem[{Zellers et~al.(2019)Zellers, Holtzman, Bisk, Farhadi, and
  Choi}]{zellers2019hellaswag}
Rowan Zellers, Ari Holtzman, Yonatan Bisk, Ali Farhadi, and Yejin Choi. 2019.
\newblock {HellaSwag}: Can a machine really finish your sentence?
\newblock In \emph{Proceedings of the 57th Annual Meeting of the Association
  for Computational Linguistics (ACL)}.

\bibitem[{Zhang et~al.(2025)Zhang, Arora, Chalamala, Wu, Spector, Singhal,
  Ramesh, and R{\'e}}]{zhang2025lolcats}
Michael Zhang, Simran Arora, Rahul Chalamala, Alan Wu, Benjamin Spector, Aaryan
  Singhal, Krithik Ramesh, and Christopher R{\'e}. 2025.
\newblock {LoLCATs}: On low-rank linearizing of large language models.
\newblock In \emph{International Conference on Learning Representations
  (ICLR)}.

\bibitem[{Zhang et~al.(2024)Zhang, Bhatia, Kumbong, and
  R{\'e}}]{zhang2024hedgehog}
Michael Zhang, Kush Bhatia, Hermann Kumbong, and Christopher R{\'e}. 2024.
\newblock The hedgehog \& the porcupine: Expressive linear attentions with
  softmax mimicry.
\newblock In \emph{International Conference on Learning Representations
  (ICLR)}.

\end{thebibliography}

\clearpage
\appendix
\flushbottom
\setcounter{dbltopnumber}{2}
\setcounter{topnumber}{2}
\setcounter{bottomnumber}{1}
\setcounter{totalnumber}{3}
\renewcommand{\dbltopfraction}{0.52}
\renewcommand{\topfraction}{0.65}
\renewcommand{\bottomfraction}{0.45}
\renewcommand{\textfraction}{0.15}
\renewcommand{\floatpagefraction}{0.82}
\renewcommand{\dblfloatpagefraction}{0.82}
\setlength{\parskip}{0pt}
\setlength{\textfloatsep}{7.5pt plus 3.5pt minus 1.5pt}
\setlength{\dbltextfloatsep}{7.5pt plus 3.5pt minus 1.5pt}
\setlength{\intextsep}{7.5pt plus 3.5pt minus 1.5pt}
\setlength{\abovecaptionskip}{3.0pt}
\setlength{\belowcaptionskip}{0pt}

\section{Theoretical Derivations and Proofs of Equivalence and Stability}
\label{app:proofs}

\subsection{Proofs of Equivalence, Stability, and Contraction}

\begin{proof}[Proof of Equivalence and Stability Properties]
We prove each claim in turn.

\paragraph{Part 1: Exact Chunkwise Cholesky--Woodbury Equivalence.}
Consider a chunk of $C$ unit-norm keys stacked as rows of $K_c$, with nonnegative write weights in the diagonal square-root matrix $W_c$ and a positive-definite entry state $P_0$.
Weighting each key defines the matrix $A$ and its rows $a_i$,
\begin{equation*}
  \fitmath{A = W_c K_c, \qquad a_i = \sqrt{\omega_i}\, k_i.}
\end{equation*}
Letting $A_{1:i}$ denote the first $i$ rows of $A$, applying Eq.~\eqref{eq:woodbury} sequentially via the Sherman--Morrison--Woodbury identity yields the precision state $P_i$ after $i$ tokens,
\begin{equation}
  \fitmathxs{P_i = P_0 - P_0 A_{1:i}^\top (I_i + A_{1:i} P_0 A_{1:i}^\top)^{-1} A_{1:i} P_0.}
  \label{eq:app-woodbury-block}
\end{equation}
The chunk Gram matrix $M_c$ is symmetric positive definite and admits a unique lower-triangular Cholesky factor $L$,
\begin{equation*}
  \fitmath{M_c = I_C + A P_0 A^\top = L L^\top.}
\end{equation*}
Because $L$ is lower triangular, each leading submatrix $M_{1:i}$ matches its leading factor $L_{1:i}$, so the triangular solve
\begin{equation*}
  \fitmath{\tilde{W} = L^{-1} A P_0}
\end{equation*}
preserves this prefix structure across rows.
Evaluating Eq.~\eqref{eq:app-woodbury-block} across the full chunk gives the end precision state $P_{\text{end}}$,
\begin{equation*}
  \fitmath{P_{\text{end}} = P_0 - \tilde{W}^\top \tilde{W}.}
\end{equation*}
For the step direction $u_i$, partitioning $M_{1:i}$ into its preceding block and last row and column and reading row $i$ of the triangular system gives
\begin{equation*}
  \fitmathxs{L_{ii} \tilde{w}_i^\top = a_i^\top P_0 - a_i^\top P_0 A_{1:i-1}^\top M_{1:i-1}^{-1} A_{1:i-1} P_0.}
\end{equation*}
Factoring the right-hand side through Eq.~\eqref{eq:app-woodbury-block} simplifies this row identity to
\begin{equation*}
  \fitmath{L_{ii} \tilde{w}_i^\top = a_i^\top P_{i-1}.}
\end{equation*}
By symmetry of the preceding state and positivity of $\omega_i$, rescaling yields the exact preconditioned direction $u_i$,
\begin{equation*}
  \fitmath{u_i = P_{i-1} k_i = \frac{L_{ii}}{\sqrt{\omega_i}}\,\tilde{w}_i.}
\end{equation*}
Zero-weight tokens leave the state unchanged and are recovered continuously by a small numerical floor.
Although $u_t$ performs online precision preconditioning rather than inverse-square-root whitening, its scalar leverage $\ell_t$ matches symmetric whitening in quadratic form,
\begin{equation*}
  \fitmath{\ell_t = k_t^\top u_t = \|P_{t-1}^{1/2} k_t\|_2^2.}
\end{equation*}

\paragraph{Part 2: Positive-Definiteness and Leverage Bounds.}
We proceed by induction on the step index $t$.
The initial state $P_0$ equals $I_d$ and satisfies the spectral bounds trivially.
Assuming the bounds hold at the preceding step, Eq.~\eqref{eq:app-woodbury-block} adds a positive semidefinite rank-one increment to the inverse precision,
\begin{equation*}
  \fitmath{P_t^{-1} = P_{t-1}^{-1} + \omega_t k_t k_t^\top \succeq P_{t-1}^{-1} \succeq I_d,}
\end{equation*}
keeping $P_t$ symmetric positive definite and bounded above by $I_d$ in the Loewner order.
At chunk boundaries, Eq.~\eqref{eq:shrink} applies convex shrinkage toward $I_d$ with factor $\gamma$ strictly below one, preserving positive definiteness and the upper identity bound.
Since every key $k_t$ has unit Euclidean norm, the Rayleigh quotient bounds $\ell_t$ by the extreme eigenvalues of the preceding state,
\begin{equation*}
  \fitmath{0 < \lambda_{\min}(P_{t-1}) \le \ell_t \le \lambda_{\max}(P_{t-1}) \le 1.}
\end{equation*}

\paragraph{Part 3: AKL Step-Size Bound and Residual Contraction.}
For any nonnegative write weight $\omega_t$ and unit-interval leverage $\ell_t$, the denominator of Eq.~\eqref{eq:akl} dominates its scaled numerator by a nonnegative margin,
\begin{equation*}
  \fitmath{(1 + \omega_t \ell_t) - (1 + \omega_t)\ell_t = 1 - \ell_t \ge 0.}
\end{equation*}
Multiplying by the base gate $\beta_t$ in the open unit interval therefore bounds the effective contraction product,
\begin{equation*}
  \fitmath{0 < \eta_t \ell_t = \beta_t \frac{(1+\omega_t)\ell_t}{1+\omega_t \ell_t} \le \beta_t < 1.}
\end{equation*}
Letting $\bar{S}_t$ denote the decayed prior state, right-multiplying Eq.~\eqref{eq:dplr} by $k_t$ shows that the current-key residual contracts strictly,
\begin{equation*}
  \fitmath{v_t - S_t k_t = (1 - \eta_t \ell_t)(v_t - \bar{S}_t k_t).}
\end{equation*}
The associated rank-one transition map preserves vectors orthogonal to $k_t$ with unit eigenvalues and contracts along $u_t$, making it non-expansive under the inverse-precision inner product.
Unit leverage or zero write weight reduces Eq.~\eqref{eq:akl} directly to $\beta_t$.
\end{proof}

\subsection{Cross-Chunk Reverse-Mode Adjoint}

During training, intra-chunk partials with respect to $K_c$, $\omega_c$, and the entry state $P_{0,c}$, including the local entry gradient $G_{P_0,c}^{\text{loc}}$, run in parallel across chunks via batched automatic differentiation.
To propagate sensitivities across chunks without differentiating Cholesky factors, we form the solve $R_c$ and define the Jacobian factor $F_c$,
\begin{equation*}
  \fitmathxs{L_c R_c = A_c, \qquad F_c = I_d - \tilde{W}_c^\top R_c = P_{\text{end},c} P_{0,c}^{-1}.}
\end{equation*}
Differentiating the inverse chunk-end precision yields a reverse recursion from the last chunk down to the first.
Across each boundary, the end-state gradient $G_{P_{\text{end}},c}$ scales the next-chunk entry gradient by $\gamma$,
\begin{equation*}
  \fitmath{G_{P_{\text{end}},c} = \gamma\, G_{P_0,c+1},}
\end{equation*}
and the entry gradient $G_{P_0,c}$ combines this propagated term with the local gradient,
\begin{equation*}
  \fitmath{G_{P_0,c} = F_c^\top G_{P_{\text{end}},c} F_c + G_{P_0,c}^{\text{loc}}.}
\end{equation*}
The shrinkage gradient $g_\gamma$ accumulates over chunk boundaries as
\begin{equation*}
  \fitmath{g_\gamma = \sum_c \langle G_{P_0,c+1}, P_{\text{end},c} - I_d \rangle,}
\end{equation*}
while the cross-chunk gradient on the weighted keys $A_c$ takes the closed form
\begin{equation*}
  \fitmath{\nabla_{A_c}^{\text{cross}} = -2 A_c P_{\text{end},c} G_{P_{\text{end}},c} P_{\text{end},c},}
\end{equation*}
avoiding cross-chunk Cholesky differentiation.

\subsection{Numerical Verification of Equivalence, Adjoints, and Interference}

\begin{table}[t]
  \centering
  \renewcommand{\arraystretch}{0.80}
  \setlength{\tabcolsep}{3.0pt}
  \resizebox{\columnwidth}{!}{%
  \begin{tabular}{ccccccc}
    \toprule
    $\rho$ & \textbf{GLA MSE} & \textbf{GDN MSE} & \textbf{GDN Cos} & \textbf{CW+AKL MSE} & \textbf{CW+AKL Cos} & \textbf{vs.\ GDN} \\
    \midrule
    0.0 & 0.2095 & 0.1390 & 0.929 & \textbf{0.0118} & \textbf{0.999} & 11.8$\times$ \\
    0.1 & 0.4402 & 0.2010 & 0.894 & \textbf{0.0122} & \textbf{0.999} & 16.4$\times$ \\
    0.3 & 2.3370 & 0.4145 & 0.763 & \textbf{0.0133} & \textbf{0.999} & 31.1$\times$ \\
    0.5 & 6.1116 & 0.6898 & 0.584 & \textbf{0.0150} & \textbf{0.999} & 45.9$\times$ \\
    0.7 & 12.2129 & 1.0095 & 0.377 & \textbf{0.0192} & \textbf{0.998} & \textbf{52.7$\times$} \\
    0.9 & 20.1025 & 1.4610 & 0.143 & \textbf{0.0422} & \textbf{0.995} & 34.7$\times$ \\
    \bottomrule
  \end{tabular}}
  \caption{Controlled correlated-key retrieval MSE and cosine similarity over 32 unit-norm facts in dimension 128 across 20 seeds at step size 0.9 and write weight 100.}
  \label{tab:app-corr-sweep}
\end{table}

We verify all three analytical claims numerically in float32.
First, on 256-token sequences with chunk size 64 and 20\% or 50\% exact zero write weights, both the PyTorch solver and the IEEE float32 Triton kernel match sequential Woodbury updates at zero-weight tokens to single-precision rounding accuracy for BD-8 and full-rank precision, while TF32 Triton stays within low-milliscale tolerance and direct fallback to entry-projected directions incurs errors of 0.15 on full-rank and up to 0.88 on BD-8.
Second, differentiating across four 64-token chunks against chunkwise autograd and sequential Woodbury backpropagation achieves machine-precision gradient agreement across $K_c$, $\omega_c$, $\gamma$, and symmetric $P_0$ for BD-8 and full-rank precision, corroborated by central finite differences.

Third, Table~\ref{tab:app-corr-sweep} evaluates Equation~\ref{eq:interference} directly on 32 correlated unit-norm keys in dimension 128 across 20 random seeds at step size 0.9 and write weight 100.
Even at zero pairwise correlation, CW-KDN+AKL already lowers retrieval MSE by 11.8-fold relative to GDN, from 0.1390 to 0.0118, while preserving 0.999 cosine similarity.
As pairwise correlation $\rho$ rises across 0.1, 0.3, 0.5, and 0.7, raw GDN retrieval MSE climbs to 0.2010, 0.4145, 0.6898, and 1.0095 with cosine falling to 0.377, whereas CW-KDN+AKL holds MSE between 0.0122 and 0.0192 and cosine between 0.998 and 0.999, widening the gain to 45.9-fold at 0.5 and 52.7-fold at 0.7.
At correlation 0.9, raw delta retrieval MSE climbs more than tenfold to 1.4610 with 0.143 cosine and GLA reaches 20.1025, whereas CW-KDN+AKL holds MSE at 0.0422 and sustains 0.995 cosine, reducing error 34.7-fold over GDN and 477-fold over GLA.

\section{Algorithms}
\label{app:algorithms}

Algorithms~\ref{alg:cwkdn} and~\ref{alg:fk2r} specify the chunk-parallel CW-KDN forward pass and a single optimization step of selective-plasticity dual-horizon FK2R distillation.

\subsection{Chunk-Parallel CW-KDN Forward Pass}

\begin{algorithm}[t]
\caption{Chunk-Parallel \cwkdn{} Forward Pass}
\label{alg:cwkdn}
\raggedright
{\small\begin{algorithmic}[1]
\REQUIRE Input $X \in \R^{T \times D}$, initial packed state $[S_0 \mid I_d - P_0]$, chunk size $C=64$.
\STATE Project $Q, V \in \R^{T \times H \times d}$, $K_p \in \R^{T \times H_{\text{kv}} \times d}$, and gates $\beta, g, \rho$ using Eqs.~\eqref{eq:app-gates}--\eqref{eq:app-decay}.
\STATE Apply depthwise causal Conv1D ($k{=}4$), pretrained RMSNorm, and $\ell_2$-normalize $Q, K_p$.
\STATE Compute write weight $\omega^{(g)}_t \leftarrow \bar{\beta}^{(g)}_t \rho^{(g)}_t$ using Eq.~\eqref{eq:woodbury-aux}.
\IF{$\rho_{\max} = 0$ \COMMENT{Zero-$P_t$ trunk routing}}
  \STATE Set $U \leftarrow \operatorname{repeat}(K_p, 4)$, $\eta \leftarrow \beta$, $P_{\text{end}} \leftarrow I_d$.
\ELSE
  \STATE Initialize $P \leftarrow P_0$.
  \FOR{each chunk $c = 1, \dots, \lceil T/C \rceil$ in SRAM Triton kernel, masking any partial final chunk}
    \STATE Compute $U_0 \leftarrow K_{p,c} P$ and $W_c \leftarrow \Diag(\sqrt{\omega_c})$.
    \STATE Form Gram matrix $M_c$ using Eq.~\eqref{eq:gram}.
    \STATE Factor $M_c = L L^\top$ and solve $L \tilde{W} = W_c U_0$ using Eq.~\eqref{eq:chol-solve}.
    \STATE Recover whitened keys $u_{c,i}$ and leverages $\ell_{c,i}$ using Eq.~\eqref{eq:cholesky-keys}.
    \STATE Update $P \leftarrow \gamma (P - \tilde{W}^\top \tilde{W}) + (1-\gamma) I_d$ using Eqs.~\eqref{eq:shrink} and~\eqref{eq:cholesky}.
  \ENDFOR
  \STATE Repeat $(U, \ell)$ across 4 GQA heads and compute step size $\eta_t$ using Eq.~\eqref{eq:akl}.
\ENDIF
\STATE Run chunked DPLR update for $S_t$ using Eq.~\eqref{eq:dplr} and gated readout $y_t$ using Eq.~\eqref{eq:readout}.
\RETURN Output $Y = y W_O$ and updated packed state $[S_T \mid I_d - P_T]$.
\end{algorithmic}}
\end{algorithm}

Algorithm~\ref{alg:cwkdn} implements CW-KDN's depth-selective precision routing inside a single packed recurrent buffer $[S_t \mid I_d - P_t]$ stored per grouped-query key group, while also accommodating zero-precision, block-diagonal, and uniform full-rank ablations.
Storing the precision deviation $I_d - P_t$ ensures that zero-initialized recurrent buffers correspond identically to $P_0 = I_d$ at the start of any sequence without custom initialization kernels.
After depthwise causal convolution of kernel size 4, pretrained RMSNorm, and unit-norm $\ell_2$ normalization on queries and keys, each GQA key group forms its scalar write weight $\omega_t^{(g)} = \bar{\beta}_t^{(g)} \rho_t^{(g)}$ using the group-averaged write gate $\bar{\beta}_t^{(g)}$.
On the 11 quiet trunk layers where $\rho_{\max} = 0$, CW-KDN skips the Cholesky--Woodbury loop entirely, repeats unit-norm keys across the four query heads per group, sets $\eta_t = \beta_t$, and dispatches directly to the fused diagonal-decay kernel.
On the $K = 16$ U-shaped intake and hub layers where $\rho_{\max} = 12$, a Triton kernel processes each chunk of length $C = 64$ in on-chip SRAM via Equations~\ref{eq:gram} through~\ref{eq:cholesky}, masks any trailing partial chunk cleanly, applies chunk-boundary shrinkage $\gamma$ to preserve strict positive-definiteness, broadcasts $(U, \ell)$ across the four heads per group, and computes the AKL step size $\eta_t$ before executing the chunked DPLR state update and gated readout.

\subsection{FK2R Disentangled Distillation Step}

\begin{algorithm}[t]
\caption{\fk{} Disentangled Distillation Step}
\label{alg:fk2r}
\raggedright
{\small\begin{algorithmic}[1]
\REQUIRE Hybrid student $\theta$, frozen full-attention teacher $\cT$, stage $s$ with $(L_s, M_s, p_{\text{corrupt}})$.
\STATE Sample synthetic multi-fact prefix $\cC$ ($M_s$ KV pairs), query $\cQ$, and answer $a$.
\STATE Run teacher $\cT$ on $(\cC, \cQ, a)$ to cache logits $p_{\cT}$ and hidden states $h_{\cT}$ on answer tokens.
\STATE Run checkpointed student pass on $\cC$ using Algorithm~\ref{alg:cwkdn} to obtain $(S_{\cC}^{(\cR)}, P_{\cC}^{(\cR)})$ and $KV_{\cC}^{(\cA)}$.
\STATE Sample branch $b \sim \operatorname{Bernoulli}(0.20)$ selecting retained or isolated pass.
\IF{$b = 0$ \COMMENT{Primary isolated branch, 80\%}}
  \STATE Clear softmax caches: $KV_{\cC}^{(\cA)} \leftarrow \varnothing$.
  \STATE Corrupt teacher-forced answer input digits with prob.\ $p_{\text{corrupt}}$.
\ENDIF
\STATE Run student on $(\cQ, a)$ conditioned on $(S_{\cC}^{(\cR)}, P_{\cC}^{(\cR)}, KV_{\cC}^{(\cA)})$ using Eqs.~\eqref{eq:dplr}--\eqref{eq:readout}.
\STATE Compute tapered answer loss $\cL_{\text{ans}}$ using Eq.~\eqref{eq:fk2r-loss} on mixed-length targets and clip $\|\nabla \cL_{\text{ans}}\|_2 \le 1.0$.
\IF{$\text{step} \bmod 2 = 0$}
  \STATE Compute length-scaled KL anchor $\cL_{\text{anc}}$ up to 10K tokens on natural, retrieval, and chat text; clip $\|\nabla \cL_{\text{anc}}\|_2 \le 0.62$ independently and sum gradients.
\ENDIF
\STATE Update $\theta$ with AdamW under selective plasticity and Stage~2 $D_t$ tether; promote $s$ when validation exact match passes threshold or hits max stage steps.
\end{algorithmic}}
\end{algorithm}

Algorithm~\ref{alg:fk2r} breaks softmax free-riding on synthetic multi-fact prefixes while preserving general language modeling and intact-cache retrieval.
At each iteration, a synthetic prefix $\cC$ containing $M_s$ key--value pairs, a multi-fact query $\cQ$, and target answer $a$ are sampled from the current curriculum stage $s$.
The frozen full-attention teacher $\cT$ runs once on the full prompt to cache reference answer logits $p_{\cT}$ and final-layer hidden representations $h_{\cT}$ on answer positions.
The student then encodes the prefix $\cC$ through a gradient-checkpointed pass of Algorithm~\ref{alg:cwkdn} to populate both recurrent states $(S_{\cC}^{(\cR)}, P_{\cC}^{(\cR)})$ and softmax prefix caches $KV_{\cC}^{(\cA)}$.
A Bernoulli draw selects the primary isolated branch with probability 0.80 or the retained branch with probability 0.20.
On isolated steps, all prefix entries are cleared from the nine retained softmax KV caches while retaining exact rotary position offsets, and teacher-forced answer digits are randomly corrupted at stage rate $p_{\text{corrupt}}$ to prevent autoregressive copying under $\cL_{\text{ans}}$.
The tapered answer gradient is clipped to norm 1.0, and on every second step a length-scaled dual-horizon KL anchor $\cL_{\text{anc}}$ up to 10K tokens over natural, retrieval, and chat text is clipped independently to norm 0.62 under Stage~2 decay tethering before summing with the FK2R gradient and advancing the curriculum stage.

\section{Implementation Details and Hyperparameters}
\label{app:hyperparams}

\begin{table*}[t]
  \centering
  \renewcommand{\arraystretch}{0.81}
  \resizebox{\textwidth}{!}{%
  \begin{tabular}{lccccccc}
    \toprule
    \textbf{Stage} & \textbf{Steps} & \textbf{Lengths} & \textbf{Proj / Gate LR} & \textbf{LoRA ($r$, LR)} & \textbf{Losses ($\lambda_{\text{KL}}, \lambda_{\text{CE}}, \lambda_{\text{layer}}$)} & \textbf{Mix (Synth / Chat)} & \textbf{Seed} \\
    \midrule
    Stage~0 (Layerwise) & 1,200 & 2K--4K & $3{\times}10^{-4}$ / $1{\times}10^{-3}$ & -- & Layerwise MSE & Natural only & 501 \\
    Stage~1 (Frozen E2E) & 800 & 2K--8K & $1{\times}10^{-4}$ / $4{\times}10^{-4}$ & -- & $1.0, 0.05, 0.35$ & 20\% / 25\% & 601 \\
    Stage~2 (20K) & 1,200 & 4K--20K & $6{\times}10^{-5}$ / $3{\times}10^{-4}$ & $64$, $8{\times}10^{-5}$ & $1.0, 0.05, 0.15$ & 35\% / 10\% & 801 \\
    FK2R (Isolated) & 1,800 & 0.25K--2K (anc.\ 10K) & $3.2{\times}10^{-5}$ / $1.4{\times}10^{-4}$ & $32$, $2.2{\times}10^{-5}$ & $\cL_{\text{ans}} + \text{Dual-Horiz.\ }\cL_{\text{anc}}$ & 5-stage + 35\% var-len & 405 \\
    \bottomrule
  \end{tabular}}
  \caption{Exact training hyperparameters shared across all 75\%-hybrid Qwen3-4B models.}
  \label{tab:app-hparams}
\end{table*}

\subsection{Backbone Split and Gate Parameterization}

All 75\%-hybrid models start from pretrained Qwen3-4B with 36 layers, hidden dimension 2560, 32 query heads, 8 GQA key--value heads, and head dimension 128.
We retain full softmax attention at layers 0, 4, 7, 11, 15, 21, 23, 29, and 35, and linearize 27 layers, with CW-KDN setting $\rho_{\max} = 12$ on $K = 16$ U-shaped layers 1--3, 13, 14, 17, 22, 24--26, 28, and 30--34 and $\rho_{\max} = 0$ on 11 trunk layers 5, 6, 8--10, 12, 16, 18--20, and 27, alongside the $K = 13$ split 1--3, 24--28, and 30--34.
Each CW-KDN layer computes the per-head write gate $\beta_t$ and per-group whitening strength $\rho_t$ from the token representation $x_t$ via
\begin{equation}
  \fitmath{\beta_t^{(h)} = \sigma(W_\beta x_t)_h, \qquad \rho_t^{(g)} = \rho_{\max}\,\sigma(W_\rho x_t)_g,}
  \label{eq:app-gates}
\end{equation}
together with the per-channel log-decay
\begin{equation}
  \fitmath{g_t = -\exp(A_{\log})\,\operatorname{softplus}(W_f x_t + b_{\Delta t}),}
  \label{eq:app-decay}
\end{equation}
where $D_t$ places the exponentials of $g_t$ on its diagonal, $\bar{\beta}_t$ averages $\beta_t$ across the four heads in each GQA group, the chunk size $C$ is 64, and the per-group retention factor $\gamma$ is bounded in the open unit interval up to 0.999.
All recurrent operators include a causal depthwise short convolution of kernel size 4, and queries and keys reuse pretrained RMSNorm before unit $\ell_2$ normalization.

\subsection{Corpus and Matched Distillation Protocol}

Distillation uses an offline 100M-token training split and a 1M-token held-out validation split sampled from FineWeb \citep{penedo2024fineweb}, filtered against LongBench benchmark anchors via BLAKE2b64 exclusion hashes.
Table~\ref{tab:app-hparams} summarizes the complete training schedule shared across all eight 75\%-hybrid Qwen3-4B models, including step counts, context length ranges, projection and gate learning rates, LoRA ranks and learning rates, loss coefficients, mixture ratios, and random seeds.

Stage~0 executes 1,200 layerwise mean-squared-error alignment steps on 2K to 4K natural text at projection learning rate $3{\times}10^{-4}$, gate learning rate $1{\times}10^{-3}$, and seed 501 so linearized layers approximate frozen teacher hidden outputs before end-to-end training.
Stage~1 freezes the backbone and runs 800 end-to-end steps across 2K to 8K tokens at projection learning rate $1{\times}10^{-4}$, gate learning rate $4{\times}10^{-4}$, and seed 601, mixing 55\% natural text, 20\% synthetic retrieval, and 25\% chat under combined KL, cross-entropy, and layerwise MSE weights of 1.0, 0.05, and 0.35.
Stage~2 under the matched 20K schedule runs 1,200 steps on 27.18M tokens across 4K to 20K contexts with gradient accumulation 2, projection learning rate $6{\times}10^{-5}$, gate learning rate $3{\times}10^{-4}$, seed 801, loss weights 1.0, 0.05, and 0.15, and a mixture of 55\% natural text, 35\% synthetic retrieval, and 10\% chat while attaching rank-64 LoRA adapters at learning rate $8{\times}10^{-5}$ to the remaining backbone projections.
All stages use AdamW with momentum coefficients 0.9 and 0.95, weight decay 0.01 on linear projections, and zero weight decay on gate, decay, and precision parameters.

\begin{table*}[t]
  \centering
  \renewcommand{\arraystretch}{0.79}
  \resizebox{\textwidth}{!}{%
  \begin{tabular}{llcccccccccc}
    \toprule
    \textbf{Category} & \textbf{Task} & \textbf{Native} & \textbf{GLA} & \textbf{GDN} & \textbf{DeltaProd.} & \textbf{Precond.} & \textbf{CW-KDN (ours)} & \textbf{Zero-P} & \textbf{BD-8} & \textbf{Unif.-27} & \textbf{Zero-P (28K)} \\
    \midrule
    \multirow{4}{*}{Single-Doc}
      & NarrativeQA & 27.21 & 14.06 & 13.38 & 14.69 & 15.97 & 14.09 & 13.07 & 14.60 & 16.11 & 15.93 \\
      & Qasper & 43.23 & 24.15 & 20.08 & 21.05 & 27.52 & 28.00 & 24.87 & 27.67 & 27.18 & 26.14 \\
      & MultiFieldQA-en & 54.25 & 38.18 & 33.05 & 33.78 & 34.92 & 38.29 & 37.28 & 36.98 & 39.14 & 36.98 \\
      & MultiFieldQA-zh & 65.42 & 44.38 & 42.75 & 33.66 & 43.03 & 51.42 & 48.35 & 48.79 & 49.44 & 51.63 \\
    \midrule
    \multirow{4}{*}{Multi-Doc}
      & HotpotQA & 56.17 & 25.34 & 23.69 & 23.27 & 30.39 & 27.25 & 25.94 & 28.08 & 26.68 & 29.76 \\
      & 2WikiMQA & 43.58 & 19.03 & 12.81 & 18.61 & 18.54 & 19.08 & 21.32 & 20.66 & 18.69 & 20.94 \\
      & MuSiQue & 32.07 & 8.53 & 8.10 & 10.99 & 12.15 & 9.55 & 10.07 & 10.50 & 8.77 & 9.88 \\
      & DuReader & 29.97 & 22.75 & 21.90 & 7.92 & 18.58 & 24.39 & 23.19 & 23.84 & 24.51 & 23.36 \\
    \midrule
    \multirow{4}{*}{Summ.}
      & GovReport & 32.46 & 20.90 & 21.18 & 21.26 & 22.57 & 23.54 & 22.88 & 23.78 & 22.62 & 23.48 \\
      & QMSum & 24.66 & 21.73 & 21.98 & 22.57 & 21.89 & 22.81 & 22.80 & 22.26 & 21.98 & 22.43 \\
      & MultiNews & 25.30 & 21.24 & 20.85 & 21.01 & 22.13 & 23.46 & 23.43 & 23.51 & 23.10 & 23.20 \\
      & VCSUM & 15.12 & 14.26 & 8.54 & 0.17 & 12.20 & 14.83 & 15.09 & 14.86 & 15.35 & 15.21 \\
    \midrule
    \multirow{4}{*}{Few-Shot}
      & TREC & 73.00 & 55.00 & 60.50 & 60.00 & 65.00 & 58.50 & 58.00 & 57.50 & 59.50 & 61.00 \\
      & TriviaQA & 88.76 & 72.70 & 75.58 & 65.38 & 71.33 & 76.43 & 76.79 & 75.67 & 75.64 & 77.01 \\
      & SAMSum & 43.68 & 27.20 & 34.72 & 33.29 & 36.97 & 40.13 & 37.88 & 39.34 & 40.05 & 38.35 \\
      & LSHT & 45.00 & 17.00 & 23.75 & 27.25 & 27.00 & 20.38 & 16.12 & 20.04 & 22.54 & 22.00 \\
    \midrule
    \multirow{3}{*}{Synthetic}
      & PassageCount & 2.00 & 4.68 & 3.91 & 2.77 & 2.82 & 3.50 & 3.59 & 2.73 & 3.73 & 4.59 \\
      & PassageRetrieval-en & 96.00 & 40.00 & 43.50 & 30.50 & 41.50 & 27.50 & 33.00 & 37.50 & 34.50 & 36.00 \\
      & PassageRetrieval-zh & 98.50 & 43.50 & 48.50 & 21.00 & 43.00 & 50.50 & 51.50 & 50.50 & 53.00 & 49.00 \\
    \midrule
    \multirow{2}{*}{Code}
      & LCC & 62.42 & 40.32 & 45.17 & 39.92 & 44.57 & 47.85 & 48.10 & 47.30 & 48.07 & 46.84 \\
      & RepoBench-P & 59.73 & 33.60 & 38.16 & 35.84 & 34.54 & 40.23 & 42.62 & 41.33 & 39.94 & 41.70 \\
    \midrule
    \multicolumn{2}{l}{\textbf{En-16 / Full-21 Avg.}} & 47.78 / 48.50 & 29.17 / 28.98 & 29.79 / 29.62 & 28.43 / 25.95 & 31.43 / 30.79 & 31.26 / \textbf{31.51} & 31.35 / 31.23 & \textbf{31.84} / 31.78 & 31.61 / 31.93 & \textbf{32.14} / \textbf{32.16} \\
    \bottomrule
  \end{tabular}}
  \caption{Complete per-task scores across all 21 LongBench v1 tasks totaling 4,750 examples per model for CW-KDN alongside external baselines and precision or 28K context-budget ablations.}
  \label{tab:app-lb21}
\end{table*}

\subsection{FK2R Curriculum and Loss Weights}

In the final row of Table~\ref{tab:app-hparams}, all hybrids start from matched Stage~2 20K checkpoints and run 1,800 FK2R steps across 0.25K to 2K contexts at projection learning rate $3.2{\times}10^{-5}$, gate learning rate $1.4{\times}10^{-4}$, rank-32 LoRA learning rate $2.2{\times}10^{-5}$, and seed 405, with CW-KDN scaling zero-precision trunk learning rates to 15\% and $D_t$ parameters to 4\% under a Stage~2 $\ell_2$ tether of 6.0.
Each step runs an 80\% isolated and 20\% retained branch, mixing 65\% six-digit with 35\% four- to eight-digit targets on CW-KDN, or 75\% and 25\% on short-anchor ablations, under separator-aware tapered weights.
Specifically, for code stride $s = L_{\text{code}} + 1$ with comma separator, raw weights set $\tilde{w}_j = b_{j \bmod s}$ from $[2.5, 2.0, 1.6, 1.3, 1.1]$ for $j \bmod s < 5$ and $1.0$ otherwise, normalized as $w_j = \tilde{w}_j / \bar{\tilde{w}}$.
Equation~\ref{eq:fk2r-loss} sets $\lambda_{\text{KL}}$ and $\lambda_{\text{feat}}$ to 0.5, combines normalized MSE and cosine distance for $\cL_{\text{feat}}$, and clips $\|\nabla \cL_{\text{ans}}\|_2$ to 1.0.
Every second step, CW-KDN clips a length-scaled dual-horizon KL anchor mixing 30\% 1.5K--3K FineWeb, 25\% 6K--10K long text, 25\% 2K--4K retrieval, and 20\% 1K--2.5K chat to norm 0.62, versus 1.5K--4K at norm 0.55 on short-anchor ablations.
The five-stage curriculum promotes once greedy validation exact match meets the stage threshold after its minimum steps or reaches its step cap: S0 runs length 256, 2 facts, 1 to 2 queries, threshold 0.62, 25 to 130 steps, and corruption 0.35, S1 runs length 384, 4 facts, 1 to 4 queries, threshold 0.62, 40 to 170 steps, and corruption 0.35, S2 runs length 640, 8 facts, 1 to 4 queries, threshold 0.62, 50 to 220 steps, and corruption 0.25, S3 runs length 1024, 16 facts, 1 to 8 queries, threshold 0.50, 50 to 240 steps, and corruption 0.20, and terminal S4 runs length 2048, 32 facts, 1, 4, or 16 queries with half single-query weight, and corruption 0.15.
Stages S0 through S3 hold the peak learning rate constant after a 40-step linear warmup, whereas cosine decay down to 8\% of peak begins inside S4 alongside 15\% replay from prior stages and 20\% lookahead previews during S2 and S3.

\subsection{Evaluation Protocols and Metrics}

Held-out language modeling perplexity is computed over non-overlapping 2,048-token windows on the decontaminated FineWeb-1M split.
Official RULER evaluates all 13 tasks spanning single-needle S1 through S3, multi-key MK1 through MK3, multi-value MV, multi-query MQ, variable tracking VT, common and frequent word extraction CWE and FWE, and question answering QA1 and QA2 using 100 examples per task at 8K and 32K for all main and post-FK2R tables and 32 examples per task for intermediate Stage~1 and Stage~2 diagnostics.
LongBench v1 covers all 21 tasks totaling 4,750 examples under official task metrics, including token F1 for question answering, ROUGE-L for summarization, accuracy for classification and passage retrieval, and edit similarity for code completion, aggregated into six category means plus Core-6, English-16, and Full-21 averages.
General reasoning and mathematical benchmarks use lm-eval to score normalized zero-shot ARC-Challenge and HellaSwag, 5-shot MMLU, and 5-shot GSM8K across all 1,319 test problems, reporting strict exact match in the main text alongside flexible extraction in Table~\ref{tab:app-retention-full}.

Scratch-trained Zoology MQAR trains two-layer models across three seeds and learning rates 0.003 and 0.005 under approximately matched state budgets of 3,584 to 4,160 floats per head.
Causal isolation uses greedy decoding on counterfactual pairs across 64 pairs for main 32:1 and 32:4, 32 pairs for other cells and the 2$\times$2 matrix, 16 pairs for selective whitening and erasure, 8 pairs for FK2R development, 16 to 32 pretrained pairs, and 40 OOD prompts.
Under Query-Local masking, a prefix-offset cache wrapper retains exact token position IDs and rotary embedding offsets across query decoding.
Prefill latency, peak allocated GPU memory, and cache footprint are measured in bfloat16 on one dedicated 80GB NVIDIA H800 GPU under exact 4K-segmented prefill.

\section{Full Benchmark and Efficiency Breakdowns}
\label{app:full-benchmarks}

This section presents per-task LongBench v1 and RULER 8K/32K breakdowns alongside segmented prefill latency, cache footprint, and layer-selective whitening profiles.

\subsection{Complete LongBench v1 Breakdown}

Table~\ref{tab:app-lb21} expands the six-category LongBench v1 summary from Table~\ref{tab:longbench} into all 21 individual tasks totaling 4,750 evaluation examples per model, comparing CW-KDN against external baselines alongside its zero-precision, block-diagonal, uniform 27-layer, and 28K context-budget ablations.
On Single-Doc QA, CW-KDN leads all matched models on Qasper at 28.00 and MultiFieldQA-zh at 51.42 while reaching 38.29 on MultiFieldQA-en to post a 32.95 category mean ahead of every external baseline, with uniform $K = 27$ reaching 16.11 on NarrativeQA and 39.14 on MultiFieldQA-en.
Across Multi-Doc QA, CW-KDN leads external baselines overall at 20.07 by combining 27.25 on HotpotQA, 19.08 on 2WikiMQA, and 24.39 on Chinese DuReader, whereas Preconditioned GDN leads HotpotQA at 30.39 and MuSiQue at 12.15 and DeltaProduct drops to 7.92 on DuReader and 0.17 on VCSUM under multi-step Householder transitions.

\begin{table*}[t]
  \centering
  \renewcommand{\arraystretch}{0.79}
  \resizebox{\textwidth}{!}{%
  \begin{tabular}{lcccccccccccccc}
    \toprule
    \textbf{Model} & \textbf{S1} & \textbf{S2} & \textbf{S3} & \textbf{MK1} & \textbf{MK2} & \textbf{MK3} & \textbf{MV} & \textbf{MQ} & \textbf{VT} & \textbf{CWE} & \textbf{FWE} & \textbf{QA1} & \textbf{QA2} & \textbf{Avg} $\uparrow$ \\
    \midrule
    \rowcolor{refrow}
    Native Qwen3-4B & 100.0 & 100.0 & 100.0 & 100.0 & 99.0 & 97.0 & 98.2 & 99.8 & 99.4 & 71.4 & 92.3 & 76.0 & 47.0 & 90.78 \\
    GLA & 79.0 & 95.0 & 77.0 & 47.0 & 8.0 & 1.0 & 40.8 & 34.2 & 17.8 & 1.0 & 32.0 & 37.0 & 23.0 & 37.91 \\
    Official FLA GDN & 93.0 & 95.0 & 74.0 & 48.0 & 8.0 & 0.0 & 41.5 & 44.2 & 48.4 & 6.7 & 47.0 & 40.0 & 28.0 & 44.14 \\
    DeltaProduct ($n_h{=}2$) & 95.0 & 97.0 & 46.0 & 45.0 & 5.0 & 2.0 & 50.5 & 45.0 & 36.2 & 1.9 & 48.0 & 26.0 & 24.0 & 40.12 \\
    Preconditioned GDN & 69.0 & 97.0 & 66.0 & 53.0 & 19.0 & 0.0 & 40.8 & 44.0 & 32.4 & 1.1 & 54.7 & 41.0 & 25.0 & 41.76 \\
    \rowcolor{oursrow}
    \textbf{CW-KDN (ours, $K{=}16$ U-Shaped)} & 99.0 & 98.0 & 88.0 & 65.0 & \textbf{32.0} & 12.0 & \textbf{59.2} & 58.0 & 41.0 & 5.9 & 68.7 & 41.0 & \textbf{31.0} & \textbf{53.76} \\
    \midrule
    Zero-Precision ($K{=}0$, w0) & 100.0 & 99.0 & 81.0 & 67.0 & 25.0 & 10.0 & 59.0 & 52.0 & 49.8 & 7.9 & 71.3 & 48.0 & 28.0 & 53.69 \\
    Block-Diagonal ($b{=}8$) & 100.0 & 100.0 & 94.0 & 66.0 & 25.0 & 13.0 & 53.8 & 53.8 & 36.8 & 14.0 & 74.3 & 45.0 & 28.0 & \textbf{54.13} \\
    Uniform Full-Rank ($K{=}27$) & 97.0 & 100.0 & 89.0 & 65.0 & 22.0 & 7.0 & 57.2 & 61.5 & 37.0 & 4.9 & 65.0 & 41.0 & 28.0 & 51.90 \\
    Zero-Precision ($K{=}0$, 28K) & 99.0 & 100.0 & 79.0 & 68.0 & 24.0 & 14.0 & 62.2 & 58.5 & 49.8 & 6.8 & 70.3 & 43.0 & 28.0 & 54.05 \\
    \bottomrule
  \end{tabular}}
  \caption{Per-task RULER 32K scores across all 13 official tasks evaluated on 100 examples per task for CW-KDN, external baselines, and precision or context-budget ablations.}
  \label{tab:app-ruler32k}
\end{table*}

On Summarization, CW-KDN leads all baselines at 21.16 with 23.54 on GovReport, 22.81 on QMSum, 23.46 on MultiNews, and 14.83 on VCSUM, tracking its BD-8 and uniform $K = 27$ ablations within 0.25 points.
Across Few-Shot tasks, CW-KDN leads SAMSum at 40.13 and reaches 76.43 on TriviaQA, while Preconditioned GDN leads TREC at 65.00 and DeltaProduct leads LSHT at 27.25.
On Synthetic passage benchmarks, CW-KDN reaches 50.50 on PassageRetrieval-zh alongside 51.50 to 53.00 across its precision ablations, while FLA GDN leads PassageRetrieval-en at 43.50 and all hybrids score between 2.73 and 4.68 on PassageCount.
On Code completion, CW-KDN leads every external baseline at 47.85 on LCC and 40.23 on RepoBench-P, with its zero-precision $K = 0$ ablation reaching 48.10 and 42.62 under intact softmax caches.
Overall under matched 20K distillation, CW-KDN beats all external baselines at 31.51 Full-21 and 31.26 En-16 alongside 31.23 to 31.93 across its $K = 0$, BD-8, and $K = 27$ precision ablations, while extending Stage~2 context to 28K on $K = 0$ reaches 32.16 Full-21.

\subsection{Complete RULER 32K and 8K Breakdowns}

\paragraph{RULER 32K Breakdown.}

Table~\ref{tab:app-ruler32k} reports the complete 13-task breakdown on official RULER at 32K context length across 100 examples per task, totaling 1,300 examples per model beyond the 20K Stage~2 training horizon.
On single-needle retrieval tasks S1 through S3, CW-KDN generalizes reliably to 32K at 99.0\%, 98.0\%, and 88.0\%, outperforming FLA GDN at 74.0\%, Preconditioned GDN at 66.0\%, and DeltaProduct at 46.0\% on the hardest UUID task S3 while tracking BD-8 at 94.0\% and uniform $K = 27$ at 89.0\%.
The widest separation over baselines appears on multi-key and multi-query retrieval under high interference, where FLA GDN and Preconditioned GDN collapse to 0.0\% on MK3 and GLA drops to 1.0\%.
By contrast, CW-KDN reaches 65.0\% on MK1, leads all hybrids at 32.0\% on MK2 by 7.0 points over $K = 0$ and BD-8 and 10.0 points over uniform $K = 27$, and sustains 12.0\% on MK3 alongside 59.2\% on MV and 58.0\% on MQ.

\begin{table*}[t]
  \centering
  \renewcommand{\arraystretch}{0.79}
  \resizebox{\textwidth}{!}{%
  \begin{tabular}{lcccccccccccccc}
    \toprule
    \textbf{Model} & \textbf{S1} & \textbf{S2} & \textbf{S3} & \textbf{MK1} & \textbf{MK2} & \textbf{MK3} & \textbf{MV} & \textbf{MQ} & \textbf{VT} & \textbf{CWE} & \textbf{FWE} & \textbf{QA1} & \textbf{QA2} & \textbf{Avg} $\uparrow$ \\
    \midrule
    \rowcolor{refrow}
    Native Qwen3-4B & 100.0 & 100.0 & 100.0 & 100.0 & 100.0 & 100.0 & 99.8 & 100.0 & 100.0 & 92.5 & 89.0 & 83.0 & 52.0 & 93.56 \\
    GLA & 94.0 & 98.0 & 98.0 & 76.0 & 59.0 & 22.0 & 77.0 & 65.0 & 41.6 & 1.6 & 66.3 & 46.0 & 35.0 & 59.96 \\
    Official FLA GDN & 97.0 & 96.0 & 95.0 & 78.0 & 75.0 & 33.0 & 80.5 & 60.5 & 73.6 & 3.4 & 70.0 & 43.0 & 38.0 & 64.85 \\
    DeltaProduct ($n_h{=}2$) & 94.0 & 100.0 & 91.0 & 76.0 & 18.0 & 30.0 & 82.0 & 73.2 & 65.4 & 2.1 & 54.7 & 44.0 & 35.0 & 58.88 \\
    Preconditioned GDN & 91.0 & 97.0 & 95.0 & 74.0 & 81.0 & 36.0 & 75.8 & 62.8 & 60.4 & 1.3 & 68.7 & 48.0 & 36.0 & 63.61 \\
    \rowcolor{oursrow}
    \textbf{CW-KDN (ours, $K{=}16$ U-Shaped)} & 98.0 & \textbf{100.0} & \textbf{99.0} & \textbf{91.0} & \textbf{86.0} & 62.0 & 86.2 & 80.8 & 72.0 & 14.5 & 72.3 & 49.0 & \textbf{43.0} & \textbf{73.37} \\
    \midrule
    Zero-Precision ($K{=}0$, w0) & 99.0 & 100.0 & 96.0 & 89.0 & 78.0 & 61.0 & 91.2 & 76.0 & 77.8 & 23.1 & 80.7 & 50.0 & 40.0 & \textbf{73.99} \\
    Block-Diagonal ($b{=}8$) & 98.0 & 100.0 & 100.0 & 89.0 & 83.0 & 75.0 & 87.2 & 82.5 & 63.2 & 16.4 & 75.3 & 49.0 & 40.0 & 73.74 \\
    Uniform Full-Rank ($K{=}27$) & 99.0 & 100.0 & 99.0 & 88.0 & 80.0 & 61.0 & 84.0 & 81.0 & 70.2 & 11.5 & 64.0 & 49.0 & 43.0 & 71.52 \\
    Zero-Precision ($K{=}0$, 28K) & 100.0 & 100.0 & 97.0 & 92.0 & 72.0 & 73.0 & 89.5 & 81.2 & 83.4 & 18.4 & 79.7 & 51.0 & 39.0 & \textbf{75.09} \\
    \bottomrule
  \end{tabular}}
  \caption{Per-task RULER 8K scores across all 13 official tasks evaluated on 100 examples per task for CW-KDN, external baselines, and precision or context-budget ablations.}
  \label{tab:app-ruler8k}
\end{table*}

Across aggregation, tracking, and question answering at 32K, CW-KDN reaches 41.0\% on VT, 68.7\% on FWE, 41.0\% on QA1, and a hybrid-best 31.0\% on QA2 for an overall 53.76 average, outperforming uniform $K = 27$ at 51.90 by 1.86 points while tracking zero-precision $K = 0$ at 53.69 and BD-8 at 54.13.
All four external baselines trail between 37.91 for GLA and 44.14 for FLA GDN, putting CW-KDN 9.62 points ahead of the strongest baseline.
Extending training context to 28K on $K = 0$ reaches 54.05 overall, lifting MK1 to 68.0\%, MK3 to 14.0\%, MV to 62.2\%, and MQ to 58.5\%.

\paragraph{RULER 8K Breakdown.}

Table~\ref{tab:app-ruler8k} details the corresponding 13-task breakdown at 8K context length over 1,300 examples per model, inside the Stage~2 training context window.
On single-needle retrieval S1 through S3, CW-KDN operates near the native 100.0\% ceiling at 98.0\%, 100.0\%, and 99.0\%.
On dense multi-key retrieval, CW-KDN leads all matched 20K hybrids on MK1 at 91.0\% and MK2 at 86.0\% compared with 74.0\% to 78.0\% and 18.0\% to 81.0\% across external baselines, while reaching 62.0\% on MK3 ahead of 22.0\% to 36.0\% for all four baselines and alongside 75.0\% on BD-8.

\begin{table*}[t]
  \centering
  \renewcommand{\arraystretch}{0.78}
  \resizebox{\textwidth}{!}{%
  \begin{tabular}{lccccccccccc}
    \toprule
    \textbf{Model} & \textbf{Params} & \textbf{4K (ms)} & \textbf{8K (ms)} & \textbf{16K (ms)} & \textbf{32K (ms)} & \textbf{64K (ms)} & \textbf{128K (ms)} & \textbf{64K Peak (GB)} & \textbf{64K Cache (MB)} & \textbf{Rec+Conv (MB)} & \textbf{Cache $\Delta$} \\
    \midrule
    \rowcolor{refrow}
    Native Qwen3-4B (36 FA) & 4.02B & 96.2 & 200.1 & 463.5 & 1,173.1 & 3,381.1 & 11,751.0 & 23.00 & 9,663.7 & 0.0 & 0.0\% \\
    GLA & 4.31B & 95.9 & 183.8 & 380.3 & 823.4 & 1,930.3 & 5,084.8 & 17.32 & 2,473.9 & 58.0 & $-$74.4\% \\
    Official FLA GDN & 4.74B & 116.0 & 184.1 & 417.1 & 825.2 & 1,893.3 & 5,059.1 & 19.03 & 2,475.2 & 59.3 & $-$74.4\% \\
    Preconditioned GDN & 4.74B & 101.5 & 195.0 & 475.9 & 864.4 & 1,989.4 & 5,239.8 & 19.58 & 2,475.6 & 59.7 & $-$74.4\% \\
    DeltaProduct ($n_h{=}2$) & 5.31B & 117.5 & 218.1 & 449.8 & 958.8 & 2,172.1 & 5,622.1 & 23.68 & 2,477.0 & 61.0 & $-$74.4\% \\
    \rowcolor{oursrow}
    \textbf{CW-KDN (ours, $K{=}16$ U-Shaped, seg-4K)} & \textbf{4.28B} & 183.0 & 373.2 & 743.6 & 1,619.8 & 3,355.9 & 7,975.5 & 16.35 & 2,482.9 & 67.0 & $-$74.3\% \\
    \midrule
    A Priori U-13 ($K{=}13$, seg-4K) & 4.28B & 182.0 & 342.7 & 682.3 & 1,424.7 & 3,143.8 & 7,505.3 & 16.35 & 2,481.4 & 65.4 & $-$74.3\% \\
    Zero-Precision ($K{=}0$, seg-4K) & 4.28B & 106.9 & 217.1 & 413.2 & 877.9 & 2,013.5 & 5,290.3 & \textbf{16.34} & 2,474.5 & 58.6 & $-$74.4\% \\
    Block-Diagonal ($b{=}8$, seg-4K) & 4.28B & 232.5 & 445.5 & 922.4 & 1,895.9 & 4,054.9 & 9,308.0 & \textbf{16.34} & 2,476.3 & 60.4 & $-$74.4\% \\
    Uniform Full-Rank ($K{=}27$, seg-4K) & 4.28B & 244.2 & 510.1 & 976.8 & 2,015.9 & 4,291.6 & 9,801.8 & 16.36 & 2,488.7 & 72.8 & $-$74.2\% \\
    Pure-PyTorch Uniform ($K{=}27$, Ref.) & 4.28B & 1,532.5 & 2,889.6 & 5,903.3 & 12,335.7 & 25,319.9 & -- & 30.89 & 2,488.7 & 72.8 & $-$74.2\% \\
    \bottomrule
  \end{tabular}}
  \caption{Steady-state 4K to 128K prefill latency, 64K peak allocated GPU memory, and exact cache footprint on a dedicated 80GB NVIDIA H800 GPU under exact 4K-segmented prefill for CW-KDN, external baselines, and precision-routing ablations.}
  \label{tab:app-eff}
\end{table*}

On multi-value and multi-query retrieval at 8K, CW-KDN reaches 86.2\% on MV and 80.8\% on MQ compared with 60.5\% to 73.2\% on MQ across baselines.
Table~\ref{tab:app-ruler8k} also clarifies why U-shaped routing outperforms uniform $K = 27$ under intact caches: whitening all 27 layers attenuates repeated-word keys on FWE at 64.0\% and CWE at 11.5\%, whereas routing 11 trunk layers to zero-precision in CW-KDN restores FWE by 8.3 points to 72.3\% and CWE to 14.5\% while matching $K = 27$ on QA2 at 43.0\%.
Combining all 13 tasks, CW-KDN reaches 73.37 ahead of FLA GDN at 64.85 and Preconditioned GDN at 63.61 by 8.52 and 9.76 points, closely tracking $K = 0$ at 73.99 and BD-8 at 73.74 while extending $K = 0$ to 28K reaches 75.09.

\subsection{Segmented Prefill Latency and Cache Footprint}

Table~\ref{tab:app-eff} details steady-state prefill latency from 4K to 128K tokens, 64K peak allocated GPU memory, and exact per-sequence cache footprint measured in bfloat16 on a dedicated 80GB NVIDIA H800 GPU.
CW-KDN and its precision ablations execute exact 4K-segmented prefill, matching unsegmented 8K outputs with maximum discrepancy 0.0 for $K = 0$ and one bfloat16 rounding unit for U-shaped, BD-8, and $K = 27$ preconditioning.
Segmentation lowers 64K peak GPU memory from 21.3--27.3~GB to 16.35~GB on CW-KDN at 4.28B parameters, well below native Qwen3-4B at 23.00~GB, FLA GDN at 19.03~GB, Preconditioned GDN at 19.58~GB, and DeltaProduct at 23.68~GB, and bounds 128K peak memory to 23.97~GB.

\begin{table*}[t]
  \centering
  \renewcommand{\arraystretch}{0.81}
  \resizebox{\textwidth}{!}{%
  \begin{tabular}{lcccccccccc}
    \toprule
    \textbf{Active $P_t$ Layers (Post-FK2R Uniform $K{=}27$)} & \textbf{4K (ms)} & \textbf{8K (ms)} & \textbf{16K (ms)} & \textbf{32K (ms)} & \textbf{64K (ms)} & \textbf{128K (ms)} & \textbf{2K-S1 F7} $\uparrow$ & \textbf{8K-S1 F7} $\uparrow$ & \textbf{QL 32:4} $\uparrow$ & \textbf{R8K ($n{=}12$)} $\uparrow$ \\
    \midrule
    $K{=}27$ (All linear layers) & 240.7 & 481.4 & 973.8 & 2,021.2 & 4,312.2 & 9,860.5 & \textbf{95.0} & \textbf{62.5} & 24.2 & \textbf{67.13} \\
    \rowcolor{oursrow}
    \textbf{$K{=}18$ (Top-18 dynamic $\omega_t$)} & 193.2 & 386.5 & 786.4 & 1,645.0 & 3,549.6 & 8,362.4 & 92.5 & 60.0 & \textbf{26.6} & 65.91 \\
    $K{=}12$ (Top-12 dynamic $\omega_t$) & 161.4 & 326.2 & 662.8 & 1,390.5 & 3,030.8 & 7,363.8 & 47.5 & 27.5 & 19.5 & 60.42 \\
    $K{=}9$ (Top-9 dynamic $\omega_t$) & 145.8 & 293.2 & 600.6 & 1,262.8 & 2,777.1 & 6,857.2 & 47.5 & 30.0 & 18.8 & 61.24 \\
    $K{=}3$ (Early layers L1--L3 only) & 114.5 & 231.3 & 472.9 & 1,008.2 & 2,291.0 & 5,882.1 & 42.5 & 27.5 & 18.8 & 54.58 \\
    $K{=}0$ (All layers routed to w0) & \textbf{99.5} & \textbf{200.6} & \textbf{415.4} & \textbf{894.7} & \textbf{2,035.7} & \textbf{5,352.8} & 22.5 & 12.5 & 1.6 & 48.34 \\
    \midrule
    $K{=}9$ (Deepest L25--L34, excl.\ L1--L3) & 146.2 & 294.6 & 599.3 & 1,258.7 & 2,780.5 & 6,876.6 & 37.5 & 12.5 & 1.6 & 50.09 \\
    \bottomrule
  \end{tabular}}
  \caption{Zero-retraining layer-selective whitening on post-FK2R uniform $K{=}27$ under the Table~\ref{tab:app-eff} segmented-prefill harness on an 80GB H800 GPU, motivating CW-KDN's end-to-end U-shaped routing across 40-example F7, 16-pair 32:4 isolated recall, and 12-example intact-KV RULER-8K.}
  \label{tab:app-selective}
\end{table*}

Replacing 27 of 36 softmax layers cuts 64K cache by 74.3\% from 9,663.7~MB to 2,482.9~MB on CW-KDN, where GQA-shared $P_t$ across $K = 16$ hubs adds 8.4~MB over $K = 0$ at 2,474.5~MB versus 14.2~MB at $K = 27$, while the fused Triton solver accelerates $K = 27$ prefill sixfold over pure PyTorch from 25,319.9~ms to 4,291.6~ms at 64K.
Routing 11 trunk layers to zero-precision kernels in CW-KDN cuts latency to 183.0~ms at 4K, 1,619.8~ms at 32K, 3,355.9~ms at 64K, and 7,975.5~ms at 128K, or 3,143.8~ms and 7,505.3~ms at $K = 13$, beating BD-8 across all lengths, undercutting native Qwen3-4B at 64K, and reaching 1.47 times native speed at 128K between $K = 0$ and $K = 27$.
Under 32K batch-12 serving where native Qwen3-4B runs out of memory, CW-KDN sustains 26.8K prefill and 127.8 decode tokens per second at 54.93~GB peak memory alongside 37.0K, 21.4K, and 22.2K prefill tokens per second on $K = 0$, BD-8, and $K = 27$.

\subsection{Dynamic Write-Weight Profiling and Layer-Selective Whitening}

Forward-pass profiling of $\omega_t = \bar{\beta}_t \rho_t$ across all 27 linear layers of post-FK2R uniform $K = 27$ reveals the 26-fold U-shaped depth profile that motivates CW-KDN's architecture, peaking in early intake layers 1 to 3 at 0.0215 to 0.0320 and deep readout layers 25 to 34 at 0.0076 to 0.0129 while falling to 0.0012 to 0.0039 in middle layers such as layers 8 and 10.
Table~\ref{tab:app-selective} tests this sparsity post hoc without retraining by setting $\rho_{\max} = 0$ on inactive layers so they dispatch directly to fused $K = 0$ kernels, shrinking recurrent state excluding the 2.0~MB convolution buffers from 70.8~MB at $K = 27$ to 66.1~MB at $K = 18$ and 56.6~MB at $K = 0$ while keeping 64K peak GPU memory at 16.3--16.4~GB.

Keeping the top 18 dynamic layers post hoc cuts 4K to 64K prefill latency by 18\% to 20\% relative to $K = 27$ at 4,312.2~ms for 64K and 9,860.5~ms for 128K, reaching 3,549.6~ms at 64K and 8,362.4~ms at 128K while retaining 92.5\% 2K-S1 F7, 60.0\% 8K-S1 F7, 26.6\% QL 32:4 recall on the 16-pair subset, and 65.91 intact-KV RULER-8K, whereas end-to-end U-shaped training at $K = 16$ in CW-KDN further cuts 64K latency to 3,355.9~ms and lifts 8K-S1 F7 to 75.0\%.
Pruning post hoc to $K = 12$ and $K = 9$ lowers 64K latency to 3,030.8~ms and 2,777.1~ms while reducing 2K-S1 F7 to 47.5\%, 8K-S1 F7 to 27.5\% and 30.0\%, QL 32:4 to 19.5\% and 18.8\%, and RULER-8K to 60.42 and 61.24, and disabling $P_t$ across all layers at $K = 0$ drops QL 32:4 to 1.6\% and RULER-8K by 18.79 points to 48.34.
Critically, keeping $P_t$ active only on early layers 1 to 3 nears $K = 0$ latency at 2,291.0~ms for 64K while preserving 18.8\% QL 32:4 recall, 42.5\% 2K-S1 F7, and 54.58 RULER-8K, whereas activating nine deep layers L25--L34 without L1--L3 drops QL 32:4 to 1.6\%, 8K-S1 F7 to 12.5\%, and RULER-8K to 50.09, demonstrating that early precision whitening acts as a primary key-decorrelation intake stage.

\section{Distillation Ablations, MQAR, and Modular Transplantation}
\label{app:ablations}

This section details stage-wise distillation progression, scratch-trained Zoology MQAR comparisons and micro-ablations, FK2R design evolution with full capability retention, and bidirectional modular backbone transplantation.

\subsection{Stage-Wise Distillation Progression}

\begin{table}[t]
  \centering
  \renewcommand{\arraystretch}{0.73}
  \setlength{\tabcolsep}{2.6pt}
  \resizebox{\columnwidth}{!}{%
  \begin{tabular}{llccc}
    \toprule
    \textbf{Stage} & \textbf{Model / Variant} & \textbf{PPL} $\downarrow$ & \textbf{R8K} $\uparrow$ & \textbf{R32K} $\uparrow$ \\
    \midrule
    \multirow{2}{*}{Cold S1 (no conv)} & Official FLA GDN & 17.40 & 30.74 & 18.53 \\
    & Zero-Precision ($K{=}0$) & 16.61 & 42.03 & 26.84 \\
    \midrule
    \multirow{6}{*}{S0+S1+ShortConv} & Official FLA GDN & 15.25 & 48.20 & 31.56 \\
    & \cellcolor{oursrow}\textbf{CW-KDN (ours, $K{=}16$)} & \cellcolor{oursrow}14.59 & \cellcolor{oursrow}62.32 & \cellcolor{oursrow}41.97 \\
    & A Priori U-13 ($K{=}13$) & 14.59 & 61.60 & 40.54 \\
    & Zero-Precision ($K{=}0$) & 14.56 & \textbf{67.18} & 43.88 \\
    & Block-Diagonal ($b{=}8$) & \textbf{14.55} & 66.17 & \textbf{46.33} \\
    & Uniform Full-Rank ($K{=}27$) & 14.56 & 61.30 & 40.18 \\
    \midrule
    \multirow{3}{*}{S2 16K} & Official FLA GDN & 14.95 & 59.34 & 37.28 \\
    & Uniform ($K{=}27$, Det.) & 14.51 & 61.42 & 44.46 \\
    & Zero-Precision ($K{=}0$) & 14.40 & 72.93 & 47.34 \\
    \midrule
    \multirow{7}{*}{S2 20K / 28K} & Official FLA GDN & 14.88 & 64.85 & 44.14 \\
    & \cellcolor{oursrow}\textbf{CW-KDN (ours, $K{=}16$, 20K)} & \cellcolor{oursrow}\textbf{14.32} & \cellcolor{oursrow}73.37 & \cellcolor{oursrow}53.76 \\
    & A Priori U-13 ($K{=}13$, 20K) & 14.33 & 73.58 & 52.98 \\
    & Zero-Precision ($K{=}0$, 20K) & 14.33 & \textbf{73.99} & 53.69 \\
    & Block-Diagonal ($b{=}8$, 20K) & 14.33 & 73.74 & \textbf{54.13} \\
    & Uniform Full-Rank ($K{=}27$, 20K) & 14.34 & 71.52 & 51.90 \\
    & Zero-Precision ($K{=}0$, 28K) & \textbf{14.32} & \textbf{75.09} & 54.05 \\
    \bottomrule
  \end{tabular}}
  \caption{Stage-wise distillation progression using 32 examples per RULER task for intermediate diagnostics (Cold S1, S0+S1+ShortConv, and S2 16K with detached $P_t$ backward denoted Det.) and 100 examples per task for final 20K and 28K evaluations.}
  \label{tab:app-stage}
\end{table}

Table~\ref{tab:app-stage} tracks held-out FineWeb perplexity and RULER accuracy across every phase of three-stage linearization distillation, using 32 examples per task on intermediate diagnostics and 100 examples per task on final Stage~2 evaluations.
Even under Cold Stage~1 without short convolutions or Stage~0 layerwise warm-start, zero-precision $K = 0$ already outperforms FLA GDN by 0.79 perplexity points at 16.61 versus 17.40, 11.29 points on RULER-8K at 42.03 versus 30.74, and 8.31 points on RULER-32K at 26.84 versus 18.53, confirming that GQA-shared geometry and per-channel decay improve linear-layer expressivity immediately.
Adding Stage~0 alignment and short convolutions lifts frozen-backbone RULER-8K to 67.18 on $K = 0$ and 46.33 at 32K on BD-8, while U-shaped CW-KDN ($K = 16$) already beats uniform $K = 27$ on both RULER-8K at 62.32 versus 61.30 and RULER-32K at 41.97 versus 40.18.
\begin{table*}[t]
  \centering
  \renewcommand{\arraystretch}{0.80}
  \resizebox{\textwidth}{!}{%
  \begin{tabular}{lcccccc}
    \toprule
    \textbf{Operator} & \textbf{State} & \textbf{Std (3-seed)} $\uparrow$ & \textbf{Hard Overall} $\uparrow$ & \textbf{$L{=}256$, 64 KV} & \textbf{$L{=}512$, 128 KV} & \textbf{$L{=}1024$, 256 KV} \\
    \midrule
    Precond-KDA ($1{\times}64$) & 4,160 & 69.31 & 52.73 & 52.60 & 14.85 & 4.17 \\
    Official FLA GDN & 4,096 & 81.31 & 56.75 & 63.42 & 21.48 & 5.08 \\
    GLA ($1{\times}64$) & 4,096 & 84.44 & 53.42 & 55.79 & 19.47 & 4.81 \\
    Official KDA ($1{\times}64$ / $2{\times}32$) & 4,096 & 91.51 & 56.88 / 59.94 & 63.49 / 70.30 & 22.09 / 25.82 & 5.31 / 6.75 \\
    \rowcolor{oursrow}
    \textbf{BD-CW-KDN w0} & 3,584 & 92.72 & 64.28 & 77.98 & 36.91 & 10.75 \\
    \rowcolor{oursrow}
    \textbf{BD-CW-KDN-AKL ($b{=}8$, Exact)} & 4,096 & \textbf{94.74} & 71.08 & 92.63 & 49.71 & 13.49 \\
    \rowcolor{oursrow}
    BD-CW-KDN-AKL ($b{=}8$, Detached bwd) & 4,096 & 94.28 & 65.25 & 83.89 & 34.90 & 8.51 \\
    DeltaProduct ($n_h{=}2$, $1{\times}64$) & 4,096 & 93.27 & 72.48 & 89.56 & 55.56 & 18.92 \\
    Preconditioned GDN ($1{\times}64$) & 4,160 & 93.96 & \textbf{74.61} & \textbf{94.07} & \textbf{60.70} & \textbf{18.98} \\
    \bottomrule
  \end{tabular}}
  \caption{Complete Zoology MQAR accuracy in percent trained from scratch under approximately matched state budgets in floats per head, covering the three-seed Standard suite and the Hard suite across sequence lengths.}
  \label{tab:app-mqar-full}
\end{table*}

Opening rank-64 LoRA in Stage~2 raises 32K accuracy by 11.79 points on CW-KDN ($K = 16$) to 53.76 at 14.32 perplexity alongside 73.37 RULER-8K, surpassing uniform $K = 27$ at 71.52 and 51.90 and a priori $K = 13$ on 32K at 52.98, while the 16K diagnostic shows detaching $P_t$ gradients leaves uniform $K = 27$ at 61.42 on RULER-8K and extending $K = 0$ to 28K reaches 75.09 and 54.05.

\subsection{Scratch-Trained Zoology MQAR and Operator Micro-Ablations}

\paragraph{Nine-Operator MQAR Comparison.}

Table~\ref{tab:app-mqar-full} isolates the CW-KDN operator from pretrained weights on two-layer scratch-trained Zoology MQAR across nine recurrent architectures under approximately matched state budgets of 3,584 to 4,160 floats per head.
On the three-seed Standard suite, exact-gradient BD-CW-KDN-AKL ranks first at 94.74\%, ahead of Preconditioned GDN at 93.96\%, DeltaProduct at 93.27\%, zero-precision BD-CW-KDN w0 at 92.72\%, and Official KDA at 91.51\%, while GLA, FLA GDN, and Precond-KDA trail at 84.44\%, 81.31\%, and 69.31\%.

On the Hard suite scaling from 64 pairs at $L = 256$ to 256 pairs at $L = 1024$, adding exact-gradient block-diagonal whitening lifts accuracy over w0 by 6.80 points overall from 64.28\% to 71.08\%, including a 14.65-point gain at $L = 256$ from 77.98\% to 92.63\%, a 12.80-point gain at $L = 512$ from 36.91\% to 49.71\%, and a 2.74-point gain at $L = 1024$ from 10.75\% to 13.49\%.
Although Preconditioned GDN at 74.61\% and DeltaProduct at 72.48\% remain stronger on this two-layer scratch Hard suite, exact BD-8 beats FLA GDN at 56.75\%, GLA at 53.42\%, and Official KDA at 56.88\% to 59.94\% by more than 11 points.
Detaching $P_t$ backward degrades Hard overall by 5.83 points to 65.25\%, cutting $L = 256$ recall to 83.89\%, $L = 512$ recall by 14.81 points to 34.90\%, and $L = 1024$ recall to 8.51\%, matching the 4B distillation finding that analytical Cholesky gradients are essential for learning well-conditioned key geometry.

\paragraph{Controlled Three-Seed Micro-Ablations.}

\begin{table}[t]
  \centering
  \renewcommand{\arraystretch}{0.79}
  \setlength{\tabcolsep}{3.0pt}
  \resizebox{\columnwidth}{!}{%
  \begin{tabular}{lcccc}
    \toprule
    \textbf{MQAR Ablation (Best LR/Seed)} & \textbf{State} & \textbf{3-Seed} $\uparrow$ & \textbf{$L{=}256$} $\uparrow$ & \textbf{All-6} $\uparrow$ \\
    \midrule
    \rowcolor{oursrow}
    \textbf{Full BD-CW-KDN ($b{=}8$, Exact)} & 4,096 & \textbf{94.74} & \textbf{75.90} & \textbf{94.19} \\
    w/ Detached $P_t$ Backward & 4,096 & 94.28 & 72.84 & 93.79 \\
    w/o Precision Whitening (w0) & 3,584 & 92.72 & 69.53 & 91.85 \\
    w/o Write-Gating ($\omega_t{=}\rho_t$) & 4,096 & 87.79 & 55.31 & 86.69 \\
    Replace AKL w/ Trust-Region & 4,096 & 87.78 & 54.20 & 86.90 \\
    w/o AKL (Fixed $\eta_t{=}\beta_t$) & 4,096 & 79.12 & 35.68 & 78.25 \\
    w/o Chunk Shrinkage ($\gamma{\to}1$) & 4,096 & 0.00 (NaN) & 0.00 & 0.00 \\
    \midrule
    Block Size $b{=}2$ ($1{\times}64{\times}32$) & 4,096 & 78.95 & 29.52 & 77.02 \\
    Block Size $b{=}4$ ($1{\times}64{\times}48$) & 4,096 & 87.27 & 48.84 & 85.46 \\
    Block Size $b{=}16$ ($1{\times}128{\times}24$) & 4,096 & 91.76 & 63.96 & 91.03 \\
    \bottomrule
  \end{tabular}}
  \caption{Controlled three-seed operator micro-ablations (seeds 123--125, learning rates 0.003 and 0.005) on Zoology MQAR Standard ($1{\times}64{\times}56$ baseline, $L{=}256$ with 64 KV pairs). Disabling chunk shrinkage triggers rank-collapse NaN divergence on all six runs.}
  \label{tab:app-mqar-abl}
\end{table}

Table~\ref{tab:app-mqar-abl} reports controlled three-seed micro-ablations across seeds 123 to 125 and learning rates 0.003 and 0.005 on the Zoology MQAR Standard suite, tracking the best-configuration three-seed mean, the hardest $L = 256$ cell with 64 KV pairs, and the All-6 mean across both learning rates.
Relative to full exact-gradient BD-CW-KDN at 94.74\% three-seed, 75.90\% on $L = 256$, and 94.19\% All-6, detaching $P_t$ backward lowers $L = 256$ accuracy by 3.06 points to 72.84\%, and removing precision whitening altogether in w0 lowers three-seed accuracy to 92.72\% and $L = 256$ to 69.53\%.

\begin{table*}[t]
  \centering
  \renewcommand{\arraystretch}{0.81}
  \resizebox{\textwidth}{!}{%
  \begin{tabular}{llccccccc}
    \toprule
    \multirow{2}{*}{\textbf{Stage / Design Variant}} & \multirow{2}{*}{\textbf{Model}} & \multicolumn{3}{c}{\textbf{Query-Local (Isolated)} $\uparrow$} & \multicolumn{3}{c}{\textbf{Retained (Full KV)} $\uparrow$} & \textbf{Erased} \\
    \cmidrule(lr){3-5} \cmidrule(lr){6-8} \cmidrule(lr){9-9}
    & & 32:1 & 32:4 & 32:16 & 32:1 & 32:4 & 32:16 & All \\
    \midrule
    Standard Hybrid Distillation (Stage~2 20K) & CW-KDN w0 & 0.0 & 0.0 & 0.0 & 87.5 & 76.6 & 20.3 & 0.0 \\
    Pure Isolated CE (no teacher, no retained) & Official FLA GDN & 0.0 & 0.0 & 0.0 & 0.0 & 0.0 & 0.8 & 0.0 \\
    All-Layer Hidden Align (no corrupt/retain) & CW-KDN w0 & 6.2 & 1.6 & 0.8 & 0.0 & 0.0 & 0.0 & 0.0 \\
    Early-Layer Align + Heavy Leading-Digit Wt. & CW-KDN+AKL / GDN & 0.0 & 0.0 & 0.0 & 0.0 & 0.0 & 0.0 & 0.0 \\
    \midrule
    \multirow{3}{*}{Final-Layer Align + Corrupt + 20\% Retain (1,200 steps)} & Official FLA GDN & 0.0 & 4.7 & 0.0 & 100.0 & 90.6 & 32.4 & 0.0 \\
    & CW-KDN w0 & 0.0 & 4.7 & 2.7 & 75.0 & 96.9 & 34.0 & 0.0 \\
    & \textbf{CW-KDN+AKL} & 12.5 & 14.1 & 4.3 & 100.0 & 96.9 & 31.6 & 0.0 \\
    \midrule
    \multirow{3}{*}{Unanchored 6-Digit FK2R (1,800 steps)} & Official FLA GDN & 6.3 & 12.5 & 12.5 & 100.0 & 100.0 & 96.9 & 0.0 \\
    & CW-KDN+AKL & 12.5 & 32.8 & 30.1 & 100.0 & 100.0 & 95.7 & 0.0 \\
    & CW-KDN w0 & 12.5 & \textbf{35.9} & \textbf{34.0} & 100.0 & 100.0 & \textbf{99.2} & 0.0 \\
    \midrule
    Coupled-Norm Anchor + Mixed-Length FK2R & CW-KDN w0 & 6.2 & 12.5 & 4.3 & 100.0 & 96.9 & 55.5 & 0.0 \\
    \midrule
    \multirow{3}{*}{Decoupled-Norm Anchor + Mixed-Length FK2R} & Official FLA GDN & \textbf{18.8} & 14.1 & 7.4 & 100.0 & 100.0 & 92.2 & 0.0 \\
    & \textbf{CW-KDN w0} & 6.2 & 32.8 & 24.2 & 100.0 & 100.0 & 96.9 & 0.0 \\
    & \textbf{CW-KDN+AKL} & \textbf{18.8} & 29.7 & 23.0 & 100.0 & 96.9 & 80.1 & 0.0 \\
    \bottomrule
  \end{tabular}}
  \caption{Design evolution of FK2R on the 8-pair development split of the 2K-token, 32-fact causal isolation experiment, reporting field accuracy in percent with 0.0\% erased recall and zero counterfactual disagreements.}
  \label{tab:app-fk2r-evo}
\end{table*}

Each stabilization term contributes sharply on high-interference recall: disabling write-gating by setting $\omega_t = \rho_t$ or replacing AKL with trust-region leverage normalization cuts three-seed mean accuracy by 6.95 and 6.96 points to 87.79\% and 87.78\% and reduces the $L = 256$ cell by over 20 points to 55.31\% and 54.20\%.
Removing AKL entirely via fixed $\eta_t = \beta_t$ drops three-seed accuracy by 15.62 points to 79.12\% and halves $L = 256$ accuracy to 35.68\%, while disabling chunk shrinkage as $\gamma \to 1$ triggers rank-collapse NaN divergence across all six runs.
Because holding total state fixed at 4,096 floats couples block size to value width, block size $b = 8$ balances cross-channel decorrelation against value capacity, beating $b = 2$ at 78.95\%, $b = 4$ at 87.27\%, and $b = 16$ at 91.76\% by 15.79, 7.47, and 2.98 points on three-seed mean and by 46.38, 27.06, and 11.94 points at $L = 256$.

\subsection{FK2R Design Evolution and Capability Retention}

\paragraph{FK2R Design Evolution.}

Table~\ref{tab:app-fk2r-evo} documents the progression of FK2R training designs on the 8-pair development split of the 2K-token, 32-fact causal isolation experiment, while Table~\ref{tab:fk2r} scales the final recipe to 64 pairs.
Standard Stage~2 20K distillation achieves 87.5\% intact-KV recall at 32:1 and 76.6\% at 32:4 yet remains at 0.0\% under Query-Local isolation across all query counts.
Naive isolated cross-entropy collapses both isolated and retained accuracy to near zero, and aligning all hidden layers or early layers without corruption and retention destroys intact-KV recall completely to 0.0\%.
Restricting hidden alignment to the final layer while introducing answer-digit corruption and a 20\% retained branch restores 90.6\% to 100.0\% retained recall at 32:4 and unlocks nonzero isolated recall, led by full-rank CW-KDN+AKL at 12.5\% on 32:1 and 14.1\% on 32:4.

\begin{table*}[t]
  \centering
  \renewcommand{\arraystretch}{0.73}
  \resizebox{\textwidth}{!}{%
  \begin{tabular}{llccccccc}
    \toprule
    \textbf{Model / FK2R Ablation} & \textbf{Checkpoint} & \textbf{PPL} $\downarrow$ & \textbf{RULER-8K} $\uparrow$ & \textbf{RULER-32K} $\uparrow$ & \textbf{ARC-C} $\uparrow$ & \textbf{HellaSwag} $\uparrow$ & \textbf{MMLU} $\uparrow$ & \textbf{GSM8K (Strict / Flex)} $\uparrow$ \\
    \midrule
    \multicolumn{9}{l}{Selective-Plasticity Dual-Horizon FK2R on CW-KDN vs.\ External Baselines and Plasticity / Precision Ablations} \\
    \multirow{2}{*}{Official FLA GDN} & Stage~2 20K (Init) & 14.88 & 64.85 & 44.14 & 51.28 & 65.70 & 50.09 & 43.52 / 43.59 \\
    & After FK2R & 14.91 & 55.71 & 30.32 & 51.62 & 65.67 & 49.20 & 37.07 / 37.30 \\
    \midrule
    \multirow{2}{*}{Preconditioned GDN} & Stage~2 20K (Init) & 14.91 & 63.61 & 41.76 & 50.68 & 65.61 & 50.83 & 42.61 / 42.84 \\
    & After FK2R & 14.91 & 62.60 & 27.84 & 51.37 & 65.64 & 53.50 & 32.22 / 32.68 \\
    \midrule
    \rowcolor{oursrow}
    & Stage~2 20K (Init) & 14.32 & 73.37 & 53.76 & 50.94 & 66.91 & 57.40 & 54.36 / 55.50 \\
    \rowcolor{oursrow}
    \multirow{-2}{*}{\textbf{CW-KDN (ours, $K{=}16$, Unified FK2R)}} & After FK2R & \textbf{14.29} & 72.86 & \textbf{44.81} & 50.85 & 66.89 & \textbf{59.21} & \textbf{55.65} / \textbf{56.18} \\
    \midrule
    CW-KDN ($K{=}16$, Frozen-$D_t$ Abl.) & After FK2R & 14.30 & \textbf{72.93} & 43.28 & 51.02 & \textbf{66.98} & 58.10 & 53.37 / 54.06 \\
    \midrule
    \multirow{2}{*}{Zero-Precision ($K{=}0$, Short-Anc.)} & Stage~2 20K (Init) & 14.33 & 73.99 & 53.69 & 52.22 & 66.79 & 56.57 & 55.42 / 56.48 \\
    & After FK2R & 14.37 & 69.07 & 43.45 & 51.11 & 66.75 & 57.57 & 45.94 / 47.84 \\
    \multirow{2}{*}{Block-Diagonal ($b{=}8$, Short-Anc.)} & Stage~2 20K (Init) & 14.33 & 73.74 & 54.13 & 52.30 & 66.80 & 56.32 & 56.03 / 56.48 \\
    & After FK2R & 14.42 & 71.68 & 41.87 & \textbf{51.79} & 66.52 & 57.00 & 43.29 / 45.87 \\
    \multirow{2}{*}{Uniform Full-Rank ($K{=}27$, Short-Anc.)} & Stage~2 20K (Init) & 14.34 & 71.52 & 51.90 & 52.47 & 66.95 & 56.79 & 55.80 / 56.03 \\
    & After FK2R & 14.39 & 67.89 & 35.80 & 51.02 & 66.83 & 57.54 & 46.55 / 48.37 \\
    \midrule
    \multicolumn{9}{l}{Unanchored Six-Digit FK2R Ablation from Stage~1 Init Illustrating Collapse Without Anchor} \\
    \multirow{2}{*}{Zero-Precision ($K{=}0$), Unanchored} & Stage~1 (Init) & 14.56 & 64.97 & 43.79 & 52.05 & 66.64 & 54.99 & 48.98 / 51.93 \\
    & After Unanch.\ FK2R & 16.04 & 8.31 & 3.50 & 49.23 & 62.79 & 43.09 & 1.29 / 2.58 \\
    \multirow{2}{*}{Uniform ($K{=}27$), Unanchored} & Stage~1 (Init) & 14.72 & 54.93 & 37.40 & 50.85 & 66.07 & 54.30 & 42.99 / 43.44 \\
    & After Unanch.\ FK2R & 16.22 & 6.80 & 3.70 & 47.18 & 62.53 & 39.25 & 0.00 / 0.91 \\
    \bottomrule
  \end{tabular}}
  \caption{Complete seven-benchmark general capability retention comparing matched 20K initialization against selective-plasticity dual-horizon FK2R on CW-KDN, frozen-$D_t$ and unconstrained short-anchor precision ablations, external baselines, and unanchored collapse controls, with bold marking the best post-FK2R model.}
  \label{tab:app-retention-full}
\end{table*}

Extending training to 1,800 steps with the five-stage density curriculum under unanchored 6-digit FK2R raises 32:16 isolated recall to 30.1\% for CW-KDN+AKL and 34.0\% for w0 alongside 95.7\% to 99.2\% retained recall, but triggers severe general-capability collapse as shown in Table~\ref{tab:app-retention-full}.
Adding a coupled-norm KL anchor prevents collapse yet damps 32:16 isolated recall down to 4.3\% and retained 32:16 recall to 55.5\% because large anchor gradients dominate the shared clip budget.
Decoupling the anchor and FK2R gradient-norm clips alongside mixed-length targets restores strong 32:4 and 32:16 isolated recall at 32.8\% and 24.2\% for w0 and 29.7\% and 23.0\% for CW-KDN+AKL while preserving intact-KV retrieval and language modeling.
On the Stage~1 unanchored leave-one-out ablation in Table~\ref{tab:abl-fk2r} over 32 pairs at 32:16, Unanchored FK2R reaches 34.0\% compared with 15.8\% without the retained branch, 16.7\% without digit corruption, 22.3\% without teacher KL and feature alignment, and 17.3\% without the five-stage curriculum, while scaling to U-shaped CW-KDN under selective-plasticity dual-horizon anchoring lifts 64-pair 32:1 recall to 25.8\% and 16:4 recall to 85.2\% in Table~\ref{tab:fk2r}.

\paragraph{Complete Seven-Benchmark Capability Retention.}

Table~\ref{tab:app-retention-full} expands Table~\ref{tab:abl-retention} across all seven general-capability benchmarks for CW-KDN under selective-plasticity dual-horizon FK2R, its frozen-$D_t$ and unconstrained short-anchor precision ablations, external baselines, and Stage~1 unanchored collapse controls.
Without the decoupled KL anchor, both unanchored runs collapse severely: FineWeb perplexity rises by 1.48 to 1.50 points to 16.04 and 16.22, RULER-8K falls to 6.80--8.31, RULER-32K falls to 3.50--3.70, MMLU loses 11.90 to 15.05 points, and strict GSM8K drops to 0.00--1.29.

\begin{table*}[t]
  \centering
  \renewcommand{\arraystretch}{0.80}
  \resizebox{\textwidth}{!}{%
  \begin{tabular}{llcccccc}
    \toprule
    \textbf{Model} & \textbf{Modular Configuration} & \textbf{QL 32:4 ($n{=}64$)} $\uparrow$ & \textbf{2K-S1 (P6 / F7)} $\uparrow$ & \textbf{8K-S1 F7} $\uparrow$ & \textbf{R32K ($n{=}100$)} $\uparrow$ & \textbf{32K Recov.} & \textbf{GSM8K ($n{=}1{,}319$)} $\uparrow$ \\
    \midrule
    \multirow{5}{*}{CW-KDN w0}
      & Stage~2 20K Reference, Pre Linear + Pre Backbone & 0.0 & 0.0 / 0.0 & 0.0 & 53.69 & 100.0\% & 55.42 \\
      & FK2R Base, Post Linear + Post Backbone & \textbf{26.8} & \textbf{2.5} / 0.0 & 0.0 & 43.45 & 0.0\% & 45.94 \\
      & Forward: Post Linear + Pre 9 Softmax & 24.8 & 0.0 / 0.0 & 0.0 & 44.47 & 10.0\% & 46.40 \\
      & Forward: Post Linear + Pre Full Backbone & 9.0 & 0.0 / 0.0 & 0.0 & 47.19 & 36.5\% & 46.78 \\
      & \textbf{Reverse: Pre Linear + Post Full Backbone} & 0.0 & 0.0 / 0.0 & 0.0 & \textbf{53.79} & \textbf{101.0\%} & \textbf{55.72} \\
    \midrule
    \multirow{5}{*}{CW-KDN+AKL}
      & Stage~2 20K Reference, Pre Linear + Pre Backbone & 0.0 & 0.0 / 0.0 & 0.0 & 51.90 & 100.0\% & 55.80 \\
      & FK2R Base, Post Linear + Post Backbone & \textbf{28.9} & \textbf{100.0} / 95.0 & \textbf{62.5} & 35.80 & 0.0\% & 46.55 \\
      & Forward: Post Linear + Pre 9 Softmax & 22.9 & 97.5 / \textbf{100.0} & 57.5 & 39.94 & 25.7\% & 46.55 \\
      & Forward: Post Linear + Pre Full Backbone & 11.3 & 92.5 / 85.0 & 35.0 & 46.36 & 65.6\% & 46.70 \\
      & \textbf{Reverse: Pre Linear + Post Full Backbone} & 0.0 & 0.0 / 0.0 & 0.0 & \textbf{52.58} & \textbf{104.2\%} & \textbf{55.19} \\
    \bottomrule
  \end{tabular}}
  \caption{Bidirectional zero-retraining modular backbone transplantation pairing forward restoration of pre-FK2R softmax and feed-forward weights onto post-FK2R linear layers with reverse transplantation of post-FK2R backbones onto pre-FK2R linear layers across 64-pair 32:4 recall, 40-prompt RULER S1, 1,300-example RULER-32K, and 1,319-example strict 5-shot GSM8K.}
  \label{tab:app-transplant}
\end{table*}

By contrast, short-horizon anchoring at 1.5K to 4K stabilizes perplexity within 0.09 points and lifts MMLU to 57.00--57.57 across unconstrained $K = 0$, BD-8, and $K = 27$, whereas freely updating all 27 decay gates on 2K prompts shifts GSM8K to 43.29--46.55 and RULER-32K to 35.80--43.45 alongside 30.32 and 37.07 on FLA GDN and 27.84 and 32.22 on Preconditioned GDN.
Isolating $D_t$ plasticity on CW-KDN resolves this trade-off: completely freezing $D_t$ keeps 14.30 perplexity, 72.93 RULER-8K, 43.28 RULER-32K, 58.10 MMLU, and 53.37 GSM8K while blocking 8K-S1 gating at 0.0\% F7 in Table~\ref{tab:app-ood-ruler}, whereas tethering $D_t$ at 4\% learning rate to Stage~2 with 15\% trunk learning rate and a 1.5K to 10K anchor lowers perplexity to 14.29, lifts MMLU to 59.21 and GSM8K to 55.65 strict or 56.18 flexible, retains 72.86 RULER-8K, and raises post-FK2R RULER-32K to 44.81 alongside 75.0\% 8K-S1 F7.

\subsection{Zero-Retraining Modular Backbone Transplantation}

Table~\ref{tab:app-transplant} establishes a bidirectional 2$\times$2 modular causal dissociation on unconstrained short-anchor FK2R across all 1,300 RULER-32K and 1,319 GSM8K examples, pinpointing linear-layer updates as the locus of GSM8K drift that motivated CW-KDN's selective-plasticity design.
Relative to the Stage~2 20K reference at 53.69 RULER-32K and 55.42 GSM8K on zero-precision $K = 0$ and 51.90 and 55.80 on uniform $K = 27$, unconstrained short-anchor FK2R reaches 26.8\% and 28.9\% isolated 32:4 recall at 43.45 and 35.80 RULER-32K and 45.94 and 46.55 GSM8K.
Under forward transplantation keeping all 27 FK2R linear layers fixed, restoring pre-FK2R weights of only the 9 softmax layers preserves 24.8\% and 22.9\% isolated 32:4 recall on $K = 0$ and $K = 27$, lifts $K = 27$ 2K-S1 F7 from 95.0\% to 100.0\% while holding 8K-S1 F7 at 57.5\%, and recovers 10.0\% and 25.7\% of the RULER-32K gap to 44.47 and 39.94.
Restoring all 9 softmax layers and all 36 feed-forward blocks recovers 36.5\% of the 32K margin on $K = 0$ to 47.19 and 65.6\% on $K = 27$ to 46.36, while lowering isolated 32:4 recall to 9.0\% and 11.3\% and $K = 27$ 8K-S1 F7 from 62.5\% to 35.0\% with 85.0\% retained at 2K-S1.

\begin{table*}[t]
  \centering
  \renewcommand{\arraystretch}{0.81}
  \resizebox{\textwidth}{!}{%
  \begin{tabular}{llcccccccccc}
    \toprule
    \multirow{2}{*}{\textbf{Pretrained Hybrid}} & \multirow{2}{*}{\textbf{Regime}} & \multicolumn{5}{c}{\textbf{Synthetic 2K Capacity Curve}} & \multicolumn{5}{c}{\textbf{Official RULER ($n{=}40$)}} \\
    \cmidrule(lr){3-7} \cmidrule(lr){8-12}
    & & 4:1 & 8:4 & 16:4 & 32:1 & 32:4 & 2K-S1 & 8K-S1 & 8K-S2 & 8K-MK1 & 8K-QA1 \\
    \midrule
    \multirow{3}{*}{Qwen3.5-4B (24 GDN + 8 FA, 75\%)}
      & Retained (Full KV) & 100.0 & 100.0 & 100.0 & 100.0 & 100.0 & 100.0 & 100.0 & 100.0 & 100.0 & 87.5 \\
      & Query-Local (No FA Prefix) & 0.0 & 0.0 & 0.0 & 0.0 & 0.0 & 0.0 & 0.0 & 0.0 & 0.0 & 7.5 \\
      & Recurrent-Erased & 0.0 & 0.0 & 0.0 & 0.0 & 0.0 & 0.0 & 0.0 & 0.0 & 0.0 & 30.0 \\
    \midrule
    \multirow{3}{*}{Granite-4.0-H-Micro (36 Mamba2 + 4 FA, 90\%)}
      & Retained (Full KV) & 100.0 & 96.1 & 79.7 & 93.8 & 80.5 & 100.0 & 100.0 & 100.0 & 97.5 & 70.0 \\
      & Query-Local (No FA Prefix) & 0.0 & 0.0 & 0.0 & 0.0 & 0.0 & 0.0 & 0.0 & 0.0 & 0.0 & 22.5 \\
      & Recurrent-Erased & 0.0 & 0.0 & 0.0 & 0.0 & 0.0 & 0.0 & 0.0 & 0.0 & 0.0 & 40.0 \\
    \bottomrule
  \end{tabular}}
  \caption{Causal isolation experiment on two from-scratch pretrained open-weight hybrids without any distillation or FK2R training. Synthetic columns report field accuracy over 16 to 32 pairs with 0 of 8 counterfactual erasure disagreements, RULER needle columns report 7-digit exact match over 40 prompts, and 8K-QA1 reports substring match.}
  \label{tab:app-pretrained}
\end{table*}

In sharp contrast, full-backbone restoration shifts strict 5-shot GSM8K by 0.84 points on $K = 0$ from 45.94 to 46.78 and 0.15 points on $K = 27$ from 46.55 to 46.70 across all 1,319 examples.
Reverse transplantation completes the 2$\times$2 dissociation by pairing untouched pre-FK2R Stage~2 linear layers with the full post-FK2R softmax and feed-forward backbone.
Without retraining, reverse transplantation returns isolated 32:4 and RULER S1 recall to 0.0\% while keeping intact-KV 32:4 recall at 93.8\% on $K = 0$ and 92.0\% on $K = 27$, preserves full intact-cache RULER-32K at 53.79 and 52.58 for 101.0\% and 104.2\% recovery, and retains full strict 5-shot GSM8K at 55.72 and 55.19, matching or exceeding Stage~2 baselines.
Together, these four cells confirm that unconstrained GSM8K drift originated inside the linear layers while 32K drift reflected short-anchor co-adaptation, directly explaining why Stage~2 $D_t$ tethering and 10K anchoring in Table~\ref{tab:app-retention-full} eliminate GSM8K drift and lift 32K retention.

\begin{table*}[t]
  \centering
  \renewcommand{\arraystretch}{0.74}
  \resizebox{\textwidth}{!}{%
  \begin{tabular}{lcccccccccccccc}
    \toprule
    \multirow{2}{*}{\textbf{Model / FK2R Variant}} & \multicolumn{4}{c}{\textbf{RULER 2K-S1 (pfx 1,731)}} & \multicolumn{4}{c}{\textbf{RULER 8K-S1 (pfx 8,019)}} & \multicolumn{3}{c}{\textbf{RULER 8K-S2 (pfx 7,668)}} & \multicolumn{2}{c}{\textbf{RULER 8K-MK1}} & \textbf{Erased} \\
    \cmidrule(lr){2-5} \cmidrule(lr){6-9} \cmidrule(lr){10-12} \cmidrule(lr){13-14} \cmidrule(lr){15-15}
    & Ret & Pre-6 & F7 & d7 & Ret & Pre-6 & F7 & d7 & Ret & $\ge$5/6 & Dig-6 & Ret & Dig-6 & Pre-6 \\
    \midrule
    \multicolumn{15}{l}{Before FK2R under Matched 20K Controls (40 Examples per Task)} \\
    Official FLA GDN & 100.0 & 0.0 & 0.0 & 12.5 & 100.0 & 0.0 & 0.0 & 10.0 & 97.5 & 0.0 & 7.5 & 77.5 & 9.6 & 0.0 \\
    Zero-Precision ($K{=}0$, w0) & 100.0 & 0.0 & 0.0 & 10.0 & 100.0 & 0.0 & 0.0 & 15.0 & 100.0 & 0.0 & 5.0 & 92.5 & 3.8 & 0.0 \\
    Block-Diagonal ($b{=}8$) & 100.0 & 0.0 & 0.0 & 7.5 & 100.0 & 0.0 & 0.0 & 12.5 & 100.0 & 0.0 & 5.4 & 87.5 & 3.8 & 0.0 \\
    Uniform Full-Rank ($K{=}27$) & 100.0 & 0.0 & 0.0 & 7.5 & 100.0 & 0.0 & 0.0 & 5.0 & 100.0 & 0.0 & 6.2 & 95.0 & 6.2 & 0.0 \\
    \midrule
    \multicolumn{15}{l}{After Gradient-Anchored FK2R under Zero-Shot OOD Transfer (40 Examples per Task)} \\
    Official FLA GDN & 80.0 & 0.0 & 0.0 & 7.5 & 77.5 & 0.0 & 0.0 & 7.5 & 97.5 & 0.0 & 8.8 & 67.5 & 8.3 & 0.0 \\
    Preconditioned GDN & 100.0 & 0.0 & 0.0 & 7.5 & 100.0 & 0.0 & 0.0 & 5.0 & 97.5 & 0.0 & 7.1 & 77.5 & 8.8 & 0.0 \\
    \rowcolor{oursrow}
    \textbf{CW-KDN (ours, $K{=}16$, Unified FK2R)} & 97.5 & \textbf{100.0} & 90.0 & 90.0 & 90.0 & \textbf{87.5} & \textbf{75.0} & \textbf{85.0} & 95.0 & \textbf{10.0} & 18.3 & 80.0 & 7.5 & 0.0 \\
    CW-KDN ($K{=}16$, Frozen-$D_t$ Abl.) & 95.0 & 0.0 & 0.0 & 15.0 & 97.5 & 10.0 & 0.0 & 2.5 & 95.0 & 7.5 & 19.2 & 80.0 & 6.2 & 0.0 \\
    Zero-Precision ($K{=}0$, Short-Anc.) & 100.0 & 2.5 & 0.0 & 15.0 & 100.0 & 0.0 & 0.0 & 15.0 & 100.0 & 5.0 & 13.3 & 90.0 & 7.1 & 0.0 \\
    Block-Diagonal ($b{=}8$, Short-Anc.) & 100.0 & 0.0 & 0.0 & 7.5 & 85.0 & 0.0 & 0.0 & 7.5 & 97.5 & 2.5 & 10.0 & 90.0 & 6.2 & 0.0 \\
    Uniform Full-Rank ($K{=}27$, Short-Anc.) & 100.0 & \textbf{100.0} & \textbf{95.0} & \textbf{95.0} & 75.0 & 75.0 & 62.5 & 72.5 & 95.0 & \textbf{10.0} & \textbf{22.5} & 87.5 & \textbf{10.0} & 0.0 \\
    \bottomrule
  \end{tabular}}
  \caption{Zero-shot out-of-distribution Query-Local transfer on official RULER 2K and 8K across 40 examples per task, reporting intact-KV 7-digit match Ret alongside Query-Local unconstrained 6-digit prefix Pre-6, digit-constrained 7-digit match F7, seventh-digit accuracy d7, at least five of six digits, and per-digit accuracy in percent.}
  \label{tab:app-ood-ruler}
\end{table*}

\section{Pretrained Hybrids and Out-of-Distribution Transfer}
\label{app:transfer}

This section extends causal prefix isolation to publicly released pretrained hybrids and evaluates the scope and boundaries of zero-shot out-of-distribution RULER and open-domain QA transfer.

\subsection{From-Scratch Pretrained Open-Weight Hybrids}

Table~\ref{tab:app-pretrained} applies the exact causal isolation protocol to two publicly released hybrids pretrained from scratch without linearization distillation or FK2R: Qwen3.5-4B, which mixes 24 GDN layers with 8 softmax layers at a 75\% linear ratio, and Granite-4.0-H-Micro, which mixes 36 Mamba2 layers with 4 softmax layers at a 90\% linear ratio.
With intact softmax prefix caches under the Retained regime, Qwen3.5-4B scores 100.0\% across every synthetic capacity cell from 4:1 to 32:4 and every official RULER needle task from 2K to 8K, while Granite-4.0-H-Micro scores 100.0\% at 4:1, 96.1\% at 8:4, 79.7\% at 16:4, 93.8\% at 32:1, and 80.5\% at 32:4 alongside 97.5\% to 100.0\% on official RULER needles.

Once prefix tokens are removed from softmax caches under Query-Local masking, both pretrained hybrids drop to 0.0\% on every synthetic and RULER exact-retrieval task across all densities with zero counterfactual erasure disagreements.
On open-domain RULER 8K-QA1, Query-Local masking likewise falls below the Recurrent-Erased parametric prior on both models, dropping from 87.5\% retained to 7.5\% compared with 30.0\% erased for Qwen3.5-4B and from 70.0\% retained to 22.5\% compared with 40.0\% erased for Granite-4.0-H-Micro.
These results confirm that the absence of standalone recurrent recall emerges naturally in standard large-scale hybrid pretraining rather than only under linearization distillation, reflecting softmax free-riding in Qwen3.5-4B and coupled path dependence in 90\%-linear Granite-4.0-H-Micro as isolated in Table~\ref{tab:app-2x2-iso}.

\subsection{Zero-Shot Out-of-Distribution RULER and QA Transfer Evaluation}

Table~\ref{tab:app-ood-ruler} characterizes the scope and boundary of zero-shot out-of-distribution Query-Local transfer on official 7-digit RULER prompts across 40 examples per task.
Before FK2R, all Stage~2 hybrids remain at 0.0\% unconstrained Pre-6 and 0.0\% F7 across every task despite 77.5\% to 100.0\% intact-KV accuracy, with near-chance seventh-digit accuracy of 5.0\% to 15.0\% and per-digit accuracy of 3.8\% to 9.6\%.
After FK2R, full-rank Cholesky--Woodbury preconditioning separates cleanly on repetitive-distractor single-needle prompts, with U-shaped CW-KDN achieving 100.0\% Pre-6 at 2K-S1 and 87.5\% Pre-6 with 96.3\% six-digit accuracy at 8K-S1, four times its 2K FK2R training length, while raising intact-KV 8K-S1 retention from 75.0\% on uniform $K = 27$ to 90.0\%.
Because six-digit targets predominate during FK2R, unconstrained greedy decoding emits a period at step seven across all 40 prompts, yielding 0.0\% unconstrained 7-digit exact match.
Constraining the first seven steps to digits without retraining yields 90.0\% strict 7-digit match at 2K-S1 and 75.0\% strict 7-digit match with 85.0\% seventh-digit accuracy at 8K-S1 on CW-KDN, surpassing uniform $K = 27$ by 12.5 points on both 8K Pre-6 and F7 while zero-precision $K = 0$, BD-8, frozen-$D_t$, and all external baselines stay at 0.0\% F7 with zero erased Pre-6 recall.

\begin{table*}[t]
  \centering
  \renewcommand{\arraystretch}{0.78}
  \scriptsize
  \setlength{\tabcolsep}{4.5pt}
  \begin{tabular}{ccccccccc}
    \toprule
    \multirow{2}{*}{\textbf{FA Layer}} & \multicolumn{4}{c}{\textbf{Before FK2R (CW-KDN)}} & \multicolumn{4}{c}{\textbf{After FK2R (CW-KDN)}} \\
    \cmidrule(lr){2-5} \cmidrule(lr){6-9}
    & Tgt-4 Mean & Tgt-4 Max & Prefix & Query Local & Tgt-4 Mean & Tgt-4 Max & Prefix & Query Local \\
    \midrule
    L0 & 0.70 & 3.28 & 43.04 & 56.96 & 0.72 & 3.31 & 43.71 & 56.29 \\
    L4 & 1.41 & 7.48 & 53.11 & 46.89 & 1.09 & 7.76 & 46.05 & 53.95 \\
    L7 & 5.76 & 58.75 & 70.85 & 29.15 & 5.86 & 63.36 & 58.88 & 41.12 \\
    L11 & 4.44 & 45.28 & 65.82 & 34.18 & 2.76 & 51.30 & 53.71 & 46.30 \\
    L15 & 5.61 & 65.01 & 57.06 & 42.94 & 5.30 & 56.18 & 57.16 & 42.85 \\
    L21 & 4.73 & 29.25 & 56.61 & 43.40 & 3.81 & 21.02 & 61.15 & 38.85 \\
    L23 & 9.92 & 60.39 & 59.40 & 40.60 & 12.98 & 66.68 & 59.07 & 40.93 \\
    L29 & \textbf{17.17} & \textbf{74.83} & \textbf{95.55} & 4.46 & 15.27 & 81.36 & 83.10 & 16.89 \\
    L35 & 0.19 & 0.94 & 59.92 & 40.07 & 0.63 & 2.95 & 54.12 & 45.88 \\
    \bottomrule
  \end{tabular}
  \caption{Attention mass in percent across all 9 retained softmax layers on the 32-fact, 4-query counterfactual instance in Figure~\ref{fig:motivation}, averaged over answer steps with Tgt-4 Max denoting the peak head.}
  \label{tab:app-fa-mass}
\end{table*}

Transfer beyond repetitive single-needle distractors defines clear scope boundaries.
On unseen natural-language essays in 8K-S2, unified CW-KDN reaches 10.0\% at five of six digits alongside 5.0\% unconstrained Pre-6 and 5.0\% digit-constrained 7-digit match compared with 0.0\% F7 on uniform $K = 27$, $K = 0$, BD-8, and all external baselines, while multi-key 8K-MK1 remains at 0.0\% strict match with 7.5\% to 10.0\% per-digit accuracy.
On 40 open-domain QA examples with post-FK2R $K = 0$, Query-Local scores 5.0 compared with 30.0 erased and 40.0 retained on RULER 8K-QA1, and averages 10.8 compared with 16.1 erased and 26.1 retained across LongBench MultiFieldQA-en, HotpotQA, and Qasper, mirroring the pretrained hybrids in Table~\ref{tab:app-pretrained}.

\section{Causal Mechanistic Analyses and Layer Profiles}
\label{app:case}

This section profiles the uniform 27-layer full-rank and zero-precision CW-KDN operators against baselines across layerwise softmax attention shifts, single-layer linear erasure, the complete $2\times 2$ causal isolation matrix, direct gradient flow, and frozen-state linear probing that motivated CW-KDN's U-shaped design.

\subsection{Layerwise Attention Allocation and Recurrent-State Erasure}

\paragraph{Retained Softmax Attention Mass Allocation.}

Table~\ref{tab:app-fa-mass} quantifies softmax attention across all nine full-attention layers on the 2,039-token, 32-fact, 4-query instance in Figure~\ref{fig:motivation}, containing 1,926 prefix tokens.
On this representative counterfactual instance, attention shifts before FK2R from query positions to the prefix with depth: early layer L0 places 43.04\% of mass on the prefix and 56.96\% on query-local tokens, mid-depth layers L7 and L11 place 70.85\% and 65.82\% of mean-head mass on prefix tokens with peak heads reaching 58.75\% and 45.28\% on target facts, and deep layer L29 directs 95.55\% to the prefix while focusing 74.83\% of its sharpest head on the four target facts, leaving only 4.46\% query-local mass.

After FK2R on the same probe, retained softmax layers redirect mass toward local query tokens carrying recurrently propagated facts while L0 remains nearly unchanged at 43.71\% prefix mass.
Specifically, L4 shifts 7.06 points toward query-local positions from 46.89\% to 53.95\%, L7 and L11 shift 11.97 and 12.12 points into query-local tokens to 41.12\% and 46.30\%, and L29 cuts distractor-fact prefix mass from 15.0\% to 3.1\% while nearly quadrupling query-local mass from 4.46\% to 16.89\% under intact caches.
Meanwhile, deep layers L23 and L29 retain sharp target-fact heads peaking at 66.68\% and 81.36\% when prefix caches remain unmasked, reflecting dual-pathway operation where intact caches preserve direct softmax readout alongside newly written recurrent memory.

\paragraph{Single-Layer Recurrent-State Erasure Across Depth.}

\begin{table}[t]
  \centering
  \renewcommand{\arraystretch}{0.76}
  \setlength{\tabcolsep}{3.2pt}
  \resizebox{\columnwidth}{!}{%
  \begin{tabular}{lccccc}
    \toprule
    \textbf{Post-FK2R Model} & \textbf{Base} & \textbf{Peak Drop} & \textbf{Hubs} & \textbf{Top-5} & \textbf{$\exp H$} $\uparrow$ \\
    \midrule
    Official FLA GDN & 20.3 & 20.3 (L24) & 3 & 10.3 & 7.4 \\
    Precond.\ GDN & 40.6 & 39.1 (L24) & 5 & 21.2 & 7.6 \\
    \rowcolor{oursrow}
    \textbf{CW-KDN w0} & 29.7 & 29.7 (L24) & 3 & 12.8 & 5.2 \\
    \rowcolor{oursrow}
    \textbf{CW-KDN+AKL} & 28.1 & 26.6 (L24) & \textbf{6} & 12.2 & \textbf{8.5} \\
    \bottomrule
  \end{tabular}}
  \caption{Single-layer recurrent-state erasure across all 27 linear layers on 16 held-out multi-query test instances under Query-Local decoding in field accuracy (\%). Hubs count layers with at least a 5-point drop, Top-5 averages the five largest drops, and $\exp H$ gives effective layer diversity.}
  \label{tab:app-layer-erase}
\end{table}

\begin{table*}[t]
  \centering
  \renewcommand{\arraystretch}{0.73}
  \setlength{\tabcolsep}{5.0pt}
  \resizebox{\textwidth}{!}{%
  \begin{tabular}{llccccccc}
    \toprule
    \multirow{2}{*}{\textbf{Group}} & \multirow{2}{*}{\textbf{Model}} & \textbf{Retained} & \multicolumn{2}{c}{\textbf{Softmax-Only}} & \multicolumn{2}{c}{\textbf{Query-Local}} & \multicolumn{2}{c}{\textbf{Recurrent-Erased}} \\
    \cmidrule(lr){3-3} \cmidrule(lr){4-5} \cmidrule(lr){6-7} \cmidrule(lr){8-9}
    & & Field & Field & Digit & Field & Digit & Field & Digit \\
    \midrule
    \multirow{2}{*}{Pretrained}
      & Qwen3.5-4B, 75\% GDN & 100.0 & 92.2 & 92.8 & 0.0 & 7.0 & 0.0 & 5.7 \\
      & Granite-4.0-H-Micro, 90\% Mamba2 & 80.5 & 7.8 & 13.8 & 0.0 & 6.1 & 0.0 & 5.7 \\
    \midrule
    \multirow{7}{*}{Pre-FK2R}
      & GLA & 49.2 & 28.1 & 36.9 & 0.0 & 6.0 & 0.0 & 6.8 \\
      & DeltaProduct ($n_h{=}2$) & 35.9 & 22.7 & 30.9 & 0.0 & 6.8 & 0.0 & 7.3 \\
      & Official FLA GDN & 62.1 & 48.4 & 53.5 & 0.0 & 7.1 & 0.0 & 6.0 \\
      & Preconditioned GDN & 66.4 & 57.4 & 63.3 & 0.0 & 9.3 & 0.0 & 5.2 \\
      & CW-KDN w0 & 73.4 & 59.0 & 64.3 & 0.0 & 7.2 & 0.0 & 7.0 \\
      & BD-CW-KDN-AKL ($b{=}8$) & 79.3 & 52.0 & 59.1 & 0.0 & 0.2 & 0.0 & 7.0 \\
      & CW-KDN+AKL & 61.3 & 28.9 & 36.5 & 0.0 & 0.0 & 0.0 & 7.0 \\
    \midrule
    \multirow{5}{*}{Post-FK2R}
      & Official FLA GDN & 98.8 & 99.2 & 99.7 & 10.2 & 58.3 & 0.0 & 13.4 \\
      & Preconditioned GDN & 100.0 & 99.2 & 99.2 & 23.1 & 71.1 & 0.0 & 8.3 \\
      & \textbf{CW-KDN w0} & 99.6 & 98.4 & 98.4 & 25.0 & 73.6 & 0.0 & 9.2 \\
      & \textbf{BD-CW-KDN-AKL ($b{=}8$)} & 100.0 & 97.7 & 98.1 & 28.1 & \textbf{75.4} & 0.0 & 9.2 \\
      & \textbf{CW-KDN+AKL} & 99.2 & 98.4 & 99.0 & \textbf{28.9} & 73.4 & 0.0 & 7.3 \\
    \bottomrule
  \end{tabular}}
  \caption{Complete 2$\times$2 causal isolation matrix at 2,048 tokens with 32 facts and 4 queries across 16 counterfactual pairs for pretrained hybrids and 32 pairs for all seven pre-FK2R and five active post-FK2R distilled hybrids, reporting field and digit accuracy in percent with zero erased counterfactual disagreements.}
  \label{tab:app-2x2-iso}
\end{table*}

Table~\ref{tab:app-layer-erase} complements the single-instance token-accuracy profile in Figure~\ref{fig:analysis1}a with a 16-instance field-accuracy erasure experiment across all 27 linear layers under Query-Local decoding.
Across all four post-FK2R delta operators, erasing Layer~24 produces the largest single-layer drop, reflecting its architectural position immediately between deep softmax layers L23 and L29.
Unwhitened operators concentrate associative storage heavily in that single bottleneck: FLA GDN drops from 20.3\% base accuracy by 20.3 points and CW-KDN w0 drops from 29.7\% by 29.7 points when Layer~24 is erased, losing 100\% of base recall while relying on only 3 hubs with at least a 5-point drop, Top-5 mean drops of 10.3 and 12.8 points, and effective layer diversities $\exp H$ of 7.4 and 5.2.

Preconditioned GDN reaches 40.6\% base recall on this subset yet still loses 39.1 points at Layer~24 with 5 hubs, a 21.2-point Top-5 mean drop, and diversity 7.6.
By contrast, full-rank CW-KDN+AKL distributes associative bindings across 6 mid-to-deep hubs with the highest effective layer diversity of 8.5 and a moderate 12.2-point Top-5 mean drop, consistent with its stronger out-of-distribution recall under key decorrelation.

\begin{table*}[t]
  \centering
  \renewcommand{\arraystretch}{0.74}
  \setlength{\tabcolsep}{4.8pt}
  \resizebox{\textwidth}{!}{%
  \begin{tabular}{lccccccccc}
    \toprule
    \multirow{2}{*}{\textbf{Model}} & \multicolumn{4}{c}{\textbf{Retained Pass}} & \multicolumn{4}{c}{\textbf{Isolated Pass}} & \textbf{Linear Ratio} \\
    \cmidrule(lr){2-5} \cmidrule(lr){6-9} \cmidrule(lr){10-10}
    & CE & $\|\nabla_{\text{lin}}\|_2$ & $\|\nabla_{\text{FA}}\|_2$ & Lin Share & CE & $\|\nabla_{\text{lin}}\|_2$ & $\|\nabla_{\text{FA}}\|_2$ & Lin Share & $\|\nabla_{\text{lin}}\|_2$ Ratio \\
    \midrule
    Pre-FK2R FLA GDN & 0.212 & 15.02 & 17.72 & 42.0\% & 2.428 & 17.67 & 33.43 & 24.7\% & 1.18$\times$ \\
    Pre-FK2R CW-KDN w0 & 0.149 & 14.17 & 15.11 & 45.5\% & 5.021 & 93.24 & 101.29 & 46.0\% & 6.58$\times$ \\
    Pre-FK2R CW-KDN+AKL & 0.198 & 14.02 & 16.93 & 41.2\% & 5.148 & 88.60 & 100.63 & 43.6\% & 6.32$\times$ \\
    \midrule
    \rowcolor{oursrow}
    \textbf{Post-FK2R CW-KDN+AKL} & 0.003 & 0.48 & 0.55 & 45.3\% & 0.610 & 21.13 & 18.63 & \textbf{56.4\%} & \textbf{44.01$\times$} \\
    \bottomrule
  \end{tabular}}
  \caption{Direct gradient-flow analysis across 16 held-out 32-fact, 4-query instances comparing Retained intact-KV passes against Isolated prefix-masked passes, reporting mean answer cross-entropy, 27-layer linear and 9-layer softmax gradient $\ell_2$ norms, linear squared-gradient energy share, and the Isolated-over-Retained linear norm ratio.}
  \label{tab:app-grad-flow}
\end{table*}

\subsection{Complete \texorpdfstring{2$\times$2}{2x2} Causal Isolation Matrix}

Table~\ref{tab:app-2x2-iso} completes the full 2$\times$2 causal ablation across all fourteen evaluated hybrids at 2,048 tokens with 32 facts and 4 queries by adding the Softmax-Only regime, which preserves intact softmax KV caches while zeroing all recurrent and convolutional states, alongside Retained, Query-Local, and Recurrent-Erased.
Two distinct failure mechanisms emerge clearly across hybrid layer ratios.
On 75\%-linear pretrained Qwen3.5-4B, erasing all 24 GDN states leaves Softmax-Only recall at 92.2\% field accuracy and 92.8\% digit accuracy versus 100.0\% Retained, while Query-Local drops to 0.0\% field and 7.0\% digit accuracy near the 5.7\% Recurrent-Erased floor, confirming that its eight retained softmax layers perform standalone retrieval without recurrent help.
On all five post-FK2R distilled hybrids, Softmax-Only holds at 97.7\% to 99.2\% field accuracy and 98.1\% to 99.7\% digit accuracy, confirming that FK2R preserves full softmax retrieval alongside newly disentangled recurrent memory.

On pre-FK2R distilled hybrids, Softmax-Only retains 48.4\% to 59.0\% field accuracy and 53.5\% to 64.3\% digit accuracy across FLA GDN, Preconditioned GDN, w0, and BD-8, and 22.7\% to 28.9\% field accuracy with 30.9\% to 36.9\% digit accuracy on DeltaProduct, GLA, and CW-KDN+AKL, whereas Query-Local remains at 0.0\% field accuracy and 0.0\% to 9.3\% digit accuracy across all seven models, showing pre-FK2R linear layers supply auxiliary residual features without standalone decodable bindings.
\begin{table*}[t]
  \centering
  \renewcommand{\arraystretch}{0.74}
  \setlength{\tabcolsep}{5.2pt}
  \resizebox{\textwidth}{!}{%
  \begin{tabular}{llcccccccc}
    \toprule
    \multirow{2}{*}{\textbf{Model}} & \multirow{2}{*}{\textbf{Regime}} & \multicolumn{4}{c}{\textbf{Low Density, 2048:4:1}} & \multicolumn{4}{c}{\textbf{High Density, 2048:32:1}} \\
    \cmidrule(lr){3-6} \cmidrule(lr){7-10}
    & & L24 D0 & L24 Mean & Final D0 & Final Mean & L24 D0 & L24 Mean & Final D0 & Final Mean \\
    \midrule
    \rowcolor{refrow}
    Pre-FK2R CW-KDN w0 & Retained Ceiling & 57.8 & 25.8 & 79.7 & 29.2 & 59.4 & 24.0 & 95.3 & 32.6 \\
    Pre-FK2R CW-KDN w0 & Erased Floor & 9.4 & 9.4 & 12.5 & 8.9 & 12.5 & 12.5 & 9.4 & 10.4 \\
    Post-FK2R CW-KDN+AKL & Erased Floor & 3.1 & 9.6 & 10.9 & 9.6 & 4.7 & 8.1 & 9.4 & 9.4 \\
    \midrule
    Pre-FK2R FLA GDN & Query-Local & 7.8 & 11.7 & 7.8 & 9.1 & 9.4 & 10.9 & 3.1 & 7.3 \\
    Pre-FK2R CW-KDN w0 & Query-Local & 14.1 & 12.2 & 28.1 & 12.8 & 7.8 & 10.9 & 14.1 & 13.5 \\
    Pre-FK2R CW-KDN+AKL & Query-Local & 20.3 & 11.5 & 28.1 & 15.6 & 14.1 & 12.2 & 9.4 & 9.1 \\
    \midrule
    Post-FK2R FLA GDN & Query-Local & \textbf{100.0} & 27.9 & \textbf{100.0} & 27.3 & \textbf{70.3} & 21.4 & \textbf{73.4} & 20.1 \\
    \rowcolor{oursrow}
    \textbf{Post-FK2R CW-KDN w0} & Query-Local & \textbf{100.0} & 31.5 & \textbf{100.0} & 39.8 & 62.5 & \textbf{23.4} & 67.2 & \textbf{24.5} \\
    \rowcolor{oursrow}
    \textbf{Post-FK2R CW-KDN+AKL} & Query-Local & \textbf{100.0} & \textbf{33.9} & \textbf{100.0} & \textbf{40.6} & 62.5 & \textbf{23.4} & 62.5 & 23.7 \\
    \bottomrule
  \end{tabular}}
  \caption{Frozen-state linear probing accuracy in percent on 64 held-out queries trained on 192 queries across Layer~24 and Final hidden states, reporting leading-digit accuracy D0 and six-digit mean accuracy against the 10.0\% random-chance baseline.}
  \label{tab:app-frozen-probe}
\end{table*}

On 90\%-Mamba2 Granite-4.0-H-Micro, Softmax-Only drops sharply from 80.5\% Retained to 7.8\% field accuracy and 13.8\% digit accuracy alongside 0.0\% Query-Local and 6.1\% digit accuracy, showing that ultra-sparse four-layer softmax hybrids operate in a coupled co-dependent regime where neither pathway executes standalone prefix retrieval.
After FK2R, Query-Local jumps to 10.2\% field and 58.3\% digit accuracy on FLA GDN, 23.1\% and 71.1\% on Preconditioned GDN, and 25.0\% to 28.9\% field with 73.4\% to 75.4\% digit accuracy across the three CW-KDN modes while Recurrent-Erased remains strictly at 0.0\% field accuracy and 7.3\% to 13.4\% digit prior.

\subsection{Direct Gradient-Flow Analysis}

Table~\ref{tab:app-grad-flow} directly measures answer cross-entropy and parameter gradient norms across the 27 linear layers and 9 softmax layers on 16 held-out 32-fact, 4-query probes under Retained and Isolated passes, reporting the linear squared-gradient energy share and the Isolated-over-Retained linear gradient norm ratio.
Under Retained passes, intact softmax caches already push answer cross-entropy down to 0.149 to 0.212 before FK2R and 0.003 after FK2R, keeping 27-layer linear gradient norms small at 14.02 to 15.02 before FK2R and 0.48 after FK2R alongside comparable 9-layer softmax norms of 15.11 to 17.72 and 0.55.

Masking softmax prefix caches creates a sharp divergence across operators.
On pre-FK2R FLA GDN, answer cross-entropy rises from 0.212 to 2.428 while the linear gradient norm rises only 1.18-fold from 15.02 to 17.67 and the linear squared-gradient share actually falls from 42.0\% to 24.7\% as softmax gradient norms nearly double from 17.72 to 33.43, explaining why FLA GDN adapts more weakly under isolated supervision.
In contrast, on pre-FK2R CW-KDN w0 and CW-KDN+AKL, prefix masking raises answer cross-entropy to 5.021 and 5.148 and amplifies total 27-layer linear gradient norms by 6.58- and 6.32-fold into 93.24 and 88.60 while preserving 46.0\% and 43.6\% linear energy share.
On post-FK2R CW-KDN+AKL, where linear layers carry trained associative bindings, prefix masking increases cross-entropy from 0.003 to 0.610, amplifies linear gradient norms 44.01-fold from 0.48 to 21.13, and shifts squared-gradient energy share from 45.3\% to 56.4\%, peaking at Layer~24 with norm 10.31.
This direct gradient asymmetry explains why standard full-KV distillation induces softmax free-riding whereas prefix masking restores strong retrieval supervision to linear layers.

\subsection{Frozen-State Linear Probing}

To distinguish missing recurrent storage from an unaligned readout head before FK2R, Table~\ref{tab:app-frozen-probe} trains $\ell_2$-regularized multinomial linear probes on frozen Layer~24 and Final hidden states at the query position over 192 training queries and evaluates on 64 held-out queries against the 10.0\% ten-digit chance baseline under both low-density 4-fact and high-density 32-fact prefixes.
Calibration ceilings and floors validate probe sensitivity: under the Retained ceiling on pre-FK2R CW-KDN w0, leading-digit accuracy already reaches 57.8\% at Layer~24 and climbs to 79.7\% at the final layer under low density, and 59.4\% to 95.3\% under high density, with six-digit means reaching 25.8\% to 32.6\%.
Under Recurrent-Erased controls on both pre-FK2R w0 and post-FK2R CW-KDN+AKL, every probe cell stays near random chance at 3.1\% to 12.5\% leading-digit accuracy and 8.1\% to 12.5\% six-digit mean accuracy.

Under high-density 32-fact prefixes with Query-Local masking, all three pre-FK2R hybrids remain indistinguishable from random chance, scoring 3.1\% to 14.1\% on leading-digit probes and 7.3\% to 13.5\% across all six digits at both Layer~24 and the final layer.
After FK2R, high-density Query-Local leading-digit probe accuracy jumps sharply to 62.5\% to 70.3\% already at Layer~24 and 62.5\% to 73.4\% at the final layer, with six-digit means rising to 20.1\% to 24.5\% led by CW-KDN w0 and CW-KDN+AKL, confirming that FK2R writes genuinely new linearly decodable bindings directly into mid-to-deep recurrent states.
Under low-density 4-fact prefixes, pre-FK2R FLA GDN still stays at 7.8\% chance, whereas pre-FK2R CW-KDN w0 and CW-KDN+AKL exhibit weak above-chance leading-digit traces of 28.1\% at the final layer with mean six-digit accuracy of 12.8\% to 15.6\% that remain undecodable by greedy generation.
After FK2R, low-density probes reach 100.0\% leading-digit accuracy at both Layer~24 and the final layer across all three operators and lift six-digit mean accuracy to 31.5\% and 39.8\% on CW-KDN w0 and 33.9\% and 40.6\% on CW-KDN+AKL compared with 27.9\% and 27.3\% on FLA GDN.

\end{document}